\documentclass[10pt,twocolumn,letterpaper]{article}

\usepackage{cvpr}              
\definecolor{cvprblue}{rgb}{0.21,0.49,0.74}

\usepackage{tikz}

\usepackage{multirow}
\usepackage{makecell}
\usepackage{xcolor}
\usepackage{colortbl}
\usepackage{arydshln}
\usepackage[pagebackref,breaklinks,colorlinks,allcolors=cvprblue]{hyperref}
\usepackage{float}
\usepackage{placeins}

\definecolor{oursbg}{RGB}{255,235,235}
\definecolor{oursred}{RGB}{190,35,35}
\definecolor{baselinebg}{RGB}{255,239,200}

\newcommand{\oursbest}[1]{%
    \cellcolor{oursbg}\textcolor{oursred}{\textbf{#1}}%
}

\newcommand{\baselinebest}[1]{%
    \cellcolor{baselinebg}\textbf{#1}%
}

\def\confName{CVPR}
\def\confYear{2027}
\newcommand{\methodname}{CoordAE}
\title{CoordAE: Representing Images as Coordinates for $E^4$fficient Reconstruction and Generation}

\author{
Weichen Yang\textsuperscript{1,2,\textdagger},
Sifan Zhou\textsuperscript{3,\textdagger},
Yiwei Gao\textsuperscript{4},
Linrui Xu\textsuperscript{5},
Ping Nie\textsuperscript{6},
Xin Meng\textsuperscript{7},
Ming Li\textsuperscript{4,*},
Richard Yu\textsuperscript{1,2,*}
\\[0.5em]
\small
\parbox{0.95\textwidth}{
    \centering
    \textsuperscript{1} Shenzhen University
    \qquad
    \textsuperscript{2} Guangdong Laboratory of Artificial Intelligence and Digital Economy (SZ)
    \\
    \textsuperscript{3} Southeast University
    \qquad
    \textsuperscript{4} The Chinese University of Hong Kong Shenzhen
    \qquad
    \textsuperscript{5} Central South University
    \\
    \textsuperscript{6} University of Waterloo
    \qquad
    \textsuperscript{7} Peking University
    }
\\[0.3em]
\footnotesize
\textsuperscript{\textdagger} Equal contribution;
\textsuperscript{*} Corresponding authors: ming.li@u.nus.edu, yufei@gml.ac.cn
}

\begin{document}

\twocolumn[{%
    \renewcommand\twocolumn[1][]{#1}
	\begin{tikzpicture}[remember picture, overlay]
		\node[anchor=north west, xshift=1cm, yshift=-1cm]
		at (current page.north west)
		{\includegraphics[width=6.0cm]{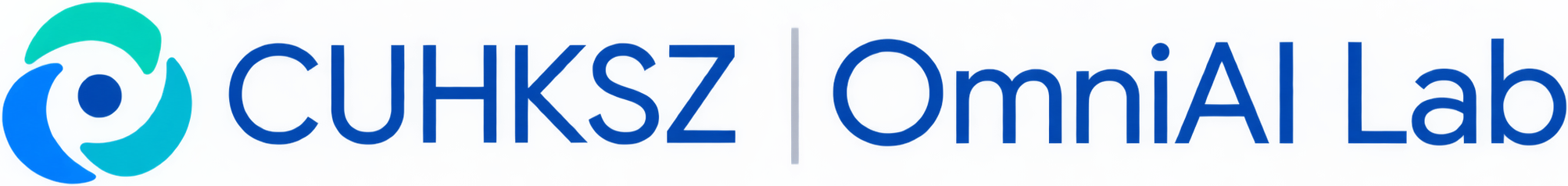}};
	\end{tikzpicture}
	
    \maketitle

    \centering
    \includegraphics[width=1.0\textwidth]{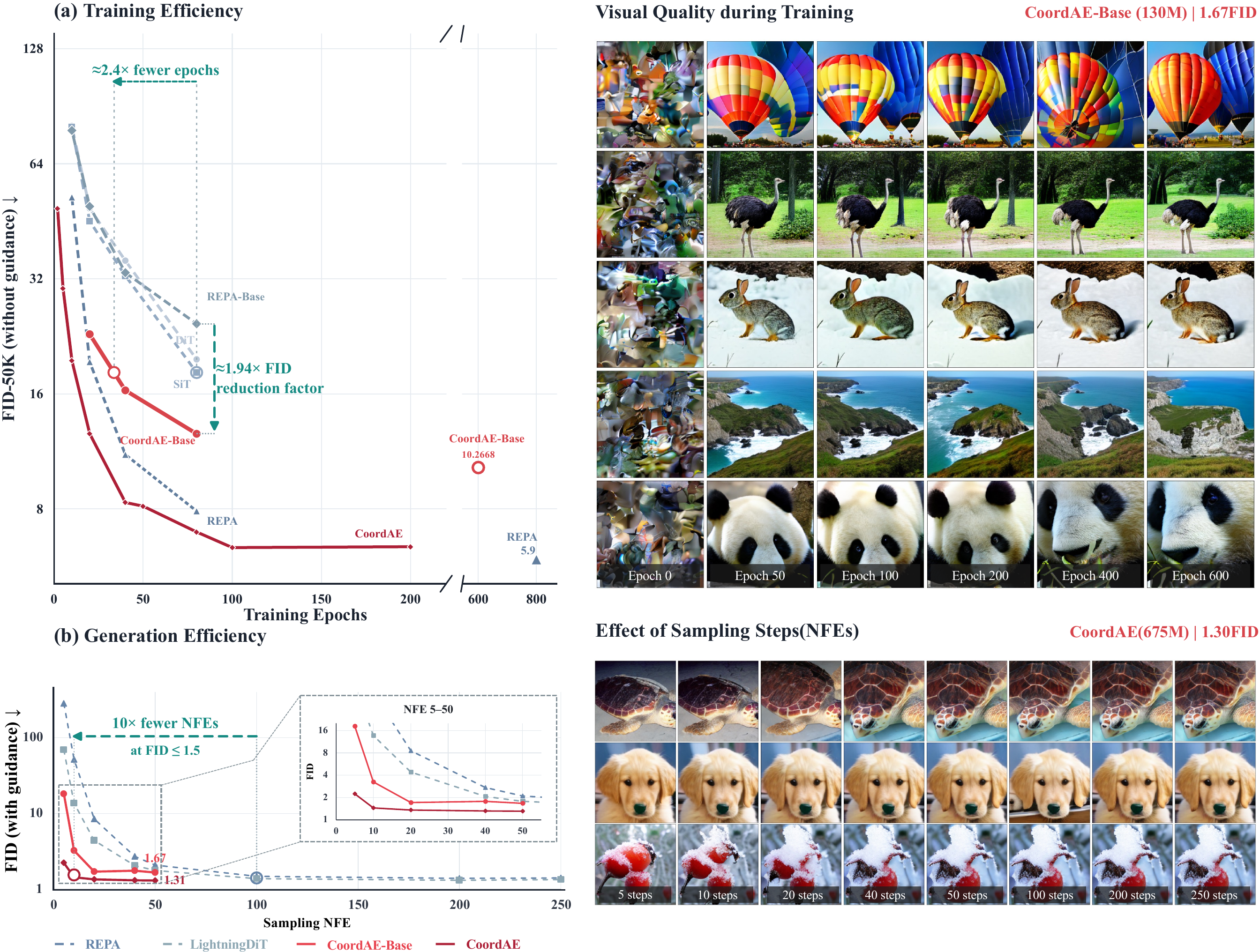}
    \captionof{figure}{CoordAE based image generation exhibits both training and generation efficiency. Top left: Fast training convergency; Bottom left: Fewer sampling steps for generation; Right: Visual quality convergency progression during training(top) and the effect of sampling steps(bottom). Each row's initial noise is fixed.}
    \label{fig:teaser}
    \vspace{0.8em}
}]

\begin{abstract}
Diffusion transformers have advanced image generation through scalable architectures, improved learning objectives, and representation alignment. However, preserving more image detail in higher-dimensional latents can make their distributions harder to learn, while compensating with larger generators and longer training increases computational cost. This trade-off motivates image representations that support expressive decoding with compact generative variables. We introduce \textbf{\methodname{}}, an image autoencoder that represents images as continuous sampling coordinates in shared learned feature grids. A flow-based Diffusion Transformer generates the coordinates, after which local bilinear interpolation constructs features for image decoding. This design places grid-based feature construction outside the iterative generative process and allows decoding features to expand without increasing the coordinate dimension. Multiple grid reads provide feature capacity at a fixed coordinate budget, while Gaussian coordinate perturbation trains reconstruction around encoded sampling locations. We examine the resulting quality--resource trade-offs through an $E^4$ perspective covering representation size, generator parameter count, training budget, and sampling cost. Reconstruction and generation ablations support the proposed design, complemented by visualizations of sample evolution during training. On ImageNet at $256^2$ resolution, \methodname{} achieves a \textbf{gFID of 1.67 with a 130M generative model} and \textbf{gFID of 1.45 with only 10 steps of sampling}.
\end{abstract}

\section{Introduction}

Image generation and reconstruction are fundamental tasks in computer vision, supporting applications such as visual content creation, image editing\citep{wang2026dit,brooks2023instructpix2pix}, and restoration. Generating realistic images requires learning complex visual distributions, while faithful reconstruction requires preserving image content and detail. Image representations play a central role in both tasks, motivating designs that support reconstruction fidelity and generative learning.

Latent generative models connect these objectives through a visual tokenizer, which compresses images into latent variables for generative modeling and subsequent decoding. DiT\citep{peebles2023scalable} and SiT\citep{ma2024sit} advance this framework through scalable architectures and improved learning objectives, while representation alignment methods such as REPA\citep{yu2024representation} facilitate the learning of visual features.

However, a representation that reconstructs well is not necessarily easy to generate. As highlighted by \citet{yao2025reconstruction}, increasing latent dimensionality can preserve more detail while making distribution learning more demanding. This trade-off raises a representation-level question: how should compact generative variables be mapped into expressive decoding features?

Continuous and discrete representations establish this mapping in different ways. Continuous autoencoders encode images into feature-valued latents that support fine-grained variation and gradient-based optimization~\citep{kingma2013auto}. Discrete tokenizers use indices to retrieve reusable codebook features~\citep{van2017neural,esser2021taming}, providing explicit dictionary access but introducing hard quantization. Their complementary properties motivate combining continuous variables with shared feature dictionaries. SoftVQ-VAE~\citep{chen2025softvqvae} does so through soft codeword aggregation, with its generator learning the distribution of the aggregated features. This suggests a complementary choice: \textbf{generate continuous addresses into the dictionary, then construct decoding features through those addresses.}

To realize this choice, we organize the shared dictionary as learned feature grids and use two-dimensional coordinates to control local feature retrieval. This yields \textbf{\methodname{}}, an image autoencoder whose coordinate latents are directly modeled by a flow-based Transformer. After generation, bilinear interpolation converts the coordinates into decoding features. The coordinates address learned grids rather than output pixel locations. Each coordinate can query multiple grids, expanding the retrieved feature channels without increasing the dimension of the generative state. We additionally perturb coordinate queries during tokenizer training and reconstruct the same image from the resulting local reads, supporting reconstruction around encoded locations. This design shifts the generative modeling target from aggregated feature values to the coordinates governing feature retrieval. Shared feature construction takes place after iterative generation, allowing compact generative variables to access a wider representation. 

On ImageNet at $256\times256$ resolution, our \methodname{} based image generation models achieve four aspects of efficiency: \textit{compacter model size, faster training convergency, fewer sample steps and better generation quality}. Take model size, for example: \textbf{our 130M-parameter generative model reaches 1.67 gFID} and surpasses common 675M DiT models by a considerable margin, as illustrated in Figure~\ref{fig:teaser}. Ablations further support the roles of feature expansion and neighborhood training, including improved generation at similar reconstruction fidelity. Our contributions are summarized as follows:

\begin{itemize}
    \item We introduce coordinate-space image generation, directly modeling continuous addresses into shared feature grids and constructing decoding features from the generated coordinates.

    \item We develop a coordinate-to-feature mapping that combines local grid retrieval with neighborhood reconstruction training, supporting wider decoding features at a fixed coordinate dimension.

    \item We demonstrate high-quality synthesis with efficient image generator models and validate the representation design through reconstruction and generation ablations.
\end{itemize}

\section{Related Work}

\paragraph{Image Tokenization and Dictionary-Based Representations.}
Image tokenizers commonly use continuous latent
features~\citep{kingma2013auto} or discrete codebook
indices~\citep{van2017neural}. VQGAN improves dictionary-based
reconstruction through perceptual and adversarial training
and models codebook indices with a
Transformer~\citep{esser2021taming}, supporting subsequent
developments in discrete-token
generation~\citep{tian2024visual,sun2024autoregressive,yu2024language,li2026unif}.
Dictionary operations can also be coupled with continuous
generative variables. The VQ-regularized variant of LDM
models pre-quantization features and incorporates
quantization into the decoder~\citep{rombach2022high},
whereas SoftVQ-VAE models continuous features obtained
through soft codeword aggregation~\citep{chen2025softvqvae}.
\methodname{} differs in the generated variable and
dictionary interface: it models continuous coordinates
that control local grid reads, rather than
pre-quantization or soft-aggregated feature vectors.

\vspace{-2mm}

\paragraph{Latent Generative Modeling and Representation Learning.}
Within latent diffusion~\citep{rombach2022high,podell2024sdxl},
DiT develops scalable Transformer
architectures~\citep{peebles2023scalable}, while SiT studies
interpolants, objectives, and sampling~\citep{ma2024sit}.
Representation-based improvements operate at different
stages of this framework. REPA\citep{yu2024representation} aligns projected generator
hidden states with pretrained visual features. At the tokenizer stage, VA-VAE aligns learned latents
with pretrained features to improve the
reconstruction--generation trade-off while its LightningDiT
adds architectural and training
improvements~\citep{yao2025reconstruction}.
RAE\citep{zheng2025diffusiontransformersrepresentationautoencoders} instead adopts pretrained representation encoders,
trains reconstruction decoders, and adapts diffusion
Transformers to the resulting feature spaces.
Thus, VA-VAE regularizes learned tokenizer features
through alignment, while RAE uses pretrained encoder
features as latents. \methodname{} learns coordinate
latents and their shared grid readout, focusing on
the parameterization of the generative state and
its mapping to reconstruction features.
\begin{figure*}
	\centering
	\includegraphics[width=1.0\linewidth]{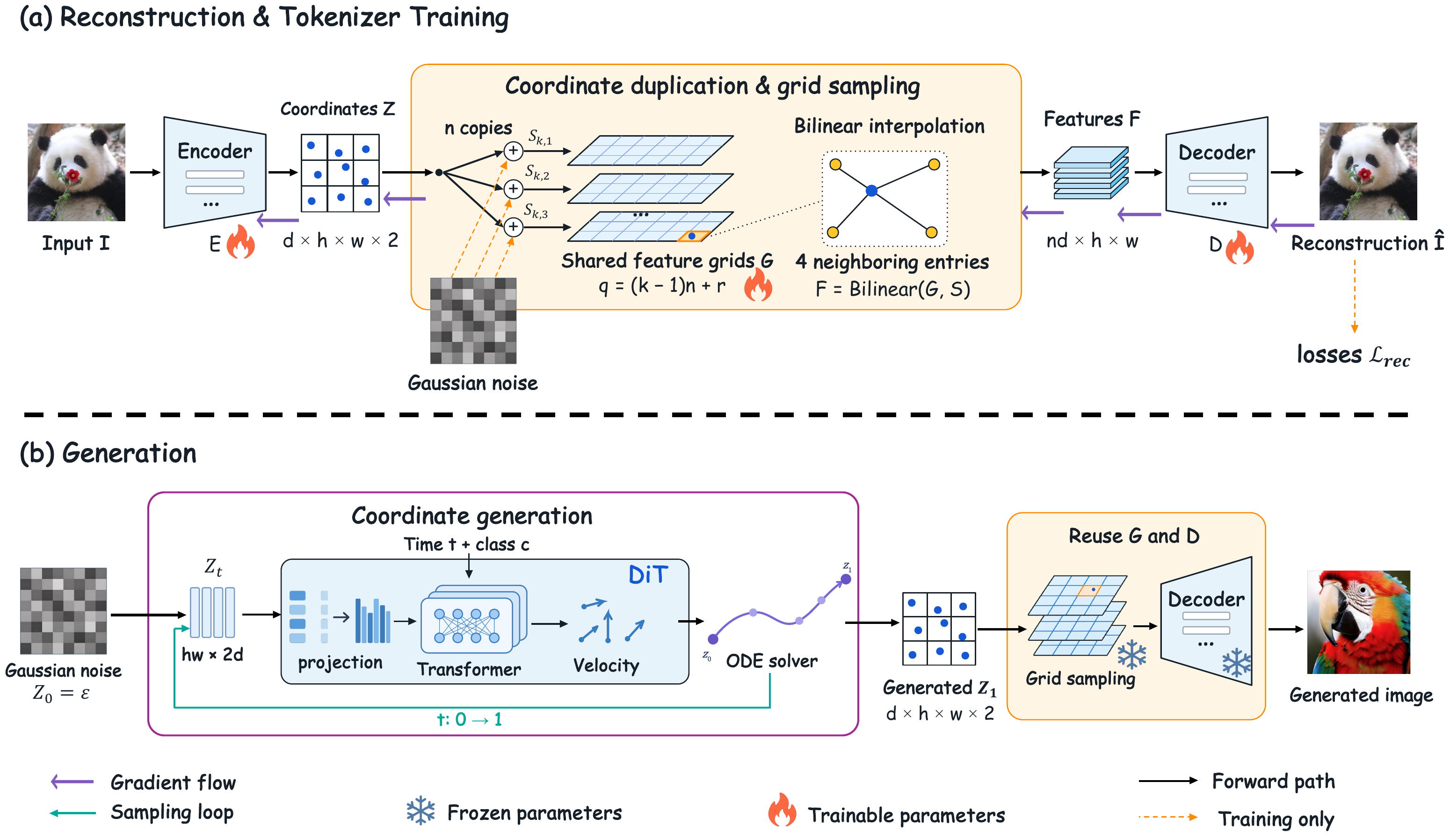}
	\caption{Overview of CoordAE. (a) The encoder predicts 2D coordinates for the input image. During training, we copy these coordinates and add Gaussian noise to sample multiple shared feature grids. Bilinear interpolation provides the features used by the decoder to reconstruct the image. The entire reconstruction path is differentiable, allowing gradients to flow back through the decoder and grid sampling to the grids and encoder. (b) A DiT learns the original encoder coordinates and generates new coordinate maps from Gaussian noise using an ODE solver. These coordinates are then copied to sample the same grids and decode an image.}
	\label{Pipeline overview}
    \vspace{-3mm}
\end{figure*}

\section{Method}
\label{sec:method}

\methodname{} represents images as continuous coordinates
that control latent retrieval from shared learned feature grids.
The encoder determines where to read, the feature grids together construct
a latent space, and the decoder reconstructs the image
from the retrieved features. We first define the coordinate
representation and shared feature grid readout, then describe
neighborhood training for reconstruction. The resulting
coordinate latents are subsequently used for generative
modeling, as illustrated in Figure~\ref{Pipeline overview}.

\subsection{Coordinate Representation}
\label{sec:coordinate_representation}

Given an image $I \in \mathbb{R}^{3 \times H \times W}$,
the encoder $E$ produces
\vspace{-1mm}
\begin{equation}
\begin{aligned}
    Z = E(I),
    \qquad
    Z \in [0,1]^{d \times h \times w \times 2},
    \label{eq:coordinate_encoding}
\end{aligned}
\end{equation}
where $h \times w$ is the latent spatial resolution.
At each location $(u,v)$, the encoder predicts $d$
coordinate pairs. Each pair $Z_{k,u,v}$ specifies a
sampling location in a feature grid cell, rather
than a pixel position in the image.

The coordinate map contains $2dhw$ scalar values.
These coordinates specify feature access, while
the grids store shared parameters used to construct
decoding features. Both the encoder and the feature grids
are learned through image reconstruction.

The original coordinate map $Z$ is the representation used
for downstream generative modeling. Duplication
and Perturbation, as described below,
are operations for feature construction and tokenizer
training; they do not change the definition of $Z$.


\subsection{Shared Grid Readout}
\label{sec:grid_readout}

To construct decoding features from $Z$, each coordinate
map queries $n$ distinct feature grids. The complete
grid collection is
\vspace{-1mm}
\begin{equation}
\begin{aligned}
    G \in \mathbb{R}^{g \times (h+1) \times (w+1)},
    \qquad g = nd.
    \label{eq:feature_grids}
\end{aligned}
\end{equation}
Each feature grid stores one-dimensional features and is shared
across images. For coordinate group $k$ and its $r_{th}$ grid
$r_{th} \in \{1,\ldots,n\}$, the corresponding feature grid index
is $q=(k-1)n+r_{th}$.

We obtain the feature value at latent location $(u,v)$
through bilinear interpolation:
\vspace{-1mm}
\begin{equation}
\begin{aligned}
    F_{q,u,v}
    =
    \operatorname{Bilinear}
    \left(G_q,Z_{k,u,v}\right),
    \qquad q=(k-1)n+r_{th}.
    \label{eq:grid_sampling}
\end{aligned}
\end{equation}
For a query inside the feature grid cell, this operation
combines the four surrounding entries with weights
determined by the query location. The readout supports
backpropagation to the feature grids and the encoder's output coordinates
without hard quantization, straight-through estimation\citep{van2017neural}, or reparameterization tricks\citep{kingma2013auto}.

The retrieved values form
$F \in \mathbb{R}^{g \times h \times w}$.
Writing the complete readout as $\Phi_G$, reconstruction
is given by
\vspace{-1mm}
\begin{equation}
\begin{aligned}
    F = \Phi_G(Z),
    \qquad
    \hat{I} = D(F),
    \label{eq:image_reconstruction}
\end{aligned}
\end{equation}
where $D$ is the image decoder.
Our encoder and decoder follow the architectures
used in VQGAN and LDM, with attention layers
removed to save computation cost.

Querying multiple grids is implemented by duplicating
each coordinate map to its corresponding number of feature grids. Increasing
$n$ expands the number of retrieved feature channels
without increasing the dimension of the original
coordinate map. Thus, $d$ determines the number of
coordinate pairs per latent location, while $g=nd$
determines the decoding feature depth. Instead of duplicating exactly $n$ copies, we introduce the perturbation, a neighborhood training mechanism as described below.


\subsection{Neighborhood Training for Coordinate Decoding}
\label{sec:neighborhood_training}

The readout in Eq.~\eqref{eq:grid_sampling} reconstructs
images from the encoded coordinates. To train reconstruction
around these locations, we perturb the queries after
duplication:
\begin{equation}
    S_{k,r,u,v}
    =
    Z_{k,u,v}+\eta_{k,r,u,v},
    \qquad
    \eta_{k,r,u,v}
    \sim \mathcal{N}(\mathbf{0},\Sigma),
    \label{eq:coordinate_noise}
\end{equation}
where $\Sigma \in \mathbb{R}^{2 \times 2}$ is the
query-noise covariance. Each perturbed query reads
its corresponding feature grid:
\begin{equation}
    (F_{\eta})_{q,u,v}
    =
    \operatorname{Bilinear}
    \left(G_q,S_{k,r,u,v}\right),
    \qquad q=(k-1)n+r.
    \label{eq:perturbed_grid_sampling}
\end{equation}
All retrieved channels jointly reconstruct the same
input image. Extending the readout notation to include perturbations, we write:
\vspace{-2mm}
\begin{equation}
\begin{aligned}
    F_{\eta} = \Phi_G(Z;\eta),
    \qquad
    \hat{I}_{\eta}
    =
    D\left(\Phi_G(E(I);\eta)\right),
    \label{eq:neighborhood_reconstruction}
\end{aligned}
\end{equation}
with $\Phi_G(Z;0)=\Phi_G(Z)$.
Training with these queries exposes the grids and
decoder to neighborhoods around encoded locations.
The encoder, grids, and decoder are optimized jointly
through the reconstruction path.


We use three groups of losses to train the tokenizer.
The first measures pixel and structural differences
between $I$ and $\hat{I}_{\eta}$:
\vspace{-1mm}
\begin{equation}
\begin{aligned}
    \mathcal{L}_{pi}
    =
    \mathcal{L}_{mse}
    +
    \lambda \mathcal{L}_{ssim}.
    \label{eq:pixel_loss}
\end{aligned}
\end{equation}
The second combines LPIPS and adversarial losses,
following VQGAN~\citep{esser2021taming}.
The third is a representation Fréchet loss:
\vspace{-2mm}
\begin{equation}
\begin{aligned}
    \mathcal{L}_{d}
    =
    \mathcal{L}_{FD},
    \label{eq:distribution_loss}
\end{aligned}
\end{equation}
which compares feature distributions of reconstructed
and real images~\citep{yang2026representationfrechetlossvisual}. These losses are introduced in three stages.
We begin with pixel and LPIPS losses, then add
adversarial training, followed by the representation
Fréchet loss in the final stage. After tokenizer training, the original encoder outputs
$Z=E(I)$ provide the data for generative modeling.
The generator learns these coordinate maps before
duplication and perturbation. Generated
coordinate maps are decoded through the deterministic
readout $\Phi_G(\cdot;0)$, using the learned feature grids and decoder.

\section{Image Generation}
\label{sec:image_generation}

With the tokenizer frozen, we learn a generative model
over the original coordinate maps $Z=E(I)$, before
duplication and perturbation. The generator
operates in coordinate map space; shared grid retrieval
and image decoding are performed after coordinate map
generation. We encode the training images to obtain:
\vspace{-1mm}
\begin{equation}
\begin{aligned}
    \mathcal{Z}
    =
    \{Z_i=E(I_i)\}_{i=1}^{N},
    \qquad
    Z_i \in [0,1]^{d \times h \times w \times 2},
    \label{eq:coordinate_dataset}
\end{aligned}
\end{equation}
where $N$ is the number of training images.
Each coordinate map is reshaped into $l=hw$ tokens of dimension
$2d$. Thus, the generative state is independent of
the number of feature grids queried per coordinate map.

We use a DiT-based
Transformer~\citep{peebles2023scalable}, following the
architectural recipe of \citet{li2026back}, to
parameterize a velocity field $v_{\theta}(Z_t,t,c)$
conditioned on time $t$ and image class $c$.
Our 2D coordinate map tokens are firstly projected into the transformer
hidden dimension, but the velocity prediction has
the same shape as $Z$.

Training uses flow matching~\citep{lipman2022flow}.
Given $Z$ and Gaussian noise
$\varepsilon \sim \mathcal{N}(\mathbf{0},\mathbf{I})$
of the same shape, we construct 
$
    Z_t = (1-t)\varepsilon+tZ
$,
where $t \in (0,1)$ is sampled from a logit-normal
distribution~\citep{esser2024scaling}.
This path connects noise to encoded coordinate maps
with target velocity $Z-\varepsilon$, yielding
\begin{equation}
\begin{aligned}
    \mathcal{L}_{\mathrm{flow}}
    =
    \mathbb{E}_{Z,c,t,\varepsilon}
    \left[
        \left\|
        v_{\theta}(Z_t,t,c)
        -
        (Z-\varepsilon)
        \right\|_2^2
    \right].
    \label{eq:coordinate_flow_loss}
\end{aligned}
\end{equation}
The generative noise $\varepsilon$ is distinct
from the query perturbation $\eta$ used for
tokenizer training in
Section~\ref{sec:neighborhood_training}.

For inference, we initialize the coordinate map
state from standard gaussian noise and integrate the learned
velocity field with an ODE solver to obtain
$\hat{Z}$. The image is then produced by
$
    \hat{I}
    =
    D\left(\Phi_G(\hat{Z};0)\right),
$
using the fixed readout and decoder defined in
Section~\ref{sec:grid_readout}.
Note that $\Phi_G(\hat{Z};0)$ duplicates the generated
coordinates to their associated grids and retrieves
features but without query perturbation.

\section{Experiments}

\begin{table*}[!htbp]
	\centering
	\setlength{\tabcolsep}{3pt}
	\renewcommand{\arraystretch}{1.0}
	\resizebox{\width}{!}{%
    	\begin{tabular}{ccccccccc}
    		\toprule
            \multicolumn{2}{c}{\multirow{2}[2]{*}{Method}} & \multicolumn{2}{c}{Reconstruction} & \multicolumn{5}{c}{Generation} \\
            \multicolumn{2}{c}{} & Tokenizer & rFID↓ & Model size↓ & NFE↓  & Training epochs↓ & gFID↓ & gIS↑ \\
    		\midrule

    		JiT-B &CVPR26& -     & -     & 131M  & 50$\times$2  & 600   & 3.66  & 275.1 \\

    		JiT-H\citep{li2026back} &CVPR26& -     & -     & 953M  & 50$\times$2  & 600   & 1.86  & 303.4 \\

    		iMF-XL/2\citep{Geng_2026_CVPR} &CVPR26& -     & -     & 610M  & 1     & 240   & 1.72  & 282 \\

    		pMF\citep{lu2026onesteplatentfreeimagegeneration} &ICML26& -     & -     & 956M  & 1     & -     & 2.22  & 268.8 \\

    		\hdashline

    		LlamaGen\citep{sun2024autoregressive} & & Discrete & 0.59  & 3.1B  &       & 300   & 2.18  & 263.3 \\

    		VAR-d30\citep{tian2024visual} &NeurIPS24& Discrete & -     & 2.0B  & 10$\times$2  & 350   & 1.92  & 365.4 \\

    		MAR\citep{li2024autoregressive} &NeurIPS24& Continuous & 0.53  & 945M  & 256$\times$2 & 800   & \baselinebest{1.55} & 303.7 \\

    		\hdashline

    		MaskDiT\citep{zheng2023fast} &TMLR24& \multirow{6}[0]{*}{Continuous(SD-VAE)} & \multirow{6}[0]{*}{0.61} & \multirow{7}[0]{*}{675M} & \multirow{7}[0]{*}{250$\times$2} & 1600  & 2.28  & 276.6 \\

    		DiT\citep{peebles2023scalable} &ICCV23&       &       &       &  & 1400  & 2.27  & 278.2 \\

    		SiT\citep{ma2024sit} & &       &       &       & & 1400  & 2.06  & 270.3 \\

    		REPA\citep{yu2024representation} &ICLR25&       &       &       &  & 800   & \baselinebest{1.42} & 305.7 \\

    		FasterDiT\citep{yao2024fasterdit} &NeurIPS24&       &       &       & & 400   & 2.03  & 264 \\

    		MDTv2\citep{gao2023mdtv2} & &       &       &       &       & 1080  & 1.58  & 314.7 \\

    		MacTok+SiT-XL\citep{zeng2026mactok} &CVPR26& Continuous & 0.43  &       &  & 250K iters & 1.44  & 302.5 \\

    		\hdashline

    		\multirow{2}[0]{*}{LightningDiT\citep{yao2025reconstruction}} & \multirow{2}[0]{*}{CVPR25}& \multirow{2}[0]{*}{Continuous(VA-VAE)} & \multirow{2}[0]{*}{0.28} & \multirow{2}[0]{*}{675M} & \multirow{2}[0]{*}{250$\times$2} & 64    & 2.11  & 252.3 \\

    		&    &   &       &       &  & 800   & \baselinebest{1.35} & 295.3 \\

    		\hline

            \multicolumn{2}{c}{\multirow{9}[0]{*}{\textbf{CoordAE (Ours)}}} & \multirow{3}[0]{*}{16$\times$16$\times$16} & \multirow{3}[0]{*}{0.35 / 0.89} & 130M  & \multirow{9}[0]{*}{50$\times$2} & 600   & 2.55 & 260.1 \\

            \multicolumn{2}{c}{} &       &       & \multirow{2}[0]{*}{675M} &       & 64    & 2.94 & 225.8 \\

            \multicolumn{2}{c}{} &       &       &       &       & 580   & 2.13 & 316.6 \\

    		\cdashline{3-5}
    		\cdashline{7-9}

            \multicolumn{2}{c}{} & \multirow{3}[0]{*}{16$\times$16$\times$8} & \multirow{3}[0]{*}{0.19 / 0.95} & 130M  &       & 600   & 2.16 & 271.5 \\

            \multicolumn{2}{c}{} &       &       & \multirow{2}[0]{*}{675M} &       & 64    & 2.11 & 243.6 \\

            \multicolumn{2}{c}{} &       &       &       &       & 350   & \oursbest{1.46} & 285.1 \\

    		\cdashline{3-5}
    		\cdashline{7-9}

            \multicolumn{2}{c}{} & \multirow{3}[0]{*}{16$\times$16$\times$4} & \multirow{3}[0]{*}{0.12 / 0.92} & 130M  &       & 600   & \oursbest{1.67} & 272.8 \\

            \multicolumn{2}{c}{} &       &       & \multirow{2}[0]{*}{675M} &       & 64    & 1.89 & 248.4 \\

            \multicolumn{2}{c}{} &       &       &       &       & 300   & \oursbest{1.30} & 285.5 \\

    		\bottomrule
	   \end{tabular}%
    }
    \caption{Overall performance on ImageNet@256. For our reconstructions, we report rFID on both the training and validation sets (train/val). For Generation, we report model size, number of function evaluations(NFE), training epochs, generation FID(gFID) and generation Inception score(gIS) with classifier-free guidance applied over a limited interval.}
	\label{table 1}%
    \vspace{-3mm}
\end{table*}

\begin{figure*}
    \centering
    \includegraphics[width=1.0\linewidth]{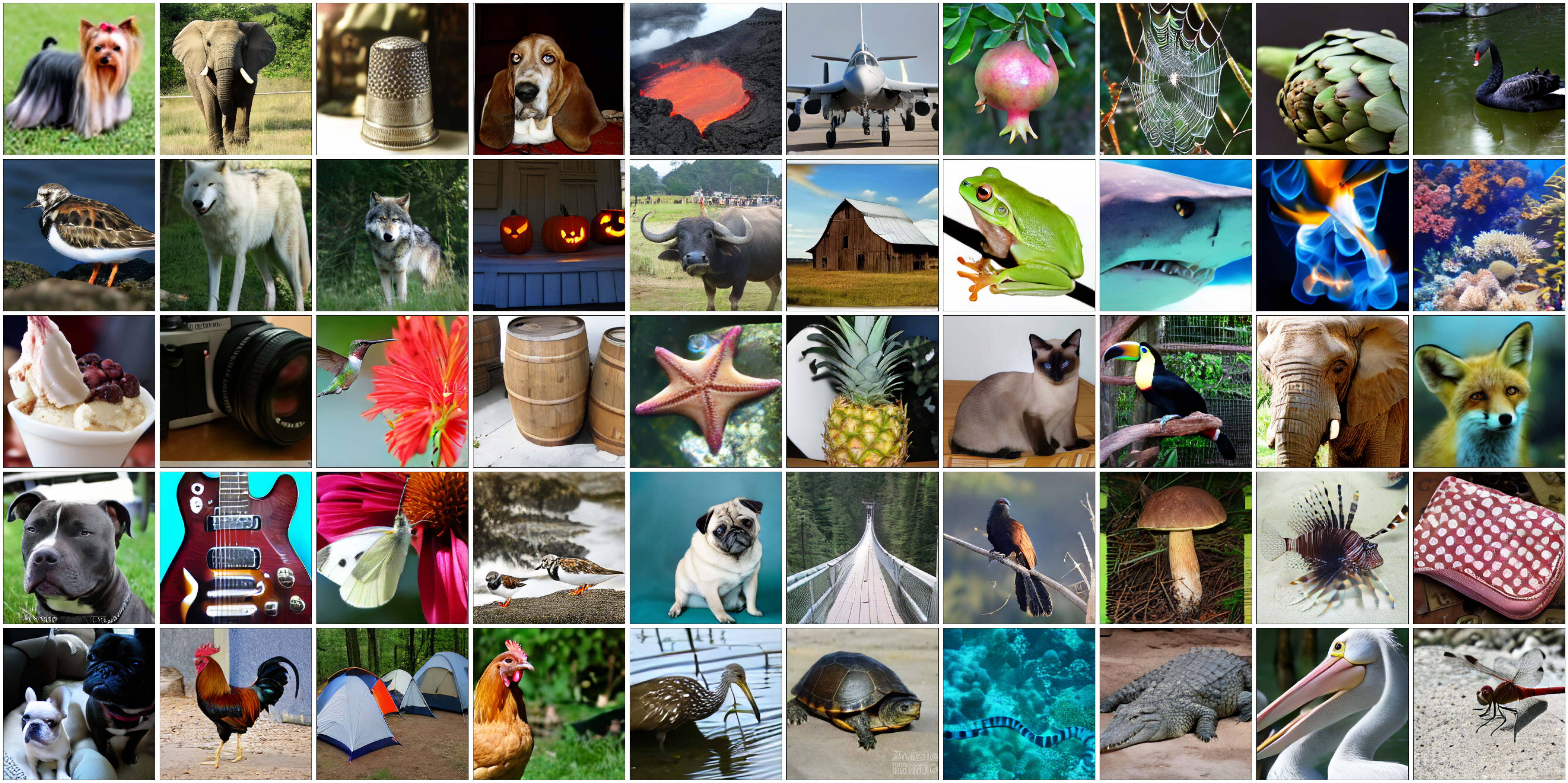}
    \caption{Generated samples from our $16 \times 16 \times \textbf{4}$ \texttt{base} model. More visualizations can be found in the supplementary materials.}
    \label{Figure selected Generation}
    \vspace{-2mm}
\end{figure*}


In this section, we evaluate the effectiveness of our proposed method on ImageNet at a resolution of ($256 \times 256$) (ImageNet@256), considering both reconstruction fidelity and generation performance. We investigate the impact of different compression rates (resulting in latent shapes of $16 \times 16 \times 4, 16 \times 16 \times 8$ and $16 \times 16 \times 16$) and demonstrate that our tokenizer achieves superior low-level (pixel-wise) reconstruction fidelity while maintaining stable distribution-level alignment. Furthermore, when integrated into a latent-based image generation framework, our method achieves competitive generative performance with four aspects of efficiency: reduced model size, faster generative training, fewer sample steps and yet better final generation quality.

\subsection{Implementation Details}

\textbf{Tokenizer training.} Rather than optimizing $\mathcal{L}_{pi}$, $\mathcal{L}_{pe}$ and $\mathcal{L}_d$ simultaneously from scratch, we adopt a three-stage training strategy. In the first stage, we train the tokenizer using only \(\mathcal{L}_{pi}\) and \(\mathcal{L}_{lpips}\) to capture the fundamental image structures. In the second stage, we incorporate \(\mathcal{L}_{pe}\) and employ the adaptive weighting mechanism proposed by \citet{esser2021taming}. Although \(\mathcal{L}_{pe}\) substantially improves perceptual fidelity and alleviates the blurry, oversmoothed reconstruction artifacts observed in the first-stage outputs, it simultaneously introduces greater difficulty for faithful pixel-wise reconstruction\citep{rombach2022high}. This inherent trade-off reflects a widely recognized dilemma in VQGAN-style frameworks: as the compression ratio increases, gains in perceptual quality are typically achieved at the cost of degraded pixel-level metrics, including PSNR and SSIM. We therefore train the second stage for an additional 10 epochs only before proceeding to the third stage, in which \(\mathcal{L}_{d}\) is introduced to better balance pixel-level fidelity and distribution-level alignment. We train the third stage, i.e., with all proposed losses in sec \ref{sec:neighborhood_training}, for another 50 epochs. Throughout all three training stages, we set \(\lambda = 0.2\) and use the Adam optimizer \citep{kingma2017adammethodstochasticoptimization} for both the tokenizer and discriminator, with $\beta_1 = 0.9, \beta_2 = 0.999$, and a learning rate of $5 \times 10^{-5}$. We employ a StepLR scheduler with a step size of 5 and a decay factor of $\gamma = 0.99$. We use $g=768$ feature grids for $16 \times 16 \times 16$, $g=512$ for $16 \times 16 \times 8$, and $g=2048$ for $16 \times 16 \times 4$. 

\noindent \textbf{DiT training}. Our DiT training pipeline is primarily based on the open-source implementations of \citet{rombach2022high,li2026back}. Following standard DiT model configurations, we train models at two scales: \texttt{Base}, with a hidden dimension of 768, 12 attention heads, and 12 Transformer layers (approximately 130M parameters), and \texttt{Huge}, with a hidden dimension of 1152, 16 attention heads, and 28 Transformer layers (approximately 675M parameters). We use the AdamW optimizer with $\beta_1 = 0.9$ and $\beta_2 = 0.95$, together with a StepLR learning rate scheduler configured with an initial learning rate of 0.0005, a step size of 25, and a decay factor of $\gamma = 0.99$. To stabilize training and improve the quality of the resulting models, we employ an exponential moving average (EMA) of model parameters with a decay rate of 0.9999. Following LightningDiT\citep{yao2025reconstruction}, we find incorporating cosine loss for velocity prediction produces slightly better generation quality.

A scaled noise level and classifier-free guidance (CFG) applied over a limited interval~\citep{kynkäänniemi2024applyingguidancelimitedinterval} improve generation quality in terms of FID. Specifically, instead of starting with standard Gaussian noise $x_0 \sim \mathcal{N}(\mathbf{0},\mathbf{1})$, we sample from a normal distribution with a mean of 0 and variance of 0.5 $x_0 \sim \mathcal{N}(\mathbf{0},\mathbf{0.5})$. For CFG, we apply guidance in a continuous interval of noise levels in the middle of the sampling chain and disable it elsewhere. As is common practice in existing works, we perform a grid search over candidate CFG scales and (low, high) interval pairs at inference time.

\subsection{Overall performance on ImageNet@256}
Table \ref{table 1} summarizes overall performance of our method on ImageNet@256 in terms of both reconstruction fidelity and generative quality. Our results highlight two key advantages: (1) stable and effective distribution-level alignment of reconstructed images, even at high compression ratios, and (2) high-quality image generation with a compact DiT model.

\noindent \textbf{Superior reconstruction quality}. Benefiting from our proposed sample position perturbation and duplication, our tokenizers achieve superior reconstruction fidelity while maintaining consistently stable distribution-level alignment across different latent dimensionalities. Table \ref{table tokenizer performance} provides a comprehensive comparison between our tokenizer under three different latent dimensionality configurations and other highly competitive methods. As the results demonstrate, conventional discrete tokenizers typically exhibit substantially inferior reconstruction performance compared with their continuous counterparts (22 vs. 26 in terms of PSNR). In contrast, despite employing discrete intermediate feature grids representations, our tokenizer surpasses continuous tokenizers by a considerable margin, achieving a PSNR of 29 compared with 26. These results demonstrate the effectiveness of our proposed approach in bridging the reconstruction quality gap between discrete and continuous tokenization and even surpassing the reconstruction quality of continuous tokenizers.

\noindent \textbf{Highly efficient generation}. As demonstrated by the "Ours" rows in Table \ref{table 1}, our generation model achieves highly competitive performance despite adopting a conventional DiT architecture. This performance can be attributed to our highly compact yet expressive tokenizer, which provides an effective latent representation for generative modeling. Notably, our 130M-parameter \texttt{base} model achieves a gFID of 1.67, approaching the FID of the ImageNet@256 validation set itself (1.68). This result is particularly encouraging, demonstrating that our compact tokenizer enables a relatively small generative model to achieve remarkably high image generation quality.

Furthermore, our generation model exhibits faster convergence than methods that explicitly align their intermediate latent representations with features extracted from Visual Foundation Models (VFMs). Specifically, at epoch 64, our model achieves a gFID of 1.89, outperforming the corresponding result of 2.11 reported by \citet{yao2025reconstruction}. We hypothesize that incorporating VFM features into our framework could further improve its generative performance, and leave this promising direction for future work.


\noindent \textbf{Visualization results.}
Figure~\ref{Figure selected Generation} shows class-conditional ImageNet samples at $256 \times 256$ from our 130M generator. The model operates on a $16 \times 16$ latent map with four coordinate pairs per spatial location. The examples span animals, plants, and manufactured objects, with visible details such as animal fur and the fine strands of a spider web. Extensive samples are provided in the Appendix.


\begin{table}[t]
    \centering
    \small
    \setlength{\tabcolsep}{3pt}
    \renewcommand{\arraystretch}{1.1}
    \resizebox{\columnwidth}{!}{%
        \begin{tabular}{lccccc}
            \toprule
            Tokenizer & Params$\downarrow$ & Latent shape
            & PSNR$\uparrow$ & SSIM$\uparrow$ & rFID$\downarrow$ \\
            \midrule

            EOSTok-L\citep{chu2026end}
            & 165M & 256 & 22.15 & 0.67 & 0.73 \\

            IBQ\citep{11444691}
            & 128M & $16\times16$ & 22.01 & 0.61 & 1.37 \\

            GigaTok-B-L\citep{11445446}
            & 622M & 256 & 21.21 & 0.68 & 0.81 \\

            LlamaGen\citep{sun2024autoregressive}
            & 72M & $16\times16$ & 20.79 & 0.62 & 2.19 \\

            Maskbit-10\citep{weber2024maskbit}
            & - & $16\times16\times10$ & 20.80 & 0.53 & 1.76 \\

            \hdashline

            VAVAE\citep{yao2025reconstruction}
            & 70M & $16\times16\times32$
            & 27.96 & 0.79 & 0.28 \\

            SD-VAE\citep{rombach2022high}
            & 84M & $32\times32\times4$
            & 26.04 & 0.834 & 0.61 \\

            \hdashline

            \multirow{3}{*}{Ours}
            & 158M & $16\times16\times16$
            & \oursbest{29.13}
            & \oursbest{0.85}
            & \oursbest{0.89} \\

            & 107M & $16\times16\times8$
            & 24.53 & 0.74 & 0.96 \\

            & 856M & $16\times16\times4$
            & 22.98 & 0.66 & 0.92 \\

            \bottomrule
        \end{tabular}%
    }
    \caption{Tokenizer performance on the ImageNet@256 validation set.}    
    \label{table tokenizer performance}
\end{table}

\begin{table}[t]
    \centering
    \small
    \setlength{\tabcolsep}{3pt}
    \renewcommand{\arraystretch}{1.1}
    \resizebox{\columnwidth}{!}{%
        \begin{tabular}{lccccc}
            \toprule
            Tokenizer & Latent shape
            & PSNR$\uparrow$ & SSIM$\uparrow$
            & rFID$\downarrow$ & gFID$\downarrow$ \\
            \midrule
            w/o perturbation
            & \multirow{3}{*}{$16\times16\times8$}
            & 23.60 & 0.69 & 4.75 & 14.34\\
            w/o duplication
            & & 20.73 & 0.59 & 2.07 & 15.23\\
            \cdashline{1-1}
            \cdashline{3-6}
            Full
            & & \textbf{24.53} & \textbf{0.74} & \textbf{0.96} & \textbf{10.55}\\
            \bottomrule
        \end{tabular}%
    }
    \caption{Ablation study. Reconstruction performance comparison on the ImageNet@256 validation set. Generation fidelity on ImageNet@256 50K, with all models in the \texttt{base} configuration, trained for 300 epochs without CFG.}   
    \label{tab3 ablation study}
    \vspace{-3mm}
\end{table}

\subsection{Ablation Study}

In this section, we conduct ablation studies to investigate the effectiveness of our two proposed design strategies: sample position perturbation and duplication (multiple grid reads), evaluating their individual and combined contributions to both tokenizer reconstruction fidelity and downstream image generation performance. A comprehensive summary of the ablation results is provided in Table \ref{tab3 ablation study}. 

\noindent \textbf{Perturbation benefits distribution level alignment}. Intuitively, introducing perturbation would appear detrimental to reconstruction performance, since such mechanisms are conventionally designed to sacrifice faithful training data alignment a little bit to mitigate overfitting and thereby guarantee the model’s generalization ability. However, for the reconstruction task on ImageNet@256, the model without perturbation is significantly outperformed by its perturbation-augmented counterpart in both low-level pixel-wise accuracy and high-level distribution alignment. This could be interpreted as indicating that the perturbation operation may function as some sort of regularization~\citep{10377401} in the latent representation space. 

The introduction of perturbation can further yield substantial benefits for downstream image generation tasks. Specifically, it pre-constructs an error tolerance margin for the plausible samples produced by generation models, even when these models are under-fitted to the target distribution or constrained to limited representation capacity due to insufficient model complexity. This advantage is empirically validated: our models, which are built on the widely adopted DiT training protocol, exhibit both faster convergence and superior generation quality in the 130M-parameter \texttt{base} setting. 

It may be less convincing to attribute the large gap in generation performance between models built on tokenizers with and without perturbation to this operation. In Table~\ref{tab3 ablation study}, the tokenizer without perturbation also has a considerably worse rFID than its perturbed counterpart (4.75 vs. 0.96). To examine this issue, we conduct a further ablation experiment on the less complicated CIFAR10 dataset to ensure that both tokenizers can faithfully reconstruct the target image distribution. As shown in Table~\ref{tab4 cifar10}, while both tokenizers demonstrate nearly perfect reconstruction (both achieve approximately 35~dB PSNR, 0.99 SSIM and 0.50 rFID), the generation model based on the perturbed tokenizer still outperforms its counterpart, validating the effectiveness of the perturbation operation.

\begin{table}[t]
    \centering
    \small
    \setlength{\tabcolsep}{3pt}
    \renewcommand{\arraystretch}{1.1}
    \resizebox{\columnwidth}{!}{%
        \begin{tabular}{lccccc}
            \toprule
            Tokenizer & Latent shape
            & PSNR$\uparrow$ & SSIM$\uparrow$
            & rFID$\downarrow$ & gFID$\downarrow$ \\
            \midrule
            w/o perturbation
            & \multirow{2}{*}{$8\times8\times8$}
            & 35.29 & 0.99 & 0.52 & 10.06\\
            Full
            & & 34.63 & 0.99 & 0.48 & 6.25\\
            \bottomrule
        \end{tabular}%
    }
    \caption{Further validation of perturbation effectiveness with approximately the same reconstruction fidelity on the less complicated CIFAR10 dataset. For generation, we use the \texttt{tiny} configuration (hidden dimension of 256, 4 attention heads, and 8 Transformer layers; approximately 10M parameters). }    
    \label{tab4 cifar10}
    \vspace{-3mm}
\end{table}

\noindent \textbf{Duplication guarantees representation upper bound and provides compact latent space for generation}. As shown in table \ref{tab3 ablation study}, while perturbation benefits distributional level alignment, duplication mainly focuses on improving the low level pixel-wise precision of reconstructions. Without duplication, the limited representational space of the intermediate feature grids can only capture basic image layout structures, demonstrating lower PSNR and SSIM than the full model. 

Furthermore, the improved reconstruction fidelity makes compact latent representations more viable for generative modeling, enabling the synthesis of high-quality images while matching or even surpassing the performance of state-of-the-art generative models under substantially smaller model budgets.
\section{Discussion and Conclusion}

\subsection{Is it simply memorizing training data?}

\begin{figure}
    \centering
    \includegraphics[width=1.0\linewidth]{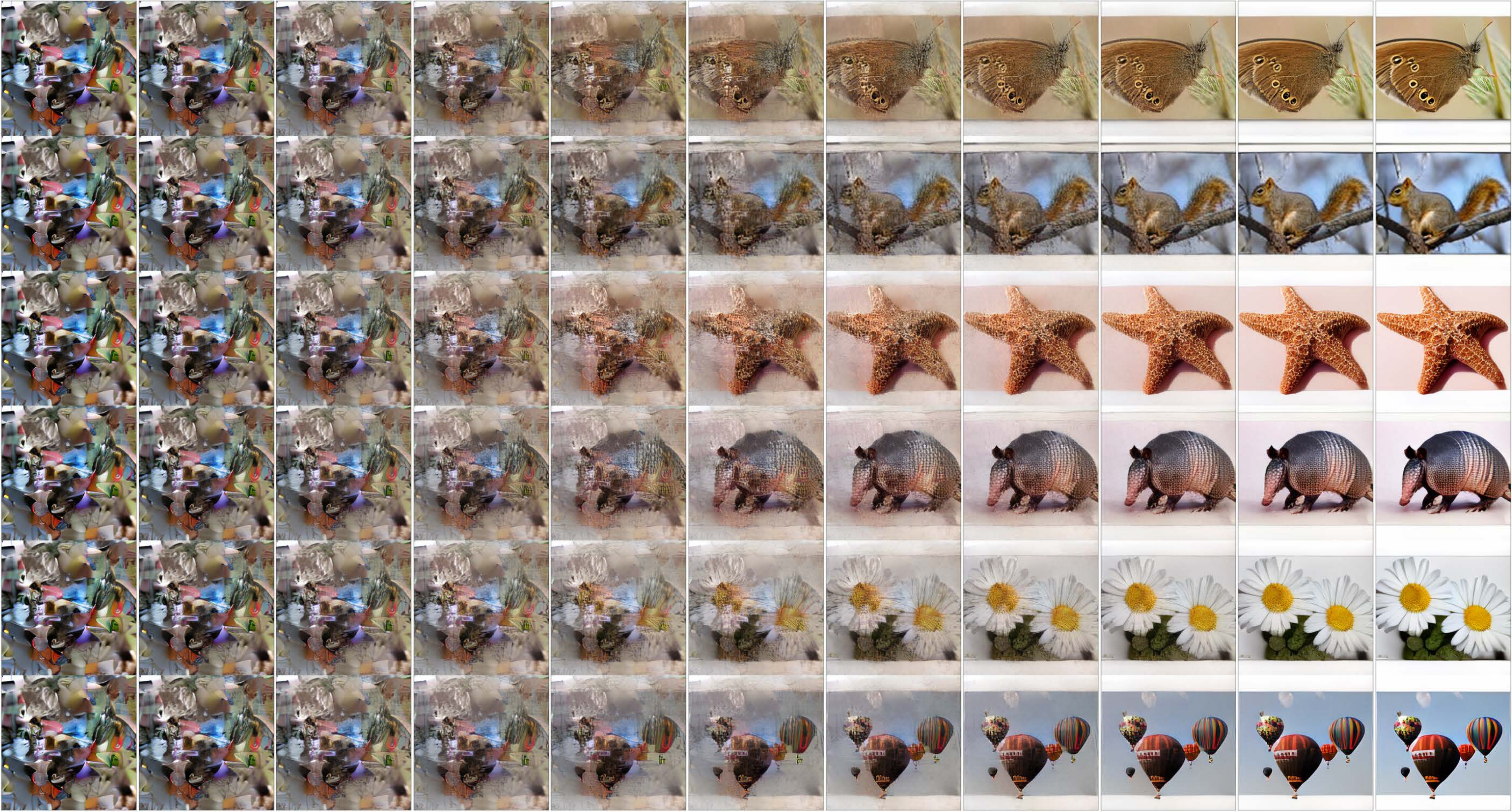}
    \caption{Visualization of the denoising trajectories under different class-label conditions, starting from the same initial noise. Despite varying class labels, the generated images consistently preserve the spatial layout encoded in the initial noise.}
    \label{Is it memorizing}
    \vspace{-4mm}
\end{figure}

With a more compact latent representation, one may reasonably question whether the generative model tends to memorize training samples rather than synthesize novel images. In particular, the model might disregard the structural information or potential spatial layout encoded in the initial noise, instead relying on memorized training examples to produce its outputs. To investigate this possibility, we fix the initial noise and generate images under different class-label conditions. As illustrated in Figure \ref{Is it memorizing}, the generation process consistently preserves the spatial layout encoded in the initial noise. This observation suggests that our model retains and utilizes structural information from the initial noise rather than simply memorizing and reproducing training samples.

Following common evaluation practices, we further investigate potential memorization by comparing generated samples against their top-10 nearest neighbors from the training dataset, using \(L_1\), \(L_2\), and cosine distances in the encoded latent space. Our results suggest that the generative models do not simply reproduce existing training samples. Given the substantial scale of the training data's latent space (approximately 2,623.8M latent elements in the case of $16 \times 16 \times 4$), memorizing the entire training distribution would be particularly challenging for models with only 130M or 675M parameters. Additional qualitative comparisons and visualizations are provided in the supplementary materials.

\vspace{-2mm}
\subsection{Impact of sample steps}
We investigate the impact of the number of function evaluations (NFE), i.e., the number of sampling steps, on generation quality, as illustrated in Figure \ref{fig:teaser} bottom right. Our generative models exhibit strong robustness to variations in NFE. Notably, compared with the commonly adopted setting of 250 sampling steps, our models require only 25 steps to achieve comparable or even superior generation quality in terms of gFID. This reduction in sampling steps translates into an approximately 10-fold improvement in sampling efficiency, substantially accelerating the image generation process. Additional qualitative comparisons and visualizations with REPA and LightningDiT are provided in the supplementary materials.

\vspace{-1mm}
\subsection{Conclusion}
We present \textbf{CoordAE}, a novel image tokenizer that represents images as sampling coordinates in feature grids. With perturbation and duplication strategies, both reconstruction and generation demonstrate superior performance. Specifically, CoordAE based image generation models built upon common DiT architectures achieve faster training convergency and require fewer sampling steps for State Of The Art generation quality. We believe that \textbf{CoordAE} is not strictly constrained to static image representation. With some architectural adaptations, the framework can be extended to dynamic video and 3D/4D scene scenarios. We hope CoordAE can provide insight and contribute a modest yet tangible advance to the current research frontier.



\section*{LLM Usage Statement}
During the preparation of this manuscript, we used OpenAI's GPT models solely for language polishing, specifically to improve grammar, readability, and fluency. No LLMs were used to generate scientific ideas, research designs, experimental analyses, or core text. All LLM-assisted edits were thoroughly reviewed and revised by the authors, who take full responsibility for the content of this paper.
{
    \small
    \bibliographystyle{ieeenat_fullname}
    \bibliography{main}

@String(CVPR= {IEEE Conf. Comput. Vis. Pattern Recog.})

@String(ICCV= {Int. Conf. Comput. Vis.})

@String(CVPR  = {CVPR})

@String(ICCV  = {ICCV})

@article{kingma2013auto,
	title={Auto-encoding variational bayes},
	author={Kingma, Diederik P and Welling, Max},
	journal={arXiv preprint arXiv:1312.6114},
	year={2013}
}

@article{van2017neural,
	title={Neural discrete representation learning},
	author={Van Den Oord, Aaron and Vinyals, Oriol and others},
	journal={Advances in neural information processing systems},
	volume={30},
	year={2017}
}

@inproceedings{esser2021taming,
	title={Taming transformers for high-resolution image synthesis},
	author={Esser, Patrick and Rombach, Robin and Ommer, Bjorn},
	booktitle={Proceedings of the IEEE/CVF conference on computer vision and pattern recognition},
	pages={12873--12883},
	year={2021}
}

@inproceedings{yao2025reconstruction,
	title={Reconstruction vs. generation: Taming optimization dilemma in latent diffusion models},
	author={Yao, Jingfeng and Yang, Bin and Wang, Xinggang},
	booktitle={2025 IEEE/CVF Conference on Computer Vision and Pattern Recognition (CVPR)},
	pages={15703--15712},
	year={2025},
	organization={IEEE}
}

@inproceedings{rombach2022high,
	title={High-resolution image synthesis with latent diffusion models},
	author={Rombach, Robin and Blattmann, Andreas and Lorenz, Dominik and Esser, Patrick and Ommer, Bj{\"o}rn},
	booktitle={2022 IEEE/CVF conference on computer vision and pattern recognition (CVPR)},
	pages={10674--10685},
	year={2022},
	organization={ieee}
}

@inproceedings{podell2024sdxl,
	title={Sdxl: Improving latent diffusion models for high-resolution image synthesis},
	author={Podell, Dustin and English, Zion and Lacey, Kyle and Blattmann, Andreas and Dockhorn, Tim and M{\"u}ller, Jonas and Penna, Joe and Rombach, Robin},
	booktitle={International Conference on Learning Representations},
	volume={2024},
	pages={1862--1874},
	year={2024}
}

@inproceedings{brooks2023instructpix2pix,
	title={Instructpix2pix: Learning to follow image editing instructions},
	author={Brooks, Tim and Holynski, Aleksander and Efros, Alexei A},
	booktitle={2023 IEEE/CVF Conference on Computer Vision and Pattern Recognition (CVPR)},
	pages={18392--18402},
	year={2023},
	organization={IEEE}
}

@inproceedings{peebles2023scalable,
	title={Scalable diffusion models with transformers},
	author={Peebles, William and Xie, Saining},
	booktitle={2023 IEEE/CVF International Conference on Computer Vision (ICCV)},
	pages={4172--4182},
	year={2023},
	organization={IEEE}
}

@article{ma2024sit,
	title={SiT: Exploring Flow and Diffusion-based Generative Models with Scalable Interpolant Transformers},
	author={Nanye Ma and Mark Goldstein and Michael S. Albergo and Nicholas M. Boffi and Eric Vanden-Eijnden and Saining Xie},
	year={2024},
	eprint={2401.08740},
	archivePrefix={arXiv},
	primaryClass={cs.CV}
}

@inproceedings{li2026unif,
  title={UniF2ace: A Unified Fine-grained Face Understanding and Generation Model},
  author={Li, Junzhe and Zhou, Sifan and Guo, Liya and Qiu, Xuerui and Xu, Linrui and Long, TingTing and Fan, Chun and Li, Ming and Fan, Hehe and Liu, Jun and others},
  booktitle={International Conference on Learning Representations},
  volume={2026},
  pages={144143--144169},
  year={2026}
}

@article{tian2024visual,
	title={Visual autoregressive modeling: Scalable image generation via next-scale prediction},
	author={Tian, Keyu and Jiang, Yi and Yuan, Zehuan and Peng, Bingyue and Wang, Liwei},
	journal={Advances in neural information processing systems},
	volume={37},
	pages={84839--84865},
	year={2024}
}

@article{sun2024autoregressive,
	title={Autoregressive model beats diffusion: Llama for scalable image generation},
	author={Sun, Peize and Jiang, Yi and Chen, Shoufa and Zhang, Shilong and Peng, Bingyue and Luo, Ping and Yuan, Zehuan},
	journal={arXiv preprint arXiv:2406.06525},
	year={2024}
}

@inproceedings{yu2024language,
	title={Language model beats diffusion-tokenizer is key to visual generation},
	author={Yu, Lijun and Lezama, Jos{\'e} and Gundavarapu, Nitesh Bharadwaj and Versari, Luca and Sohn, Kihyuk and Minnen, David and Cheng, Yong and Gupta, Agrim and Gu, Xiuye and Hauptmann, Alexander G and others},
	booktitle={International Conference on Learning Representations},
	volume={2024},
	pages={765--783},
	year={2024}
}

@article{zeng2026mactok,
	title={MacTok: Robust Continuous Tokenization for Image Generation},
	author={Zeng, Hengyu and Gao, Xin and Li, Guanghao and Yan, Yuxiang and Ruan, Jiaoyang and Ma, Junpeng and Wang, Haoyu Albert and Pu, Jian},
	journal={arXiv preprint arXiv:2603.29634},
	year={2026}
}

@article{chu2026end,
	title={End-to-end autoregressive image generation with 1d semantic tokenizer},
	author={Chu, Wenda and Zhang, Bingliang and Han, Jiaqi and Li, Yizhuo and Yang, Linjie and Yue, Yisong and Guo, Qiushan},
	journal={arXiv preprint arXiv:2605.00503},
	year={2026}
}

@article{wang2026dit,
  title={Why Do DiT Editors Drift? Plug-and-Play Low Frequency Alignment in VAE Latent Space},
  author={Wang, Xiaoce and Zhou, Sifan and Wang, Kaifei and Xu, Leli and Qiu, Xuerui and He, Tao and Li, Ming},
  journal={arXiv preprint arXiv:2605.08250},
  year={2026}
}

@inproceedings{chen2025softvqvae,
    title={SoftVQ-VAE: Efficient 1-Dimensional Continuous Tokenizer},
    author={Hao Chen and Ze Wang and Xiang Li and Ximeng Sun and Fangyi Chen and Jiang Liu and Jindong Wang and Bhiksha Raj and Zicheng Liu and Emad Barsoum},
    booktitle={CVPR},
    year={2025},
}

@inproceedings{li2026back,
	title={Back to basics: Let denoising generative models denoise},
	author={Li, Tianhong and He, Kaiming},
	booktitle={Proceedings of the IEEE/CVF Conference on Computer Vision and Pattern Recognition},
	pages={36115--36125},
	year={2026}
}

@article{lipman2022flow,
	title={Flow matching for generative modeling},
	author={Lipman, Yaron and Chen, Ricky TQ and Ben-Hamu, Heli and Nickel, Maximilian and Le, Matt},
	journal={arXiv preprint arXiv:2210.02747},
	year={2022}
}

@inproceedings{
	esser2024scaling,
	title={Scaling Rectified Flow Transformers for High-Resolution Image Synthesis},
	author={Patrick Esser and Sumith Kulal and Andreas Blattmann and Rahim Entezari and Jonas M{\"u}ller and Harry Saini and Yam Levi and Dominik Lorenz and Axel Sauer and Frederic Boesel and Dustin Podell and Tim Dockhorn and Zion English and Robin Rombach},
	booktitle={Forty-first International Conference on Machine Learning},
	year={2024},
	url={https://openreview.net/forum?id=FPnUhsQJ5B}
}

@article{li2024autoregressive,
	title={Autoregressive image generation without vector quantization},
	author={Li, Tianhong and Tian, Yonglong and Li, He and Deng, Mingyang and He, Kaiming},
	journal={Advances in Neural Information Processing Systems},
	volume={37},
	pages={56424--56445},
	year={2024}
}

@misc{yang2026representationfrechetlossvisual,
	title={Representation Fr\'echet Loss for Visual Generation}, 
	author={Jiawei Yang and Zhengyang Geng and Xuan Ju and Yonglong Tian and Yue Wang},
	year={2026},
	eprint={2604.28190},
	archivePrefix={arXiv},
	primaryClass={cs.CV},
	url={https://arxiv.org/abs/2604.28190}, 
}

@misc{kingma2017adammethodstochasticoptimization,
	title={Adam: A Method for Stochastic Optimization}, 
	author={Diederik P. Kingma and Jimmy Ba},
	year={2017},
	eprint={1412.6980},
	archivePrefix={arXiv},
	primaryClass={cs.LG},
	url={https://arxiv.org/abs/1412.6980}, 
}

@misc{kynkäänniemi2024applyingguidancelimitedinterval,
	title={Applying Guidance in a Limited Interval Improves Sample and Distribution Quality in Diffusion Models}, 
	author={Tuomas Kynkäänniemi and Miika Aittala and Tero Karras and Samuli Laine and Timo Aila and Jaakko Lehtinen},
	year={2024},
	eprint={2404.07724},
	archivePrefix={arXiv},
	primaryClass={cs.CV},
	url={https://arxiv.org/abs/2404.07724}, 
}

@article{weber2024maskbit,
  title={Maskbit: Embedding-free image generation via bit tokens},
  author={Weber, Mark and Yu, Lijun and Yu, Qihang and Deng, Xueqing and Shen, Xiaohui and Cremers, Daniel and Chen, Liang-Chieh},
  journal={arXiv preprint arXiv:2409.16211},
  year={2024}
}

@INPROCEEDINGS{11445446,
  author={Xiong, Tianwei and Liew, Jun Hao and Huang, Zilong and Feng, Jiashi and Liu, Xihui},
  booktitle={2025 IEEE/CVF International Conference on Computer Vision (ICCV)}, 
  title={GigaTok: Scaling Visual Tokenizers to 3 Billion Parameters for Autoregressive Image Generation}, 
  year={2025},
  volume={},
  number={},
  pages={18770-18780},
  doi={10.1109/ICCV51701.2025.01744}
}

@INPROCEEDINGS{11444691,
  author={Shi, Fengyuan and Luo, Zhuoyan and Ge, Yixiao and Yang, Yujiu and Shan, Ying and Wang, Limin},
  booktitle={2025 IEEE/CVF International Conference on Computer Vision (ICCV)}, 
  title={Scalable Image Tokenization with Index Backpropagation Quantization}, 
  year={2025},
  volume={},
  number={},
  pages={16037-16046},
  doi={10.1109/ICCV51701.2025.01488}
}

@INPROCEEDINGS{10377401,
  author={Li, Chenming and Zhang, Daoan and Huang, Wenjian and Zhang, Jianguo},
  booktitle={2023 IEEE/CVF International Conference on Computer Vision (ICCV)}, 
  title={Cross Contrasting Feature Perturbation for Domain Generalization}, 
  year={2023},
  volume={},
  number={},
  pages={1327-1337},
  doi={10.1109/ICCV51070.2023.00128}}

@article{yu2024representation,
  title={Representation alignment for generation: Training diffusion transformers is easier than you think},
  author={Yu, Sihyun and Kwak, Sangkyung and Jang, Huiwon and Jeong, Jongheon and Huang, Jonathan and Shin, Jinwoo and Xie, Saining},
  journal={arXiv preprint arXiv:2410.06940},
  year={2024}
}

@InProceedings{Geng_2026_CVPR,
    author    = {Geng, Zhengyang and Lu, Yiyang and Wu, Zongze and Shechtman, Eli and Kolter, J. Zico and He, Kaiming},
    title     = {Improved Mean Flows: On the Challenges of Fastforward Generative Models},
    booktitle = {Proceedings of the IEEE/CVF Conference on Computer Vision and Pattern Recognition (CVPR)},
    month     = {June},
    year      = {2026},
    pages     = {30467-30476}
}

@misc{lu2026onesteplatentfreeimagegeneration,
      title={One-step Latent-free Image Generation with Pixel Mean Flows}, 
      author={Yiyang Lu and Susie Lu and Qiao Sun and Hanhong Zhao and Zhicheng Jiang and Xianbang Wang and Tianhong Li and Zhengyang Geng and Kaiming He},
      year={2026},
      eprint={2601.22158},
      archivePrefix={arXiv},
      primaryClass={cs.CV},
      url={https://arxiv.org/abs/2601.22158}, 
}

@article{zheng2023fast,
  title={Fast training of diffusion models with masked transformers},
  author={Zheng, Hongkai and Nie, Weili and Vahdat, Arash and Anandkumar, Anima},
  journal={arXiv preprint arXiv:2306.09305},
  year={2023}
}

@article{yao2024fasterdit,
  title={Fasterdit: Towards faster diffusion transformers training without architecture modification},
  author={Yao, Jingfeng and Wang, Cheng and Liu, Wenyu and Wang, Xinggang},
  journal={Advances in Neural Information Processing Systems},
  volume={37},
  pages={56166--56189},
  year={2024}
}

@article{gao2023mdtv2,
  title={Mdtv2: Masked diffusion transformer is a strong image synthesizer},
  author={Gao, Shanghua and Zhou, Pan and Cheng, Ming-Ming and Yan, Shuicheng},
  journal={arXiv preprint arXiv:2303.14389},
  year={2023}
}

@misc{zheng2025diffusiontransformersrepresentationautoencoders,
      title={Diffusion Transformers with Representation Autoencoders}, 
      author={Boyang Zheng and Nanye Ma and Shengbang Tong and Saining Xie},
      year={2025},
      eprint={2510.11690},
      archivePrefix={arXiv},
      primaryClass={cs.CV},
      url={https://arxiv.org/abs/2510.11690}, 
}
}

\clearpage
\clearpage
\setcounter{page}{1}
\maketitlesupplementary
\setcounter{section}{0}
\renewcommand{\thesection}{\Alph{section}}


\section{Comprehensive generation metrics}
We present more evaluation metrics including sFID, precision and Recall rate in Table \ref{Comprehensive evaluation}.

\begin{table}[htbp]
	\centering
	\centering
	\setlength{\tabcolsep}{3pt}
	\renewcommand{\arraystretch}{1.0}
	\resizebox{\columnwidth}{!}{%
		\begin{tabular}{ccccccccc}
			\toprule
			\multicolumn{2}{c}{\multirow{2}[2]{*}{Method}} & \multicolumn{7}{c}{Generation} \\
			\multicolumn{2}{c}{} & Model size↓ & NFE↓  & gFID↓ & gIS↑  & sFID↓ & Prec.↑ & Recall↑ \\
			\midrule
			\multicolumn{2}{c}{JiT-B} & 131M  & $50 \times 2$  & 3.66  & 275.10  &       & 0.82  & 0.50  \\
			\multicolumn{2}{c}{JiT-H} & 953M  & $50 \times 2$  & 1.86  & 303.40  &       & 0.78  & 0.59  \\
			\multicolumn{2}{c}{iMF-XL/2} & 610M  & 1     & 1.72  & 282.00  &       & -     & - \\
			\multicolumn{2}{c}{pMF} & 956M  & 1     & 2.22  & 268.80  &       & -     & - \\
			\hdashline
			\multicolumn{2}{c}{LlamaGen} & 3.1B  &       & 2.18  & 263.30  & 5.97  & 0.81  & 0.58  \\
			\multicolumn{2}{c}{VAR-d30} & 2.0B  & $10 \times 2$  & 1.92  & 365.40  &       & 0.83  & 0.57  \\
			\multicolumn{2}{c}{MAR} & 945M  & $256 \times 2$ & 1.55  & 303.70  &       & 0.81  & 0.62  \\
			\multicolumn{2}{c}{MaskDiT} & \multirow{8}[0]{*}{675M} &       & 2.28  & 276.60  & 5.67  & 0.80  & 0.61  \\
			\multicolumn{2}{c}{DiT} &       & $250 \times 2$ & 2.27  & 278.20  & 4.60  & 0.83  & 0.57  \\
			\multicolumn{2}{c}{SiT} &       & $250 \times 2$ & 2.06  & 270.30  & 4.50  & 0.82  & 0.59  \\
			\multicolumn{2}{c}{REPA} &       & $250 \times 2$ & 1.42  & 305.70  & 4.70  & 0.80  & 0.65  \\
			\multicolumn{2}{c}{FasterDiT} &       &       & 2.03  & 264.00  & 4.63  & 0.81  & 0.60  \\
			\multicolumn{2}{c}{MDTv2} &       &       & 1.58  & 314.70  & 4.52  & 0.79  & 0.65  \\
			\multicolumn{2}{c}{LightningDiT} &       & $250 \times 2$ & 1.35  & 295.30  & 4.15  & 0.79  & 0.65  \\
			\multicolumn{2}{c}{MacTok+SiT-XL} &       & $250 \times 2$ & 1.44  & 302.50  &       & -     & - \\
			\hdashline
			\multirow{6}[1]{*}{Ours} & \multirow{2}[0]{*}{$16 \times 16 \times 16$} & 130M  & \multirow{6}[1]{*}{$50 \times 2$} & 2.55  & 260.06  & 6.79  & 0.79  & 0.57  \\
			&       & 675M  &       & 2.13  & 316.60  & 6.87  & 0.76  & 0.64  \\
			& \multirow{2}[0]{*}{$16 \times 16 \times 8$} & 130M  &       & 2.16  & 271.54  & 5.13  & 0.81  & 0.59  \\
			&       & 675M  &       & 1.46  & 285.11  & 4.96  & 0.77  & 0.65  \\
			& \multirow{2}[1]{*}{$16 \times 16 \times 4$} & 130M  &       & 1.67  & 272.80  & 5.03  & 0.79  & 0.61  \\
			&       & 675M  &       & 1.30  & 285.50  & 4.70  & 0.78  & 0.65  \\
			\bottomrule
		\end{tabular}%
	}
	\caption{More evaluation metrics for generation}
	\label{Comprehensive evaluation}%
\end{table}%

\begin{table}[!htbp]
	\centering
	\setlength{\tabcolsep}{3pt}
	\renewcommand{\arraystretch}{1.0}
	\resizebox{\columnwidth}{!}{%
		\begin{tabular}{cccccc}
			\toprule
			\multirow{2}[2]{*}{} & \multirow{2}[2]{*}{NFE↓} & \multirow{2}[2]{*}{REPA} & \multirow{2}[2]{*}{LightningDiT} & Ours-base & Ours-huge \\
			&       &       &       & \multicolumn{2}{c}{16×16×4} \\
			\midrule
			\multicolumn{2}{c}{Model size} & 675M  & 675M  & 130M  & 675M \\
			\multicolumn{2}{c}{Final generation quality (FID↓)} & 1.42  & 1.35  & 1.67  & 1.30  \\
			\hdashline
			\multirow{8}[0]{*}{NFE(W/O Guidance)} & 5     & 316.92  & 99.24  & 14.08  & 11.65  \\
			& 10    & 100.61  & 27.25  & 11.09  & 8.17  \\
			& 20    & 30.92  & 7.94  & 10.34  & 7.30  \\
			& 40    & 12.83  & 3.50  & 10.27  & 7.00  \\
			& 50    & 10.60  & 2.93  & 10.29  & 6.89  \\
			& 100   & 7.20  & 2.18  & 10.17  & 6.80  \\
			& 200   & 6.05  & 2.08  & 10.11  & 6.87  \\
			& 250   & 5.90  & 2.17  & 10.20  & 6.76  \\
			\hdashline
			\multirow{8}[1]{*}{NFE(W/I Guidance)} & 5     & 283.43  & 69.17  & 18.21  & 2.24  \\
			& 10    & 51.76  & 13.65  & 3.25  & 1.45  \\
			& 20    & 8.51  & 4.41  & 1.71  & 1.36  \\
			& 40    & 2.72  & 2.07  & 1.77  & 1.32  \\
			& 50    & 2.09  & 1.78  & 1.67  & 1.30  \\
			& 100   & 1.49  & 1.39  & 1.66  & 1.34  \\
			& 200   & 1.40  & 1.32  & 1.68  & 1.34 \\
			& 250   & 1.42  & 1.35  & 1.76  & 1.31 \\
			\bottomrule
		\end{tabular}%
	}
	\caption{FID with respect to sampling steps (NFE)}
	\label{nfe_impact}
\end{table}%

\section{More qualitative results}
\label{More qualitative results}

\begin{figure}[h]
	\centering
	\includegraphics[width=1.0\linewidth]{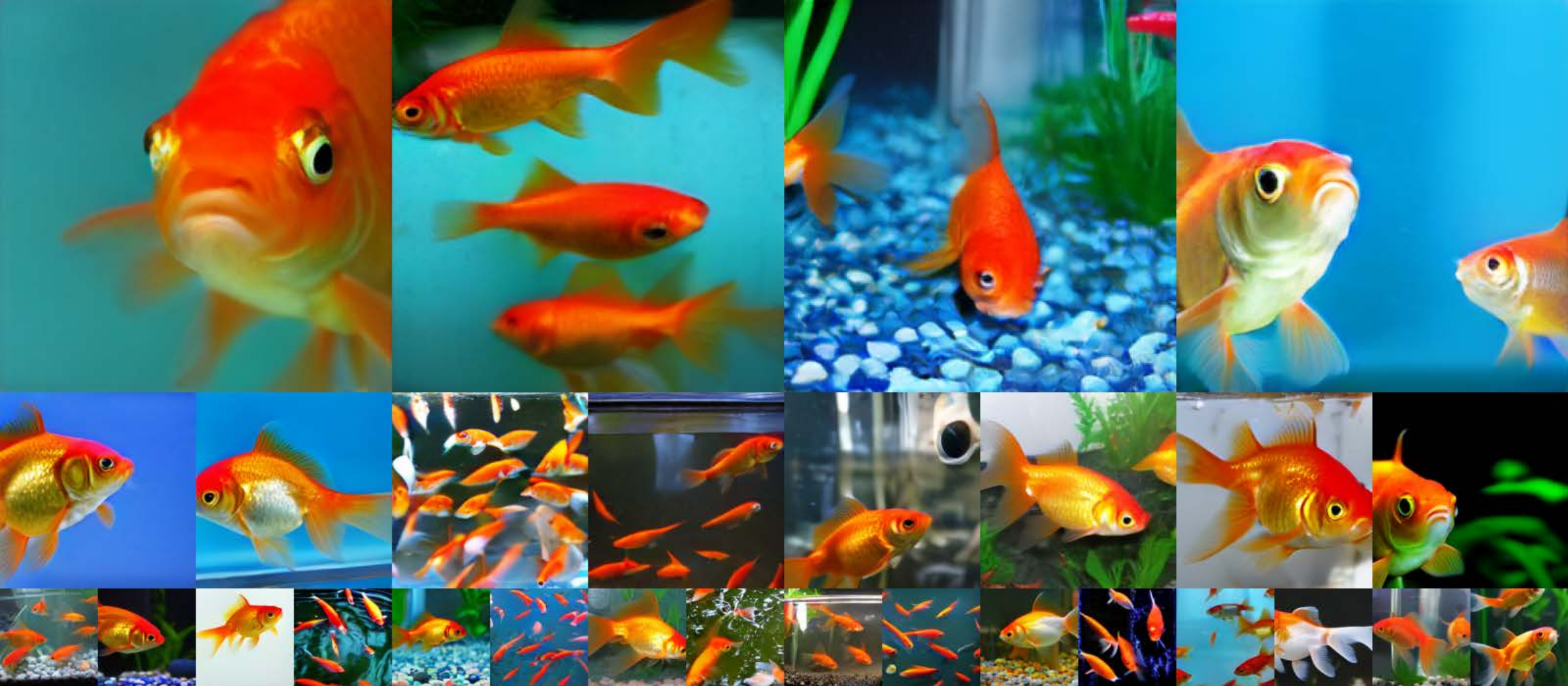}
	\caption{\textbf{Uncurated generation results of our $16 \times 16 \times 4$ } \texttt{base} model. \textit{Set torch.manual\_seed(0) to replicate this generation}. Class label = "goldfish, Carassius auratus" (1) }
\end{figure}

\begin{figure}[h]
	\centering
	\includegraphics[width=1.0\linewidth]{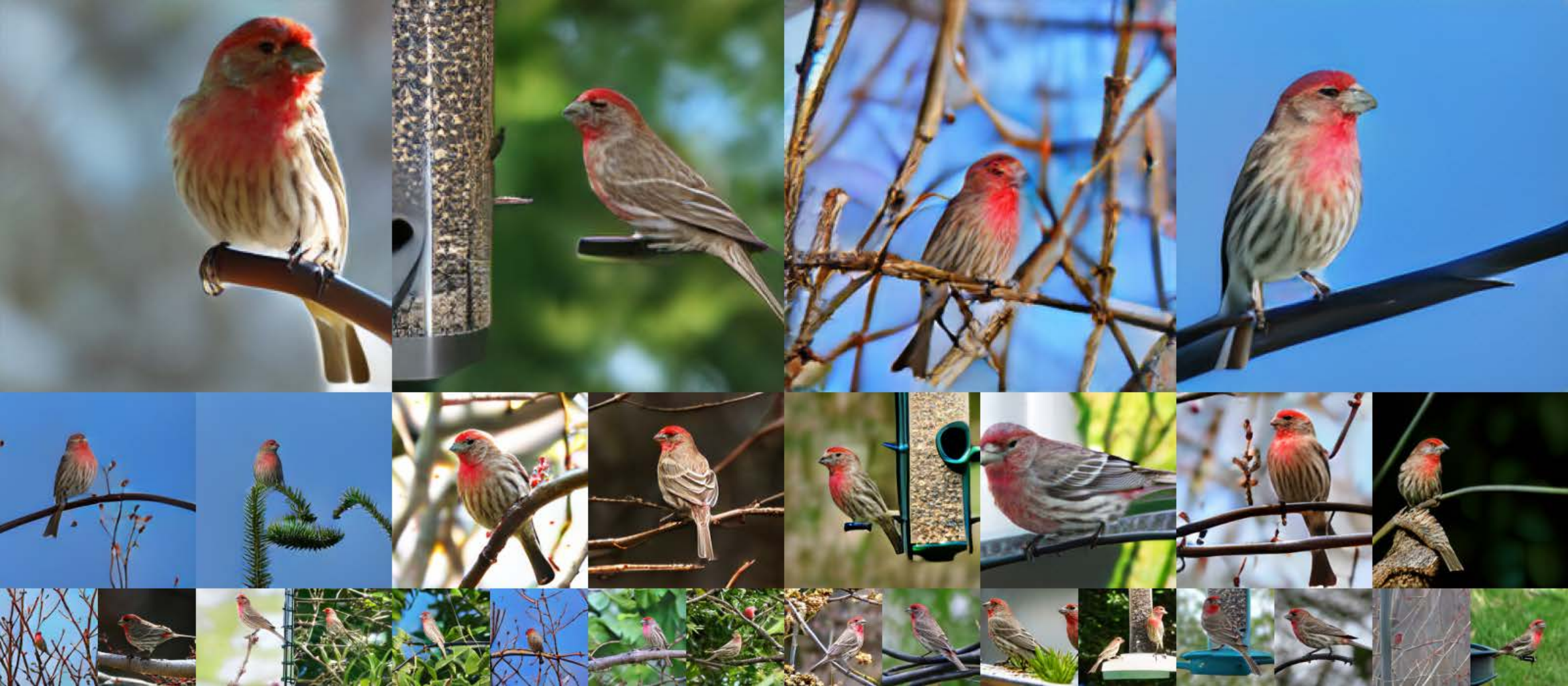}
	\caption{\textbf{Uncurated generation results of our $16 \times 16 \times 4$ } \texttt{base} model. \textit{Set torch.manual\_seed(0) to replicate this generation}. Class label = "house finch, linnet, Carpodacus mexicanus" (12)}
\end{figure}

\begin{figure}[h]
	\centering
	\includegraphics[width=1.0\linewidth]{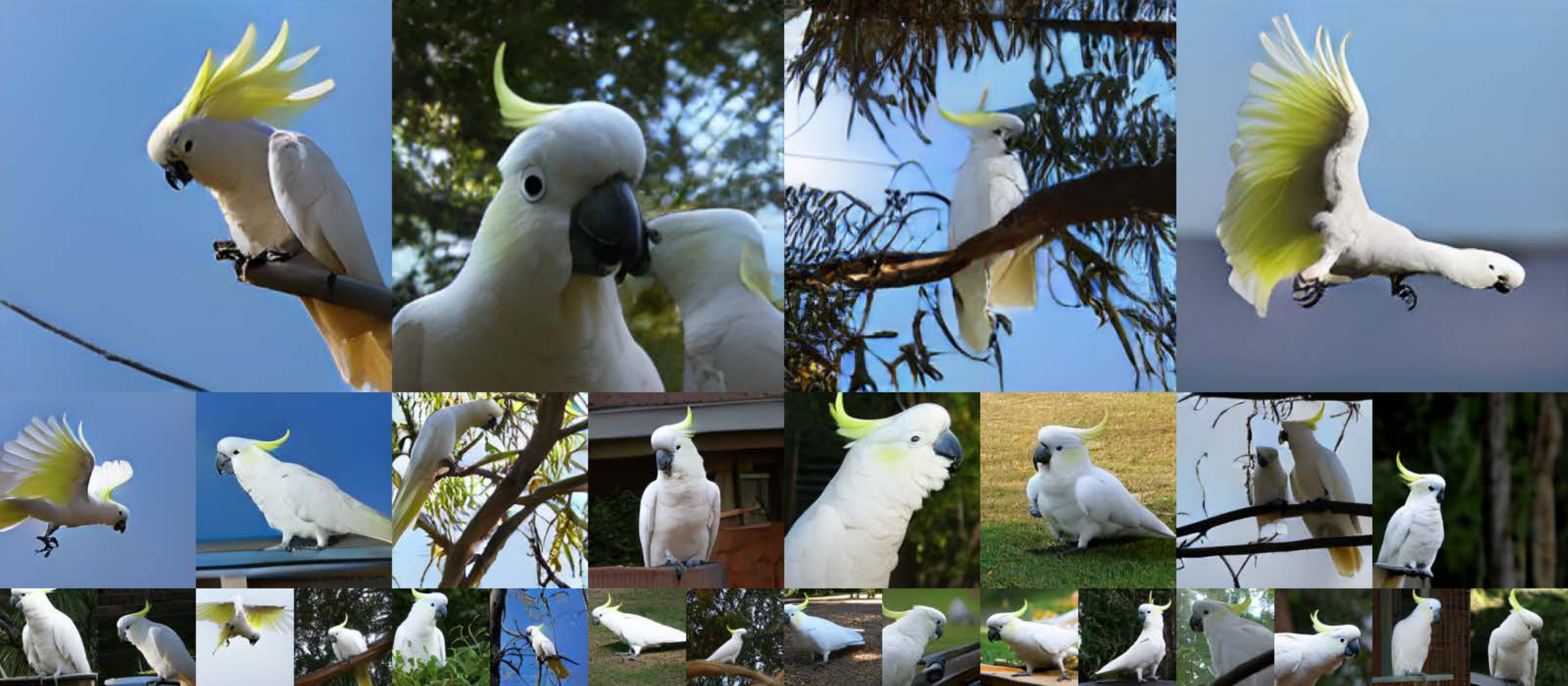}
	\caption{\textbf{Uncurated generation results of our $16 \times 16 \times 4$ } \texttt{base} model. \textit{Set torch.manual\_seed(0) to replicate this generation}. Class label = "sulphur-crested cockatoo, Kakatoe galerita, Cacatua galerita" (89)}
\end{figure}

\begin{figure}[h]
	\centering
	\includegraphics[width=1.0\linewidth]{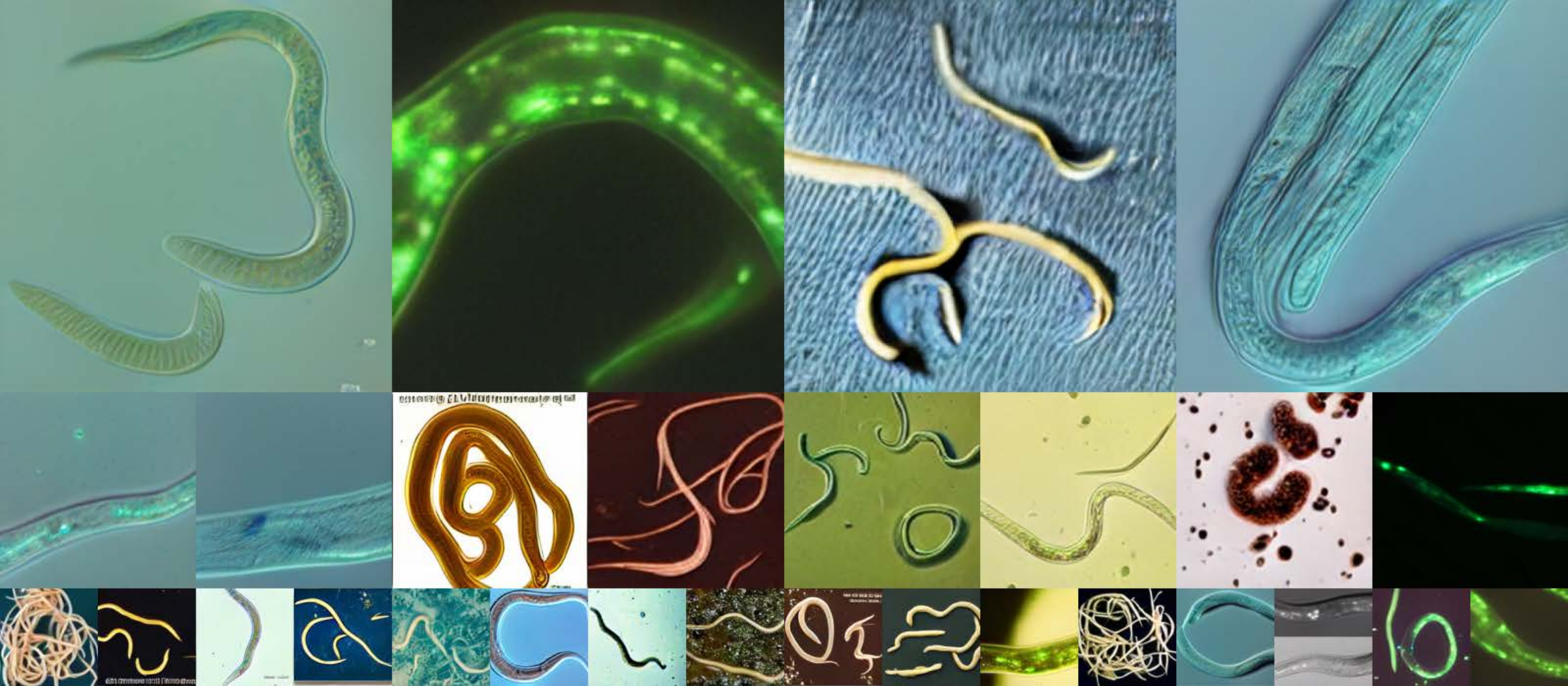}
	\caption{\textbf{Uncurated generation results of our $16 \times 16 \times 4$ } \texttt{base} model. \textit{Set torch.manual\_seed(0) to replicate this generation}. Class label = "nematode, nematode worm, roundworm" (111)}
\end{figure}

\begin{figure}[h]
	\centering
	\includegraphics[width=1.0\linewidth]{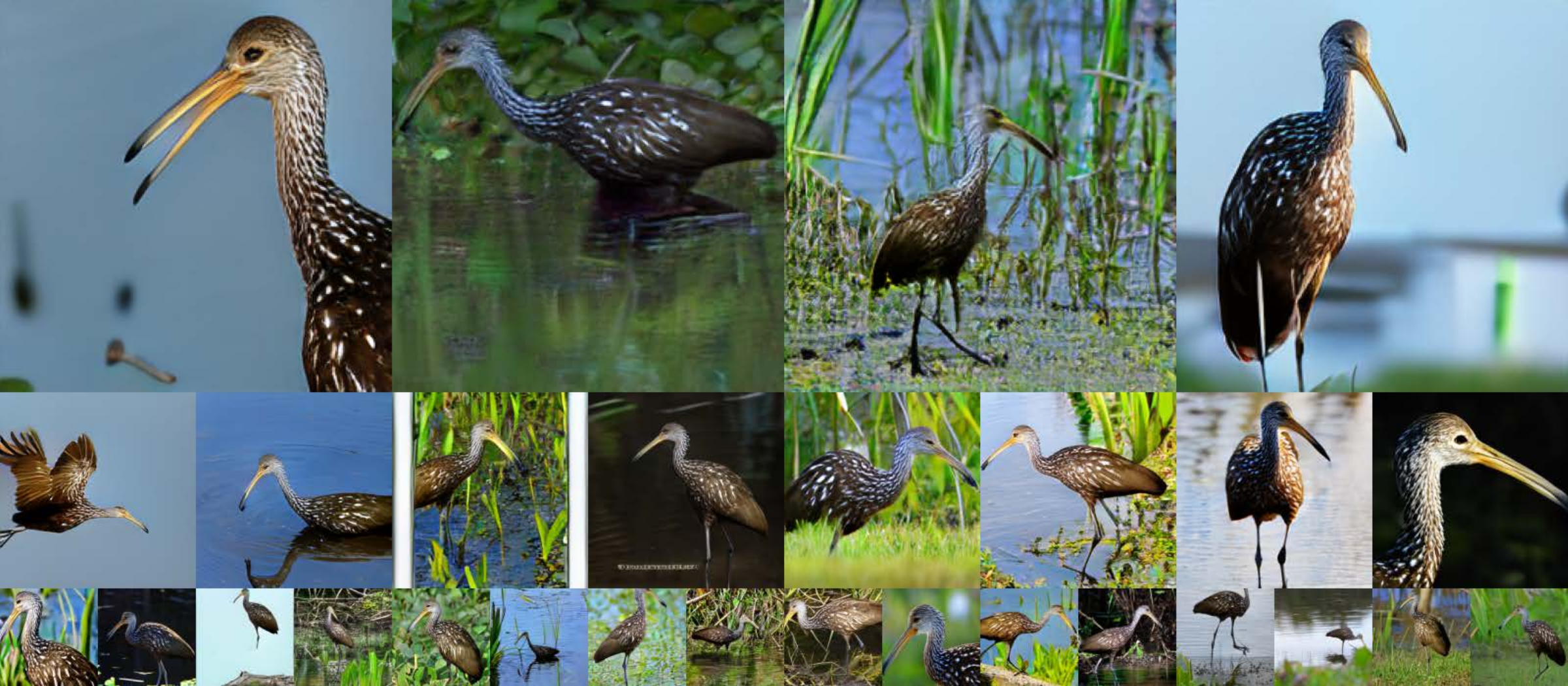}
	\caption{\textbf{Uncurated generation results of our $16 \times 16 \times 4$ } \texttt{base} model. \textit{Set torch.manual\_seed(0) to replicate this generation}. Class label = "limpkin, Aramus pictus" (135)}
\end{figure}

\begin{figure}[h]
	\centering
	\includegraphics[width=1.0\linewidth]{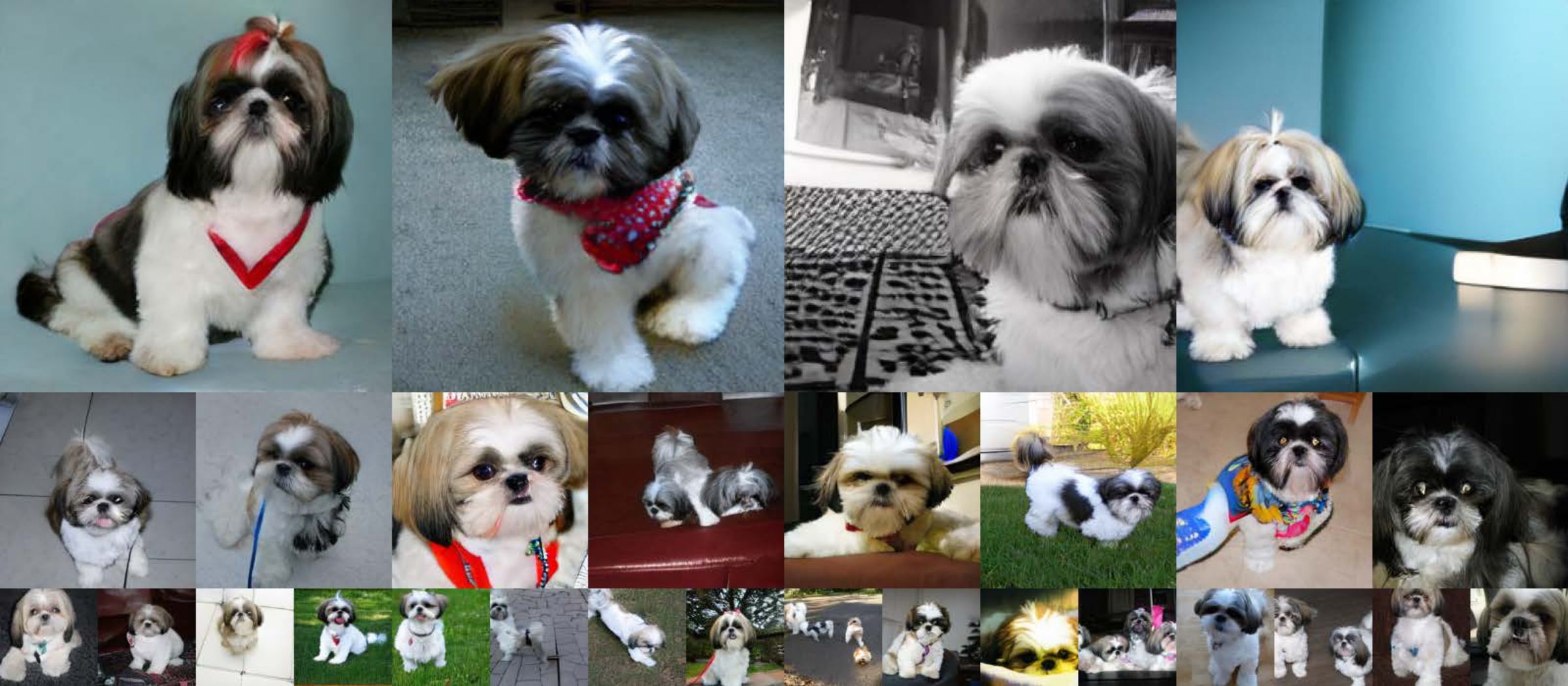}
	\caption{\textbf{Uncurated generation results of our $16 \times 16 \times 4$ } \texttt{base} model. \textit{Set torch.manual\_seed(0) to replicate this generation}. Class label = "Shih-Tzu" (155)}
\end{figure}

\begin{figure}[h]
	\centering
	\includegraphics[width=1.0\linewidth]{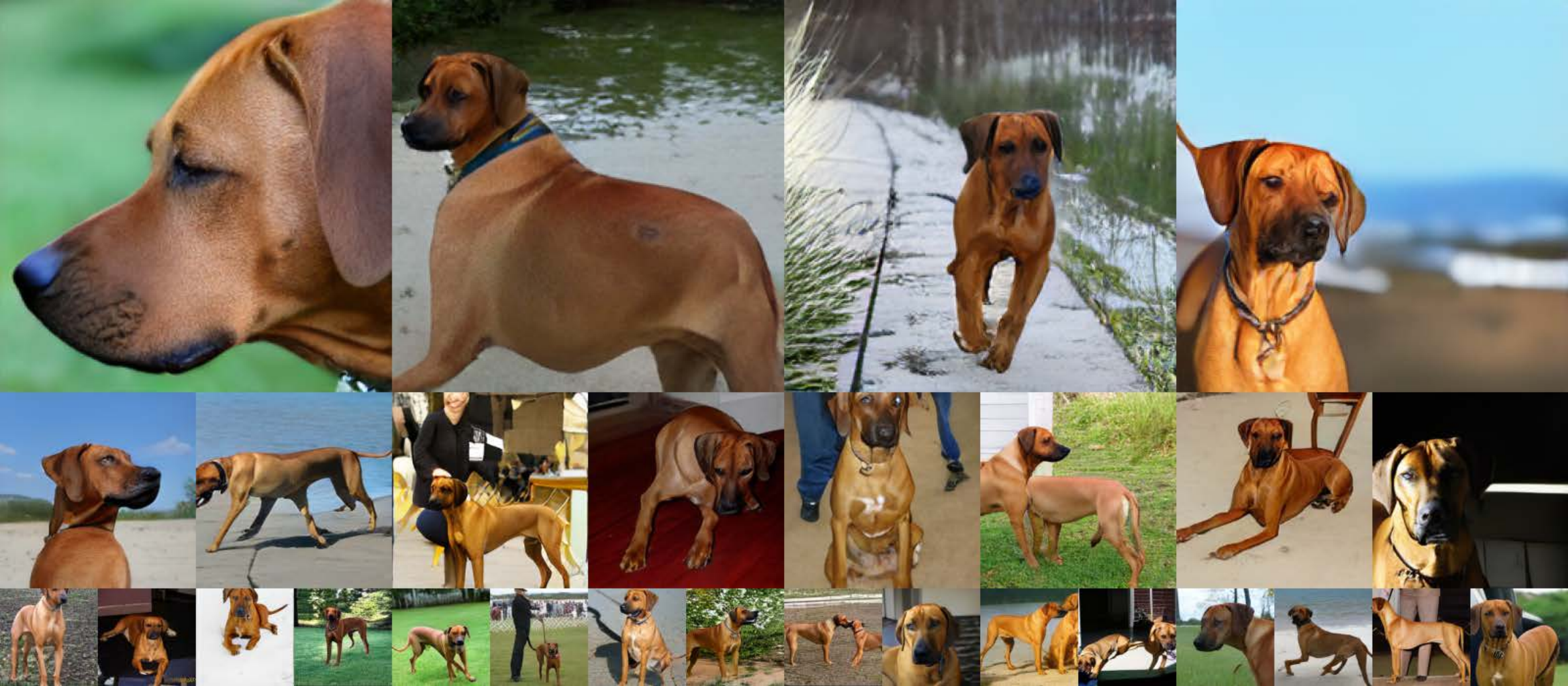}
	\caption{\textbf{Uncurated generation results of our $16 \times 16 \times 4$ } \texttt{base} model. \textit{Set torch.manual\_seed(0) to replicate this generation}. Class label = "Rhodesian ridgeback" (159)}
\end{figure}

\begin{figure}[h]
	\centering
	\includegraphics[width=1.0\linewidth]{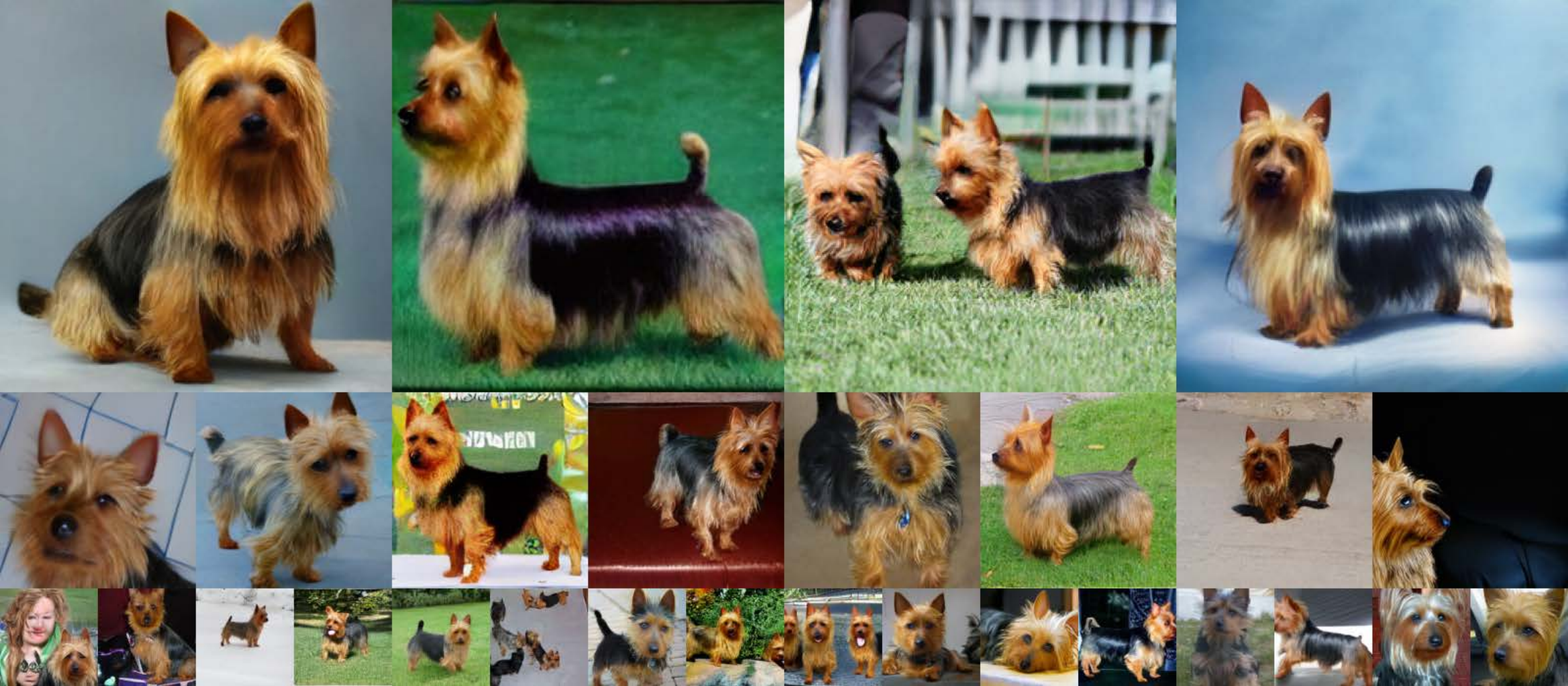}
	\caption{\textbf{Uncurated generation results of our $16 \times 16 \times 4$ } \texttt{base} model. \textit{Set torch.manual\_seed(0) to replicate this generation}. Class label = "Australian terrier" (193)}
\end{figure}

\begin{figure}[h]
	\centering
	\includegraphics[width=1.0\linewidth]{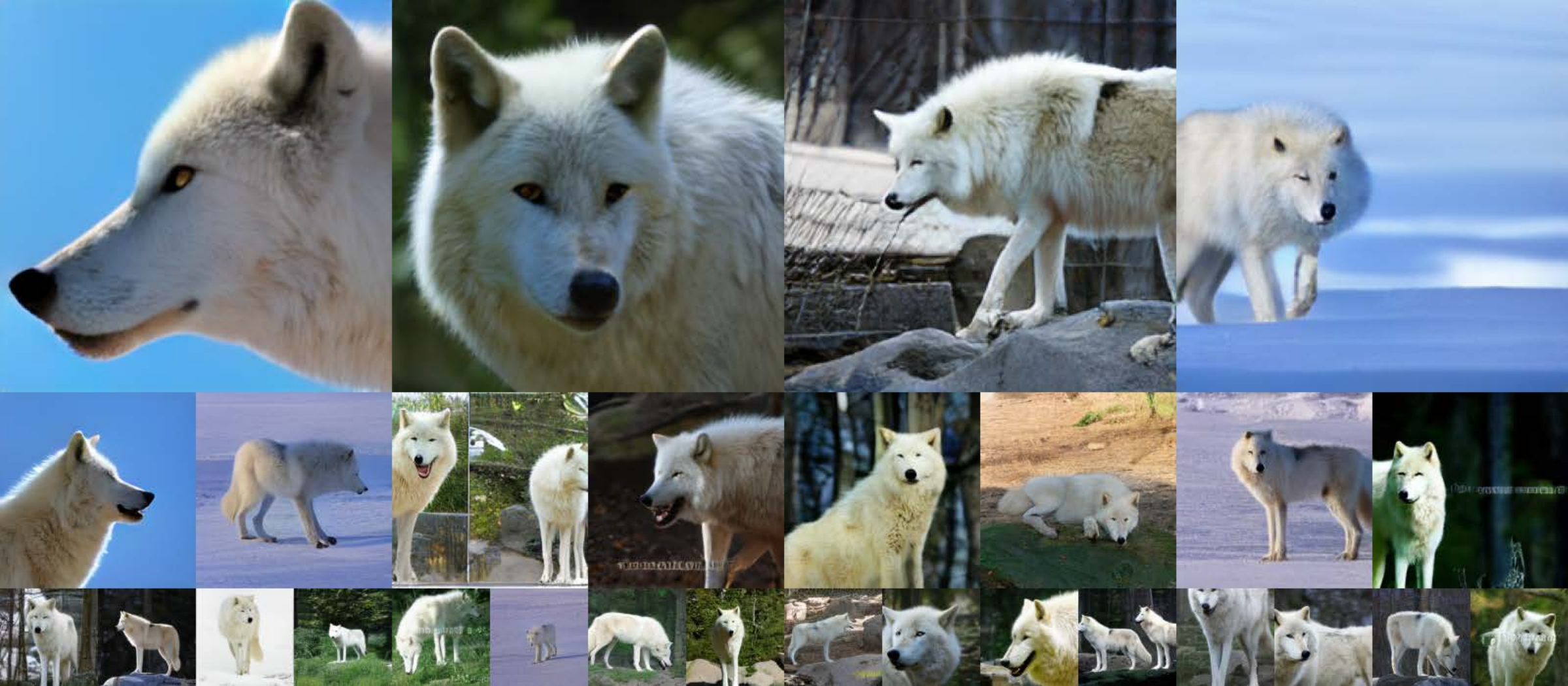}
	\caption{\textbf{Uncurated generation results of our $16 \times 16 \times 4$ } \texttt{base} model. \textit{Set torch.manual\_seed(0) to replicate this generation}. Class label = "white wolf, Arctic wolf, Canis lupus tundrarum" (270)}
\end{figure}

\begin{figure}[h]
	\centering
	\includegraphics[width=1.0\linewidth]{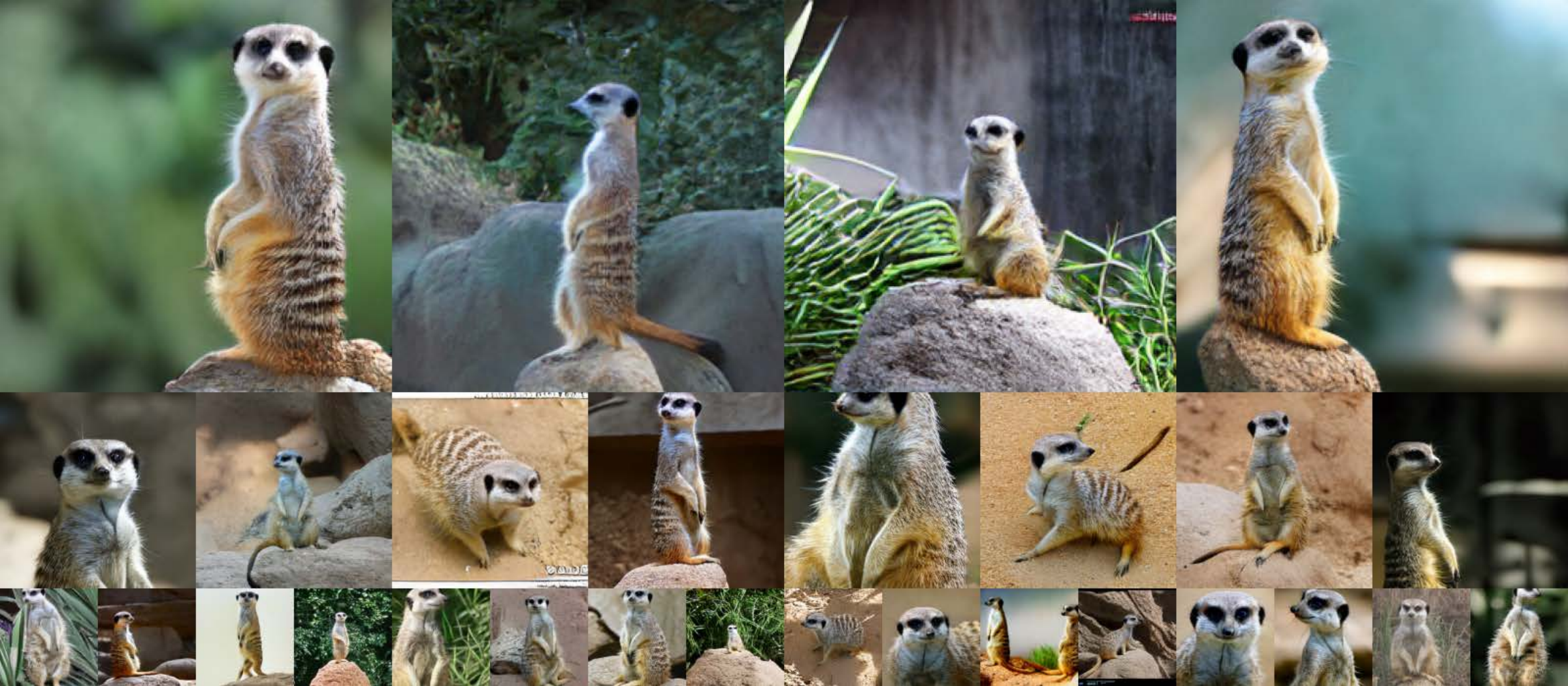}
	\caption{\textbf{Uncurated generation results of our $16 \times 16 \times 4$ } \texttt{base} model. \textit{Set torch.manual\_seed(0) to replicate this generation}. Class label = "meerkat, mierkat" (299)}
\end{figure}

\begin{figure}[h]
	\centering
	\includegraphics[width=1.0\linewidth]{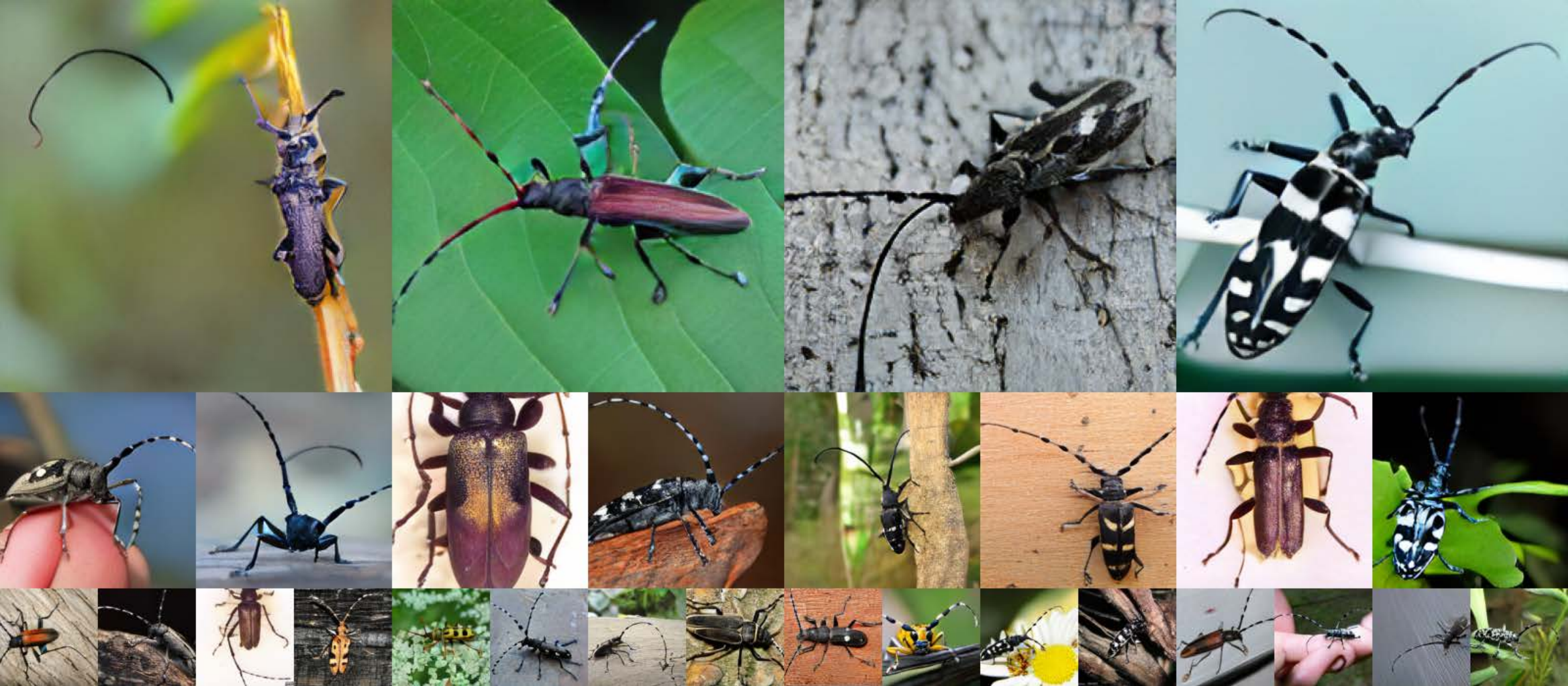}
	\caption{\textbf{Uncurated generation results of our $16 \times 16 \times 4$ } \texttt{base} model. \textit{Set torch.manual\_seed(0) to replicate this generation}. Class label = "leaf beetle, chrysomelid" (303)}
\end{figure}

\begin{figure}[h]
	\centering
	\includegraphics[width=1.0\linewidth]{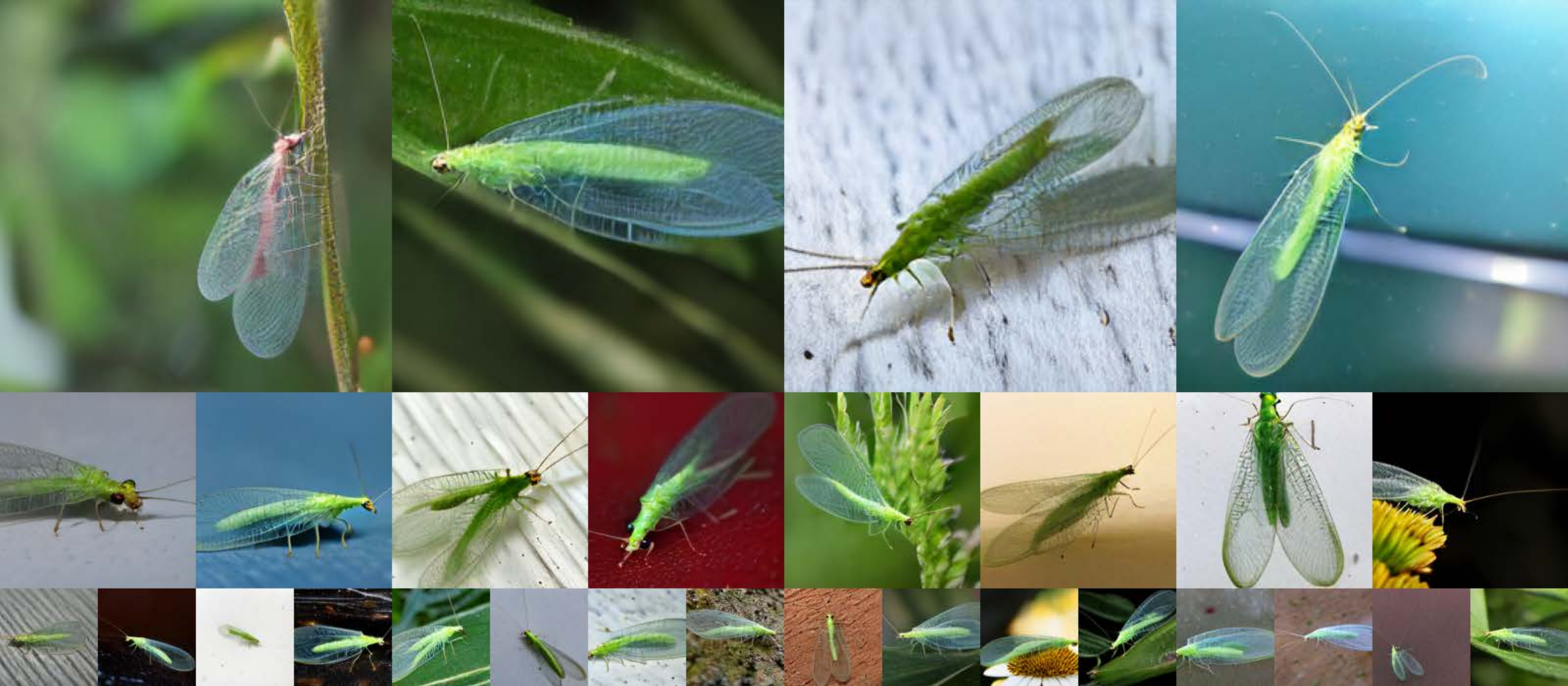}
	\caption{\textbf{Uncurated generation results of our $16 \times 16 \times 4$ } \texttt{base} model. \textit{Set torch.manual\_seed(0) to replicate this generation}. Class label = "lacewing, lacewing fly" (318)}
\end{figure}

\begin{figure}[h]
	\centering
	\includegraphics[width=1.0\linewidth]{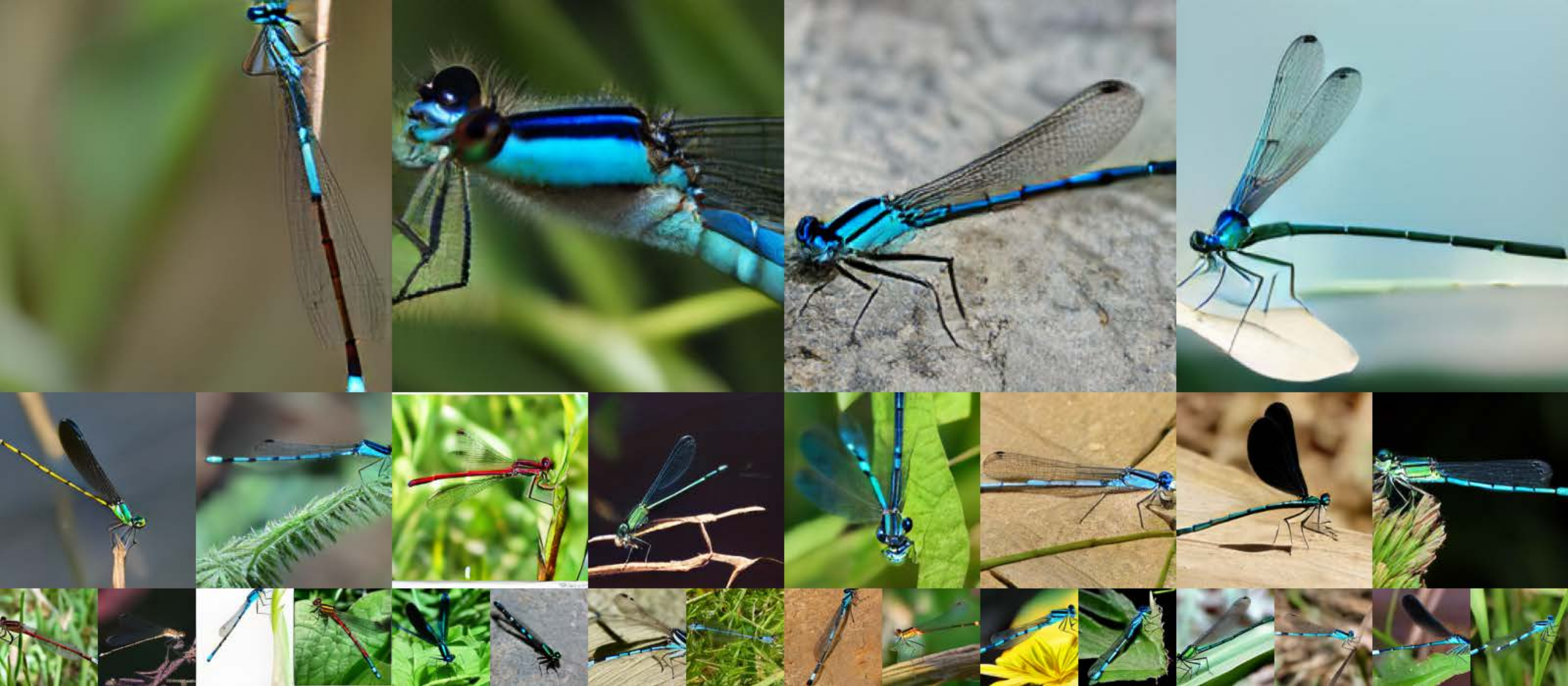}
	\caption{\textbf{Uncurated generation results of our $16 \times 16 \times 4$ } \texttt{base} model. \textit{Set torch.manual\_seed(0) to replicate this generation}. Class label = "damselfly" (320)}
\end{figure}

\begin{figure}[h]
	\centering
	\includegraphics[width=1.0\linewidth]{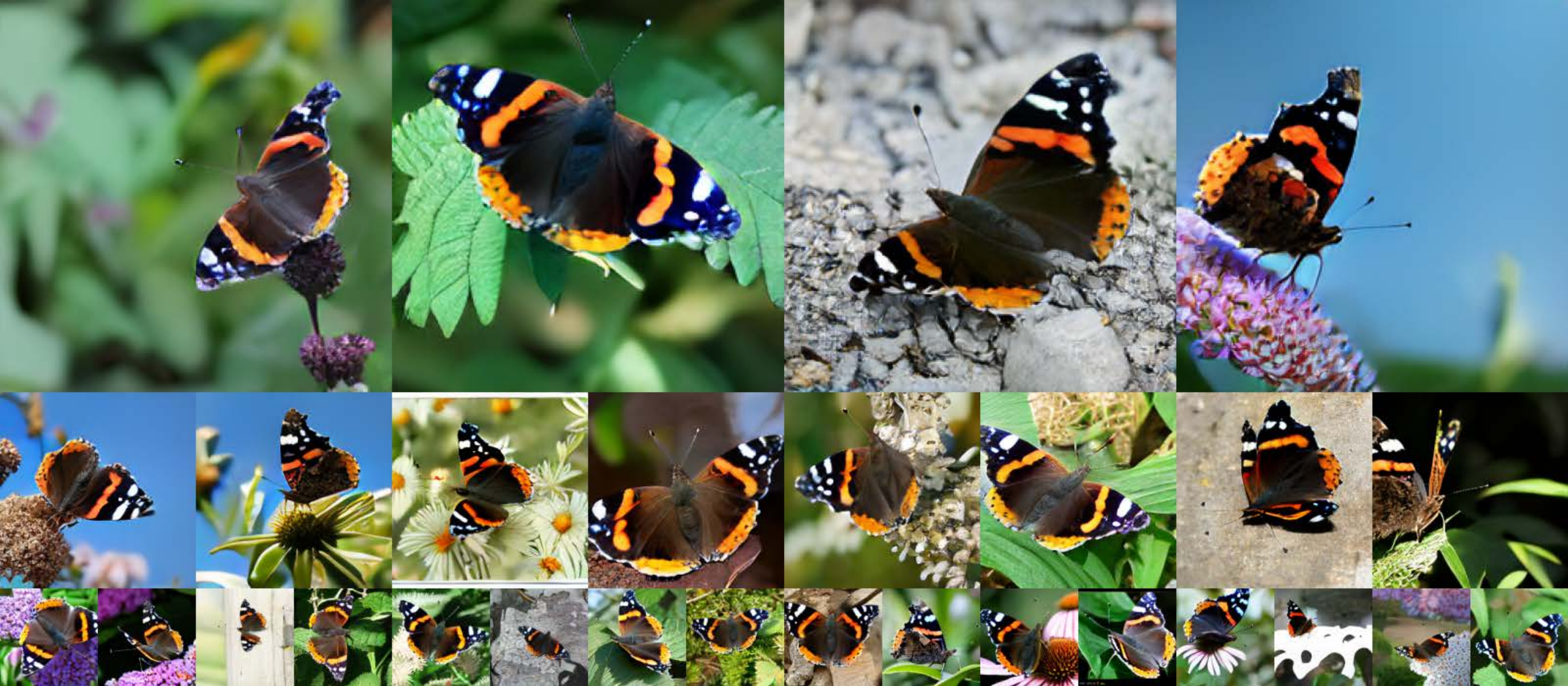}
	\caption{\textbf{Uncurated generation results of our $16 \times 16 \times 4$ } \texttt{base} model. \textit{Set torch.manual\_seed(0) to replicate this generation}. Class label = "admiral" (321)}
\end{figure}

\begin{figure}[h]
	\centering
	\includegraphics[width=1.0\linewidth]{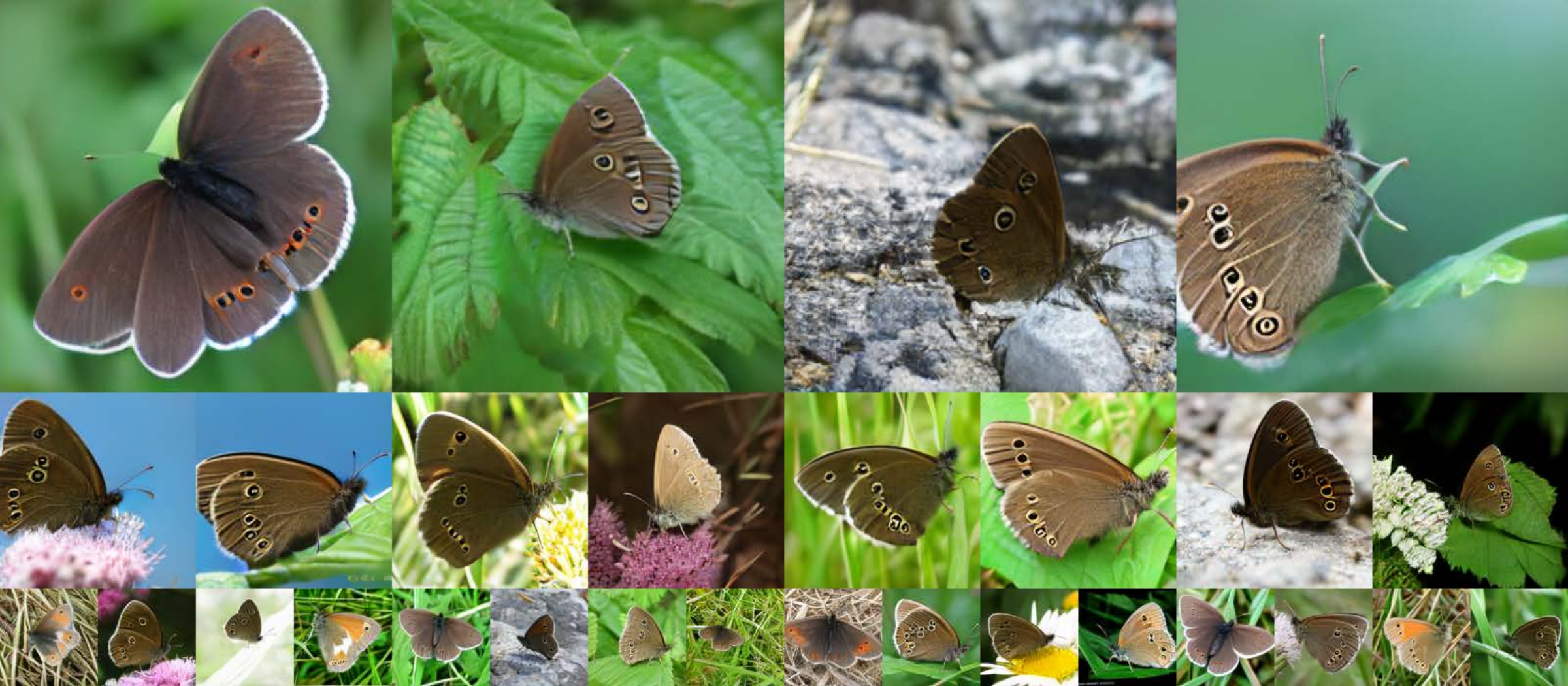}
	\caption{\textbf{Uncurated generation results of our $16 \times 16 \times 4$ } \texttt{base} model. \textit{Set torch.manual\_seed(0) to replicate this generation}. Class label = "ringlet, ringlet butterfly" (322)}
\end{figure}

\begin{figure}[h]
	\centering
	\includegraphics[width=1.0\linewidth]{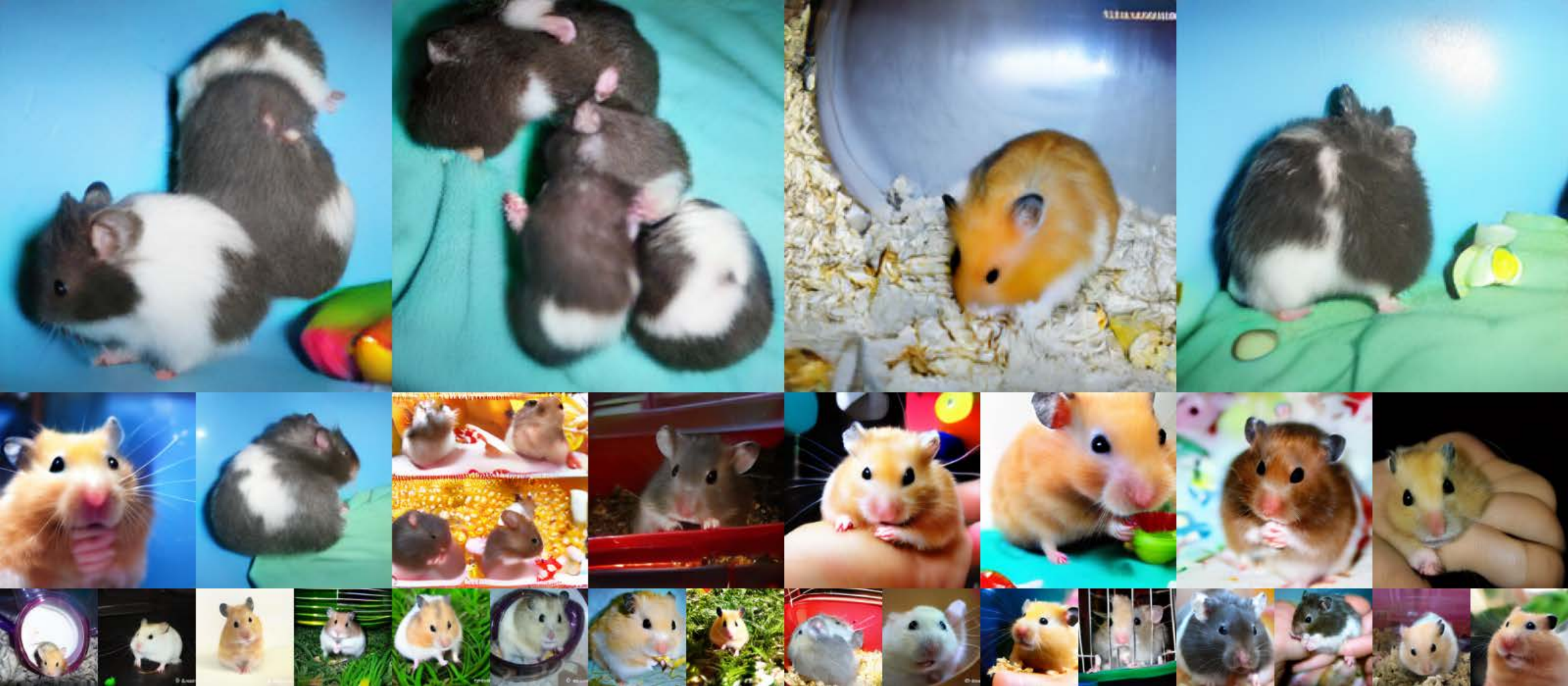}
	\caption{\textbf{Uncurated generation results of our $16 \times 16 \times 4$ } \texttt{base} model. \textit{Set torch.manual\_seed(0) to replicate this generation}. Class label = "hamster" (333)}
\end{figure}

\begin{figure}[h]
	\centering
	\includegraphics[width=1.0\linewidth]{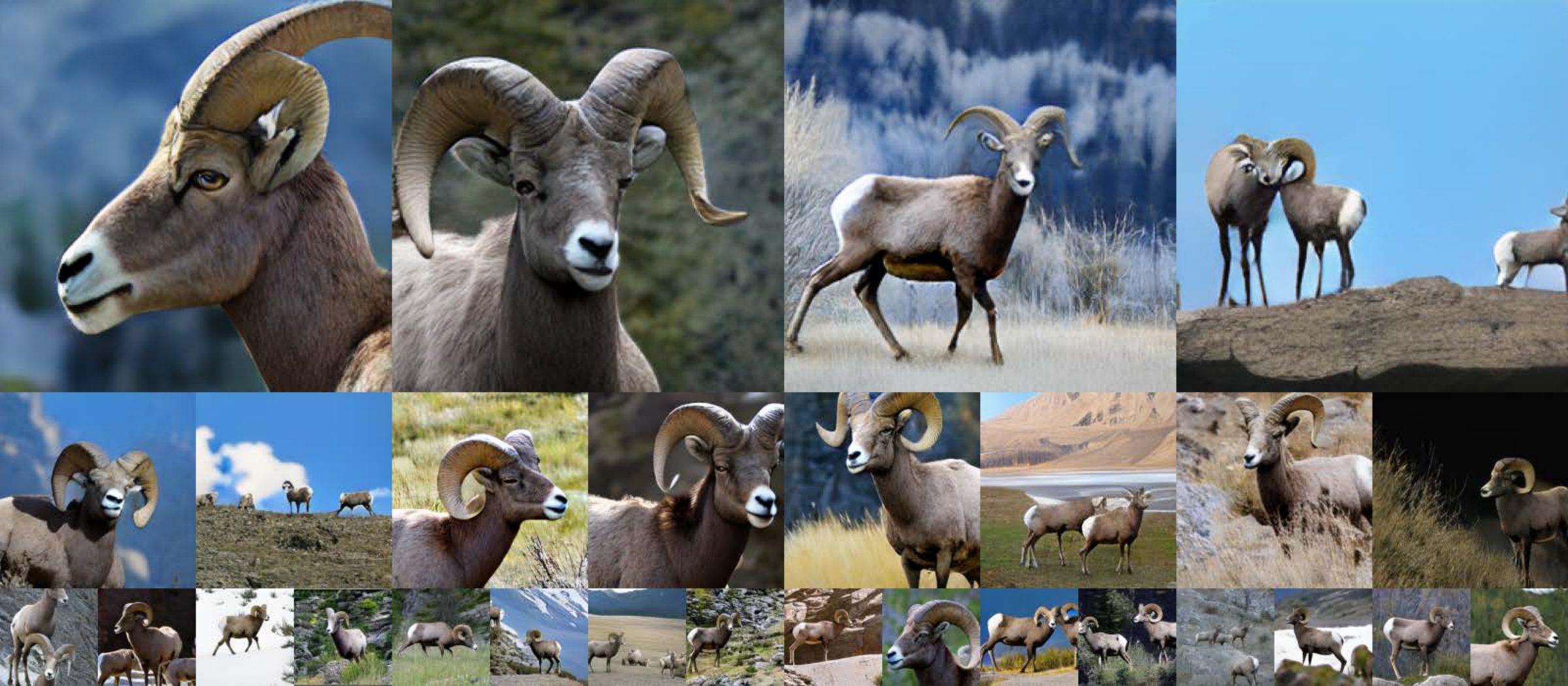}
	\caption{\textbf{Uncurated generation results of our $16 \times 16 \times 4$ } \texttt{base} model. \textit{Set torch.manual\_seed(0) to replicate this generation}. Class label = "bighorn, bighorn sheep, cimarron, Rocky Mountain bighorn, Rocky Mountain sheep, Ovis canadensis" (349)}
\end{figure}

\begin{figure}[h]
	\centering
	\includegraphics[width=1.0\linewidth]{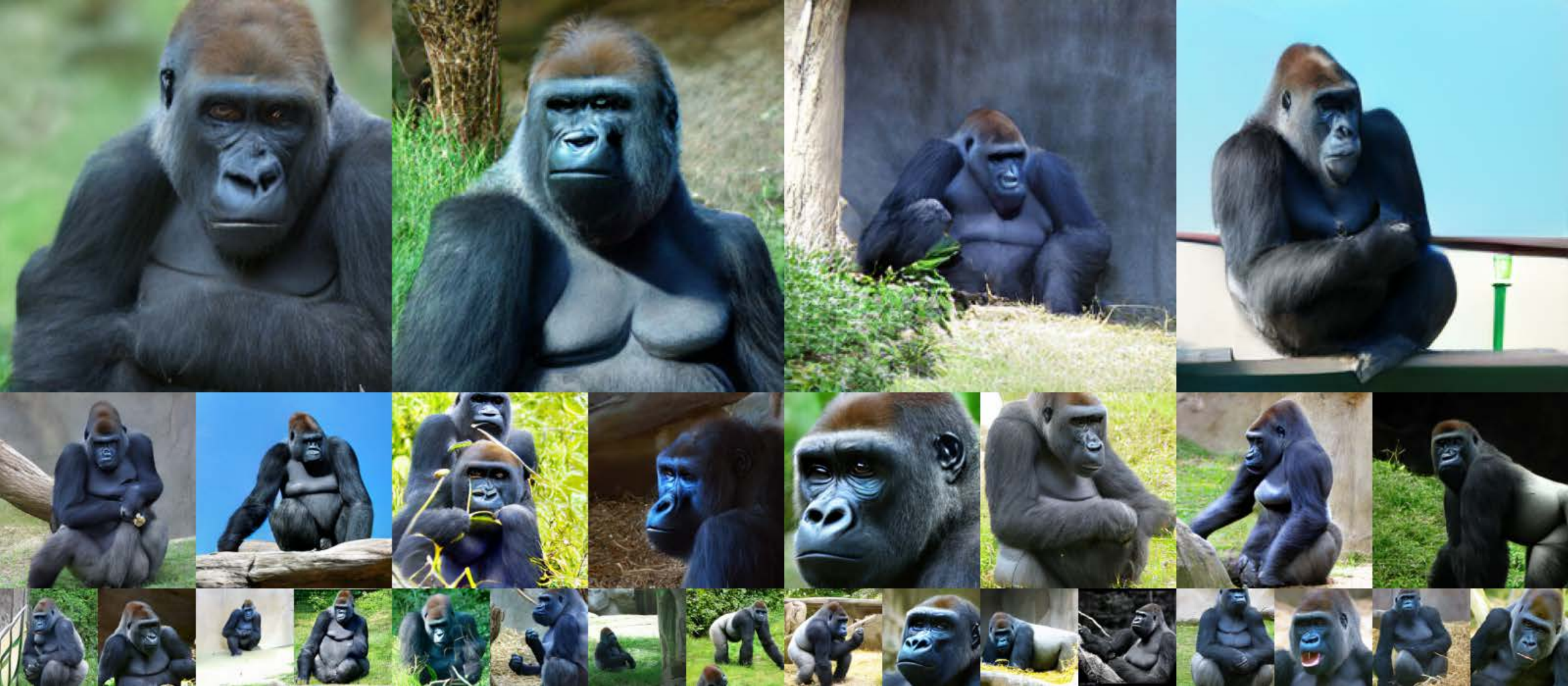}
	\caption{\textbf{Uncurated generation results of our $16 \times 16 \times 4$ } \texttt{base} model. \textit{Set torch.manual\_seed(0) to replicate this generation}. Class label = "gorilla, Gorilla gorilla" (366)}
\end{figure}

\begin{figure}[h]
	\centering
	\includegraphics[width=1.0\linewidth]{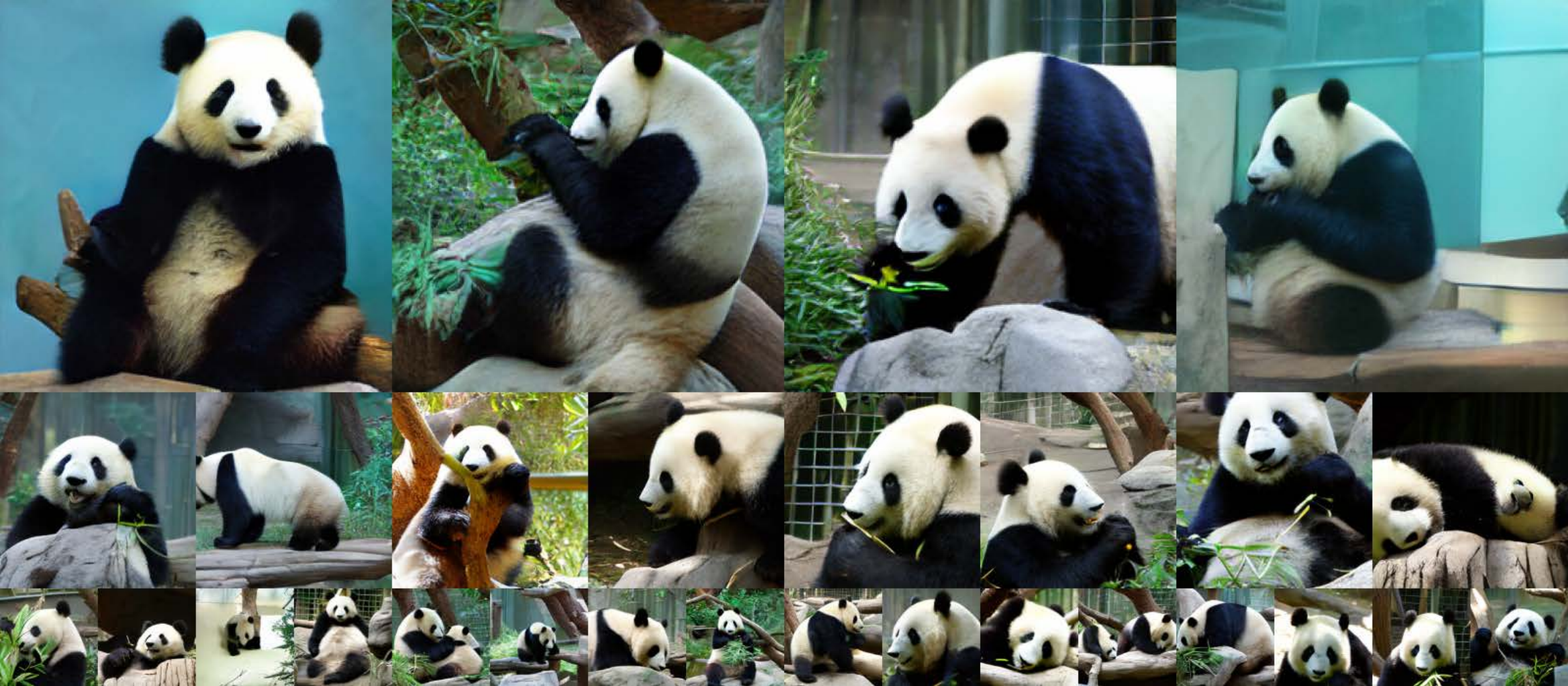}
	\caption{\textbf{Uncurated generation results of our $16 \times 16 \times 4$ } \texttt{base} model. \textit{Set torch.manual\_seed(0) to replicate this generation}. Class label = "giant panda, panda, panda bear, coon bear, Ailuropoda melanoleuca" (388)}
\end{figure}

\begin{figure}[h]
	\centering
	\includegraphics[width=1.0\linewidth]{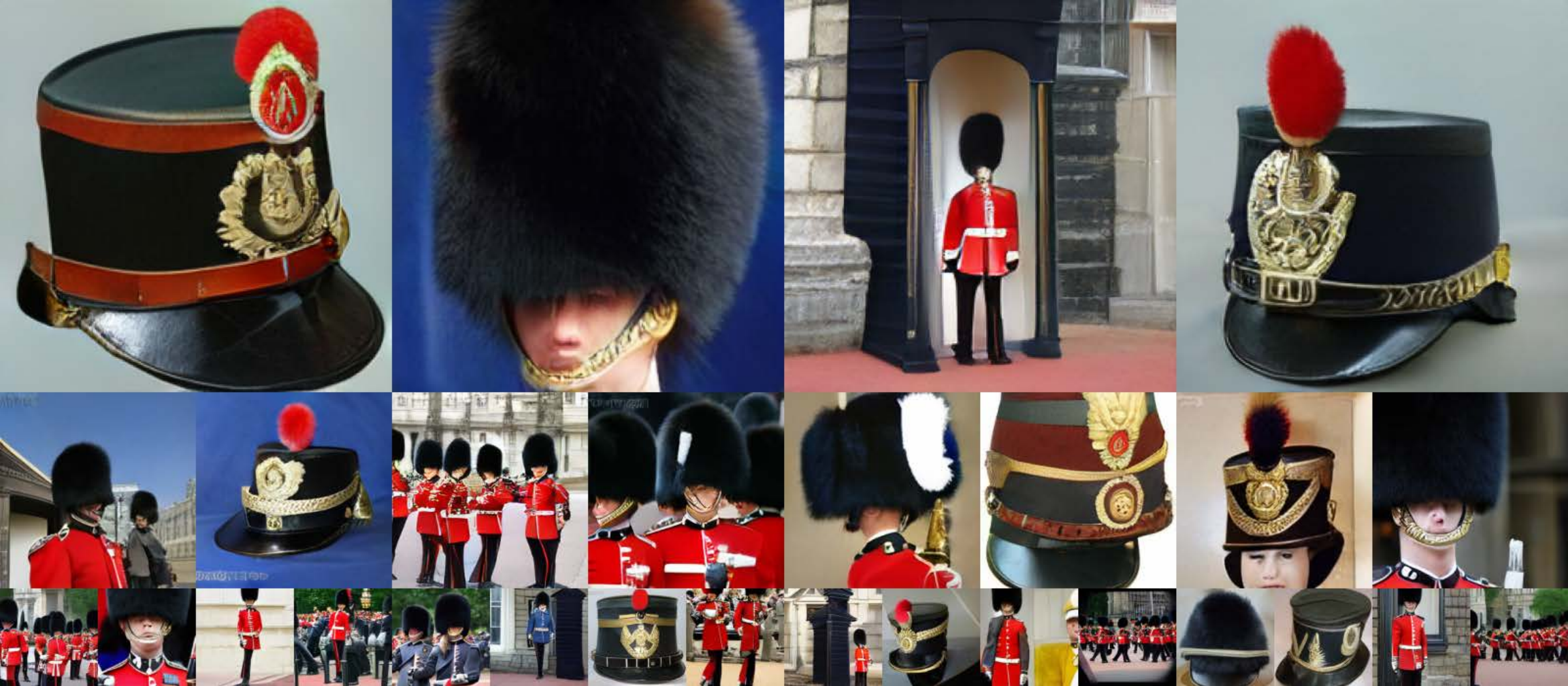}
	\caption{\textbf{Uncurated generation results of our $16 \times 16 \times 4$ } \texttt{base} model. \textit{Set torch.manual\_seed(0) to replicate this generation}. Class label = "bearskin, busby, shako" (439)}
\end{figure}

\begin{figure}[h]
	\centering
	\includegraphics[width=1.0\linewidth]{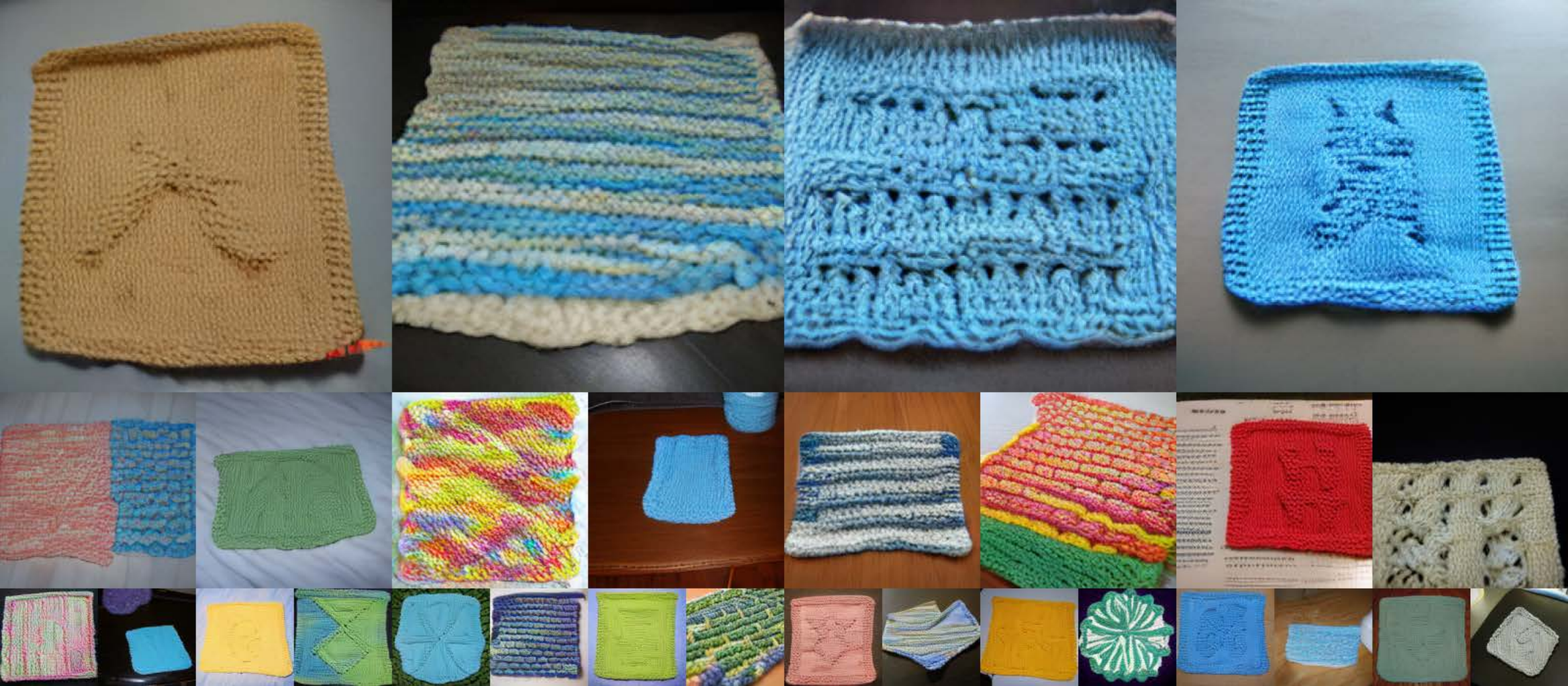}
	\caption{\textbf{Uncurated generation results of our $16 \times 16 \times 4$ } \texttt{base} model. \textit{Set torch.manual\_seed(0) to replicate this generation}. Class label = "dishrag, dishcloth" (533)}
\end{figure}

\begin{figure}[h]
	\centering
	\includegraphics[width=1.0\linewidth]{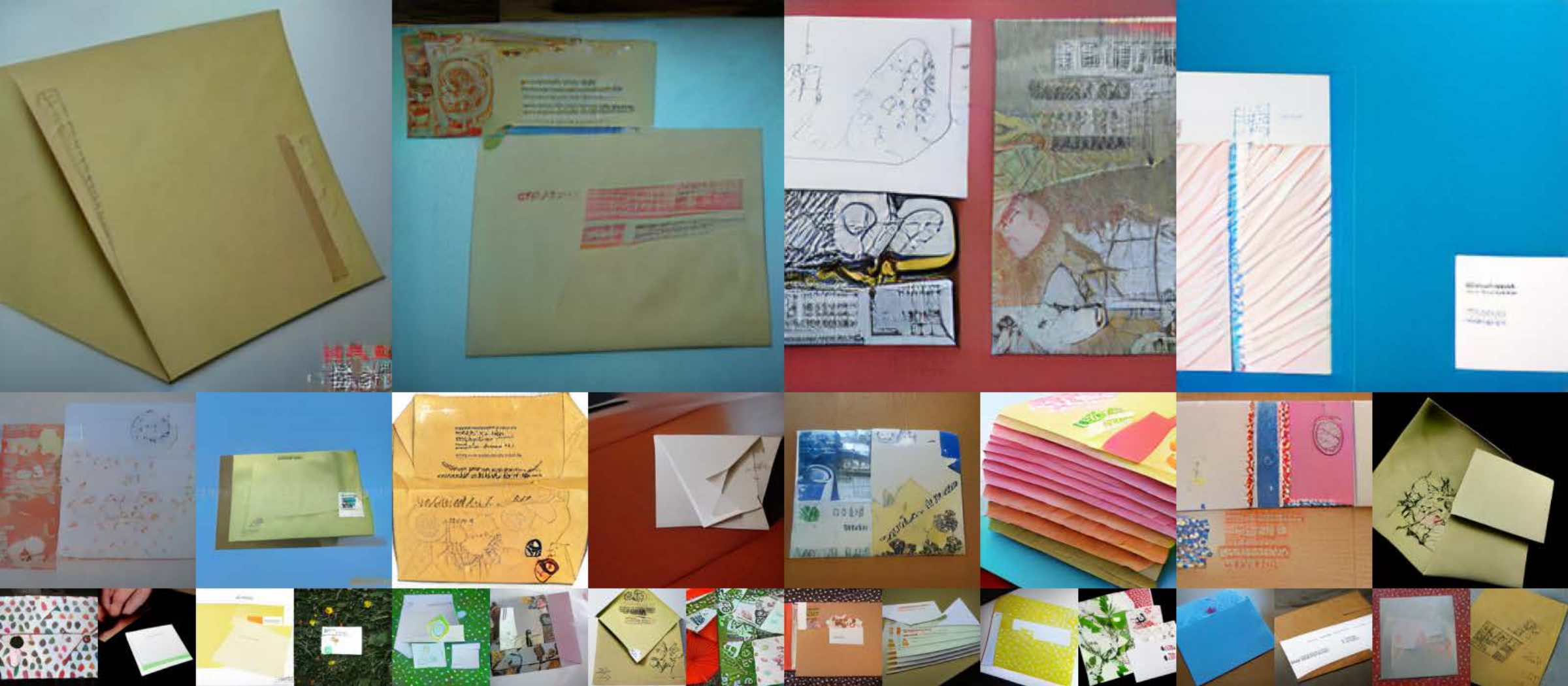}
	\caption{\textbf{Uncurated generation results of our $16 \times 16 \times 4$ } \texttt{base} model. \textit{Set torch.manual\_seed(0) to replicate this generation}. Class label = "envelope" (549)}
\end{figure}

\begin{figure}[h]
	\centering
	\includegraphics[width=1.0\linewidth]{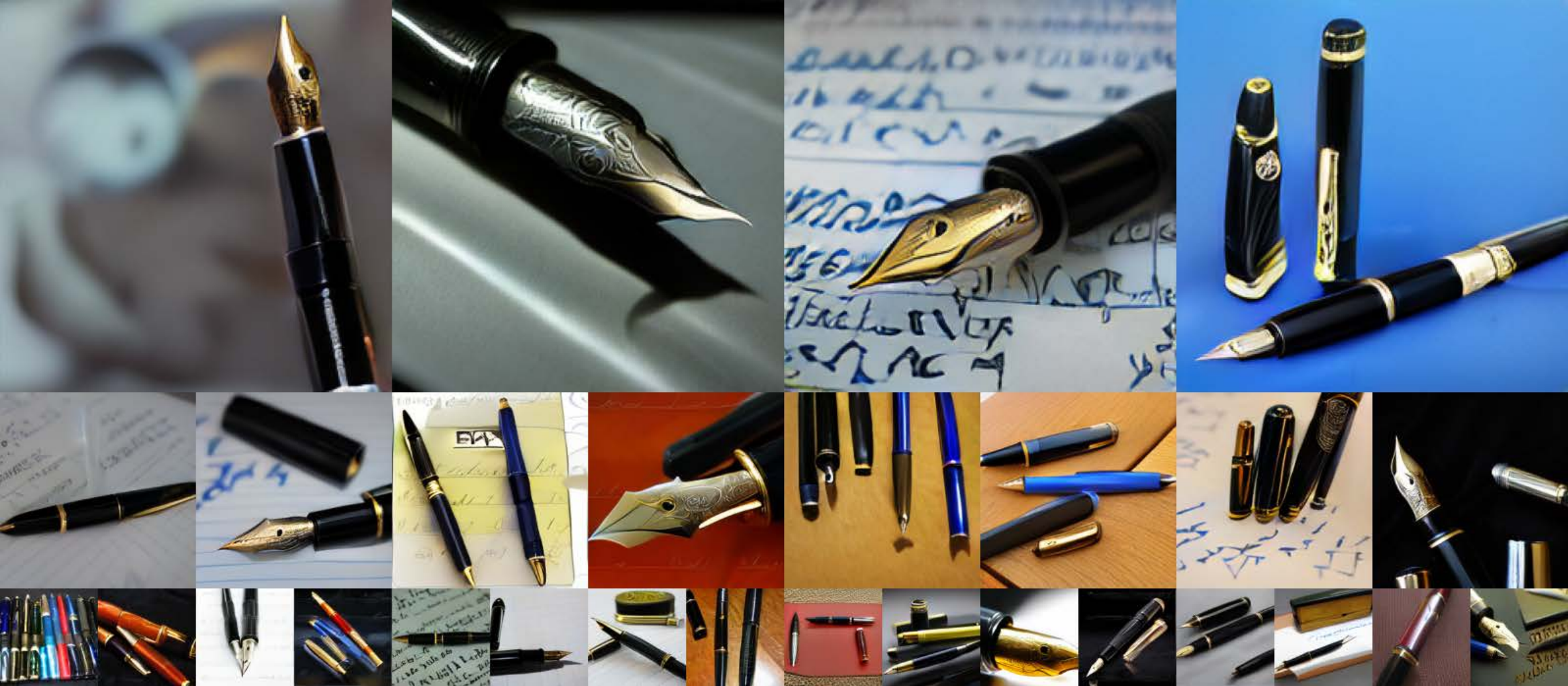}
	\caption{\textbf{Uncurated generation results of our $16 \times 16 \times 4$ } \texttt{base} model. \textit{Set torch.manual\_seed(0) to replicate this generation}. Class label = "fountain pen" (563)}
\end{figure}

\begin{figure}[h]
	\centering
	\includegraphics[width=1.0\linewidth]{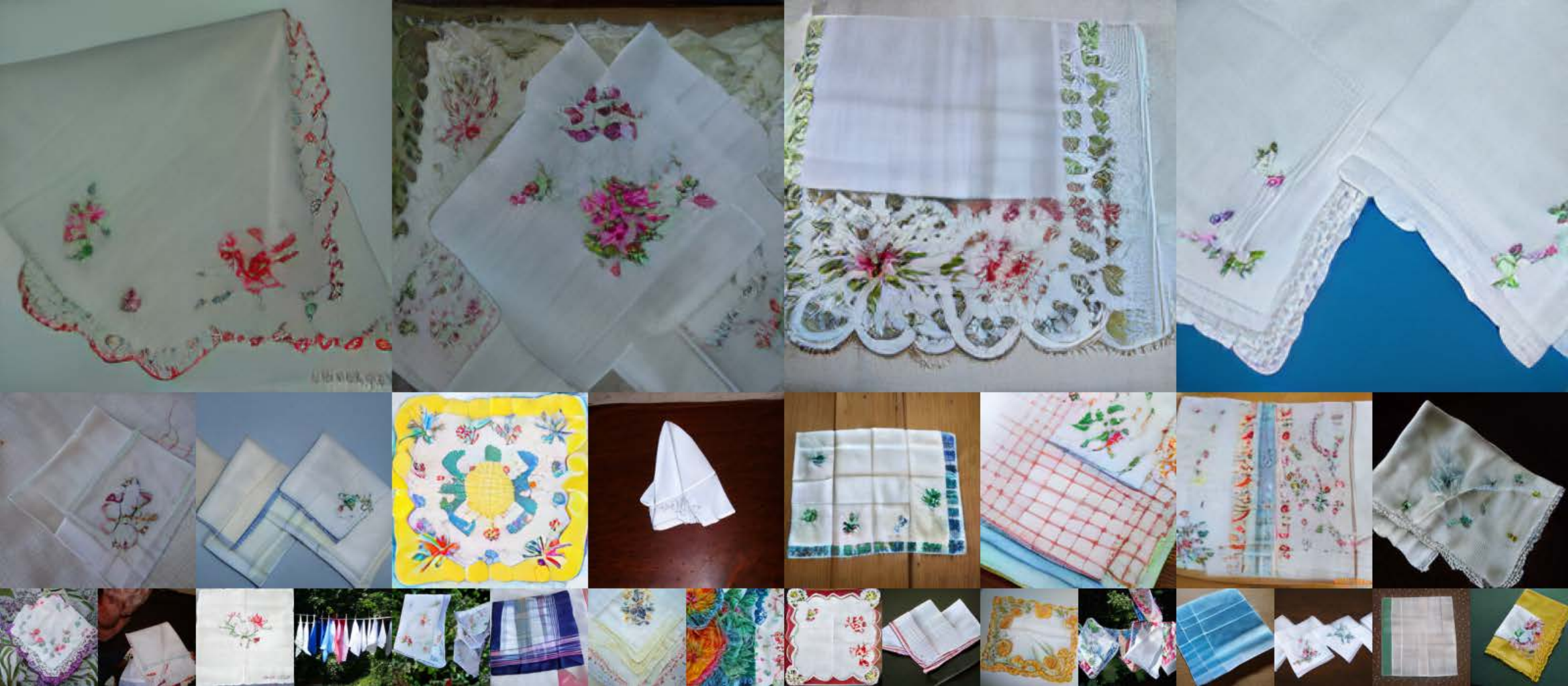}
	\caption{\textbf{Uncurated generation results of our $16 \times 16 \times 4$ } \texttt{base} model. \textit{Set torch.manual\_seed(0) to replicate this generation}. Class label = "handkerchief, hankie, hanky, hankey" (591)}
\end{figure}

\begin{figure}[h]
	\centering
	\includegraphics[width=1.0\linewidth]{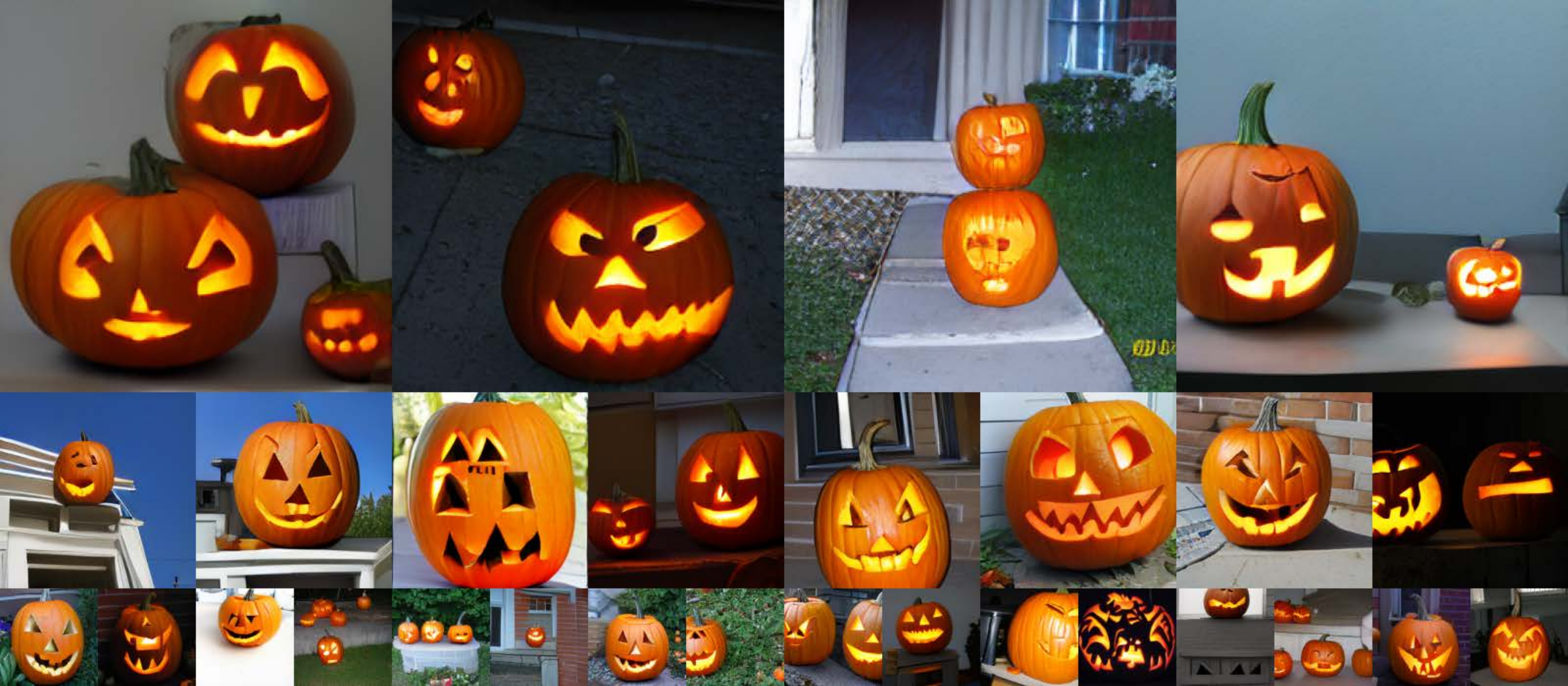}
	\caption{\textbf{Uncurated generation results of our $16 \times 16 \times 4$ } \texttt{base} model. \textit{Set torch.manual\_seed(0) to replicate this generation}. Class label = "jack-o'-lantern" (607)}
\end{figure}

\begin{figure}[h]
	\centering
	\includegraphics[width=1.0\linewidth]{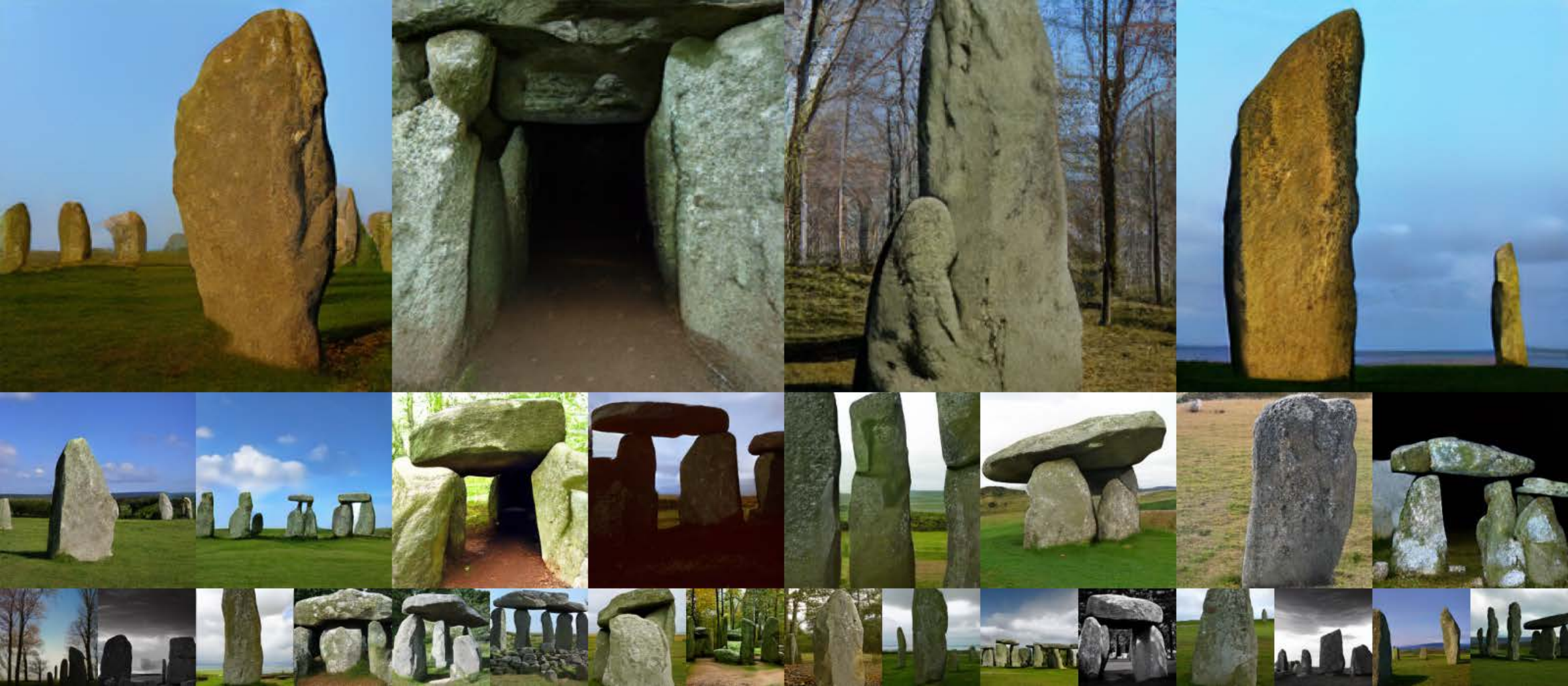}
	\caption{\textbf{Uncurated generation results of our $16 \times 16 \times 4$ } \texttt{base} model. \textit{Set torch.manual\_seed(0) to replicate this generation}. Class label = "megalith, megalithic structure" (649)}
\end{figure}

\begin{figure}[h]
	\centering
	\includegraphics[width=1.0\linewidth]{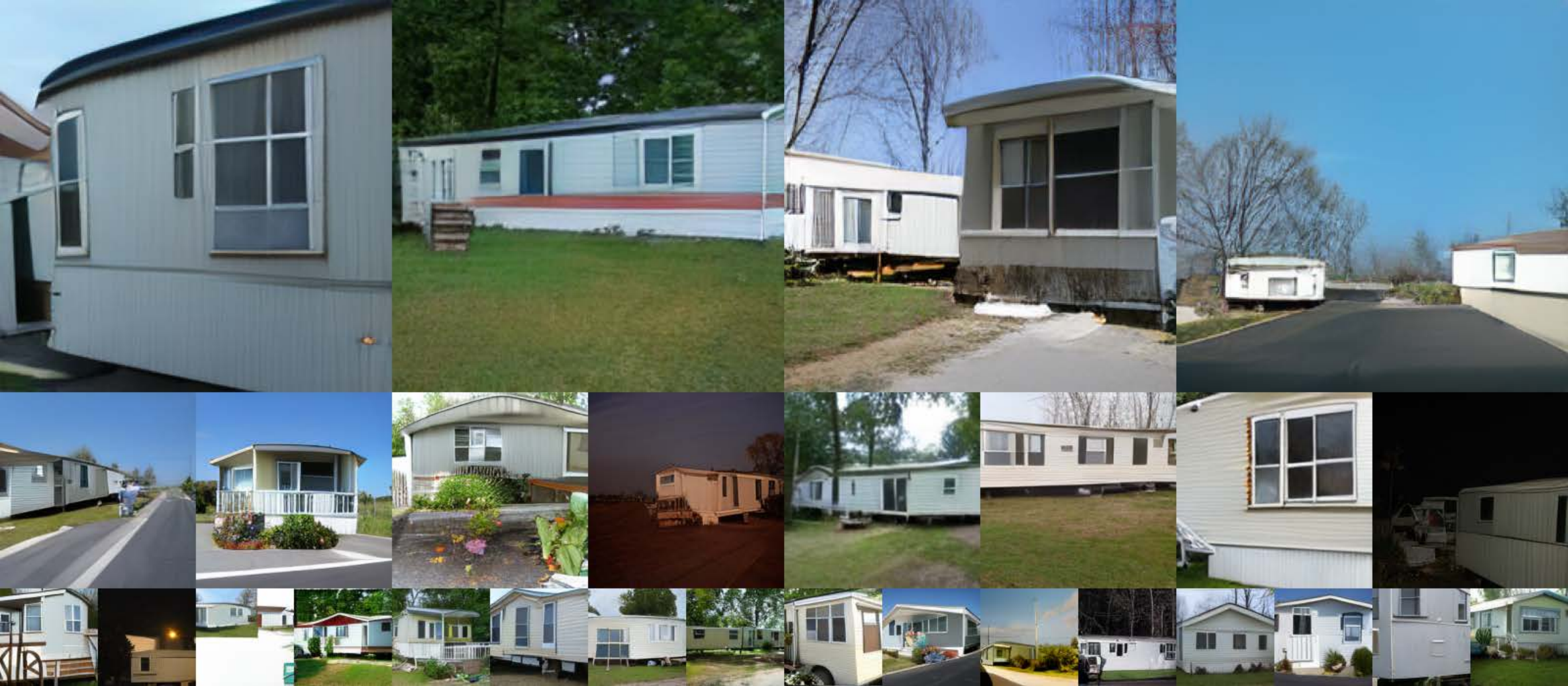}
	\caption{\textbf{Uncurated generation results of our $16 \times 16 \times 4$ } \texttt{base} model. \textit{Set torch.manual\_seed(0) to replicate this generation}. Class label = "mobile home, manufactured home" (660)}
\end{figure}

\begin{figure}[h]
	\centering
	\includegraphics[width=1.0\linewidth]{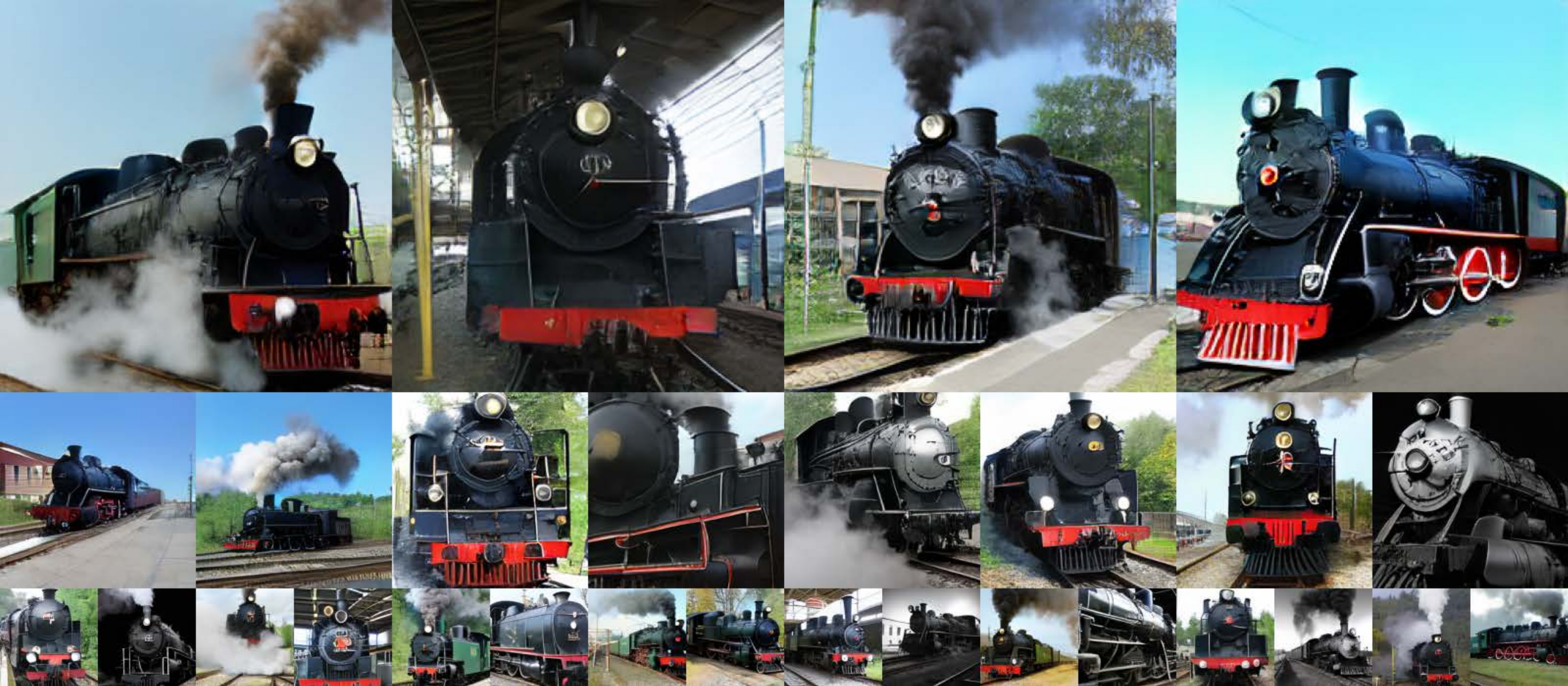}
	\caption{\textbf{Uncurated generation results of our $16 \times 16 \times 4$ } \texttt{base} model. \textit{Set torch.manual\_seed(0) to replicate this generation}. Class label = "steam locomotive" (820)}
\end{figure}

\begin{figure}[h]
	\centering
	\includegraphics[width=1.0\linewidth]{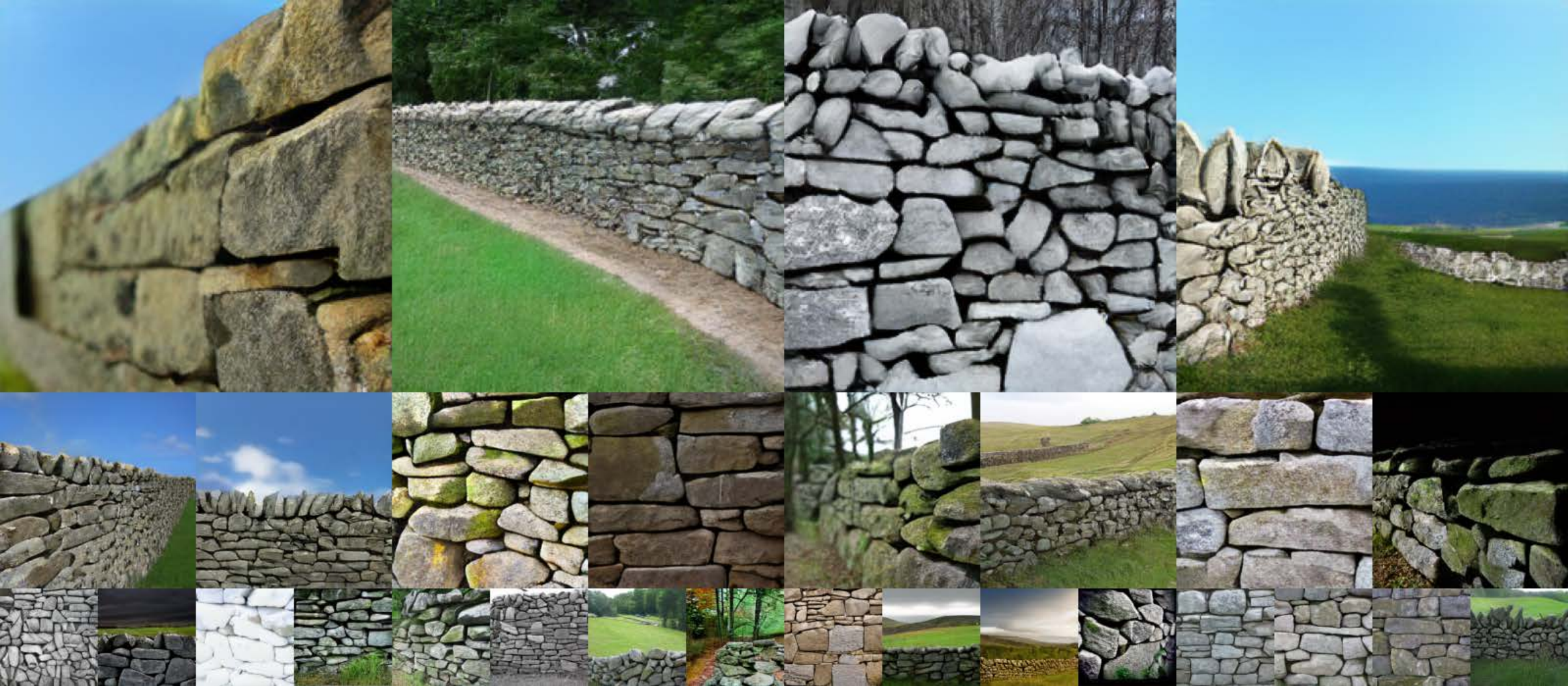}
	\caption{\textbf{Uncurated generation results of our $16 \times 16 \times 4$ } \texttt{base} model. \textit{Set torch.manual\_seed(0) to replicate this generation}. Class label = "stone wall" (825)}
\end{figure}

\begin{figure}[h]
	\centering
	\includegraphics[width=1.0\linewidth]{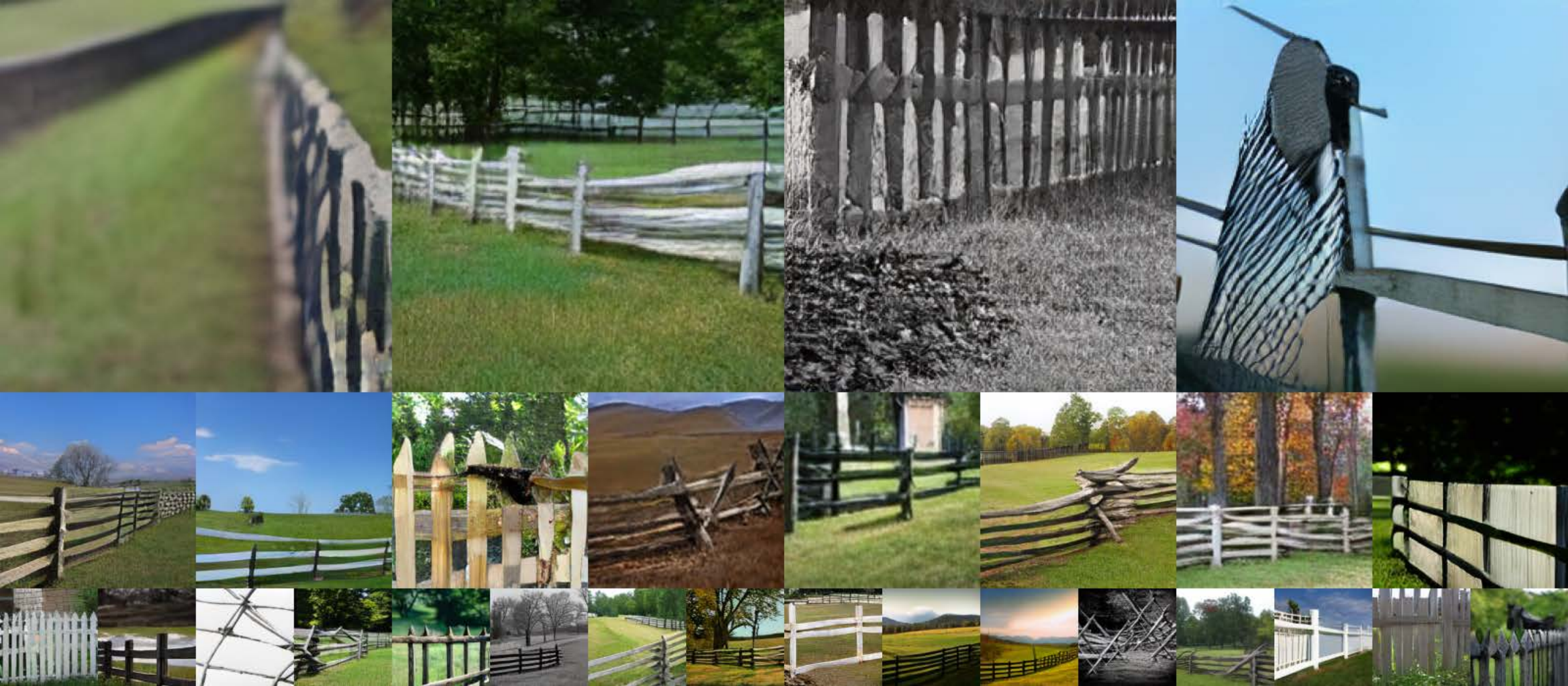}
	\caption{\textbf{Uncurated generation results of our $16 \times 16 \times 4$ } \texttt{base} model. \textit{Set torch.manual\_seed(0) to replicate this generation}. Class label = "worm fence, snake fence, snake-rail fence, Virginia fence" (912)}
\end{figure}

\begin{figure}[h]
	\centering
	\includegraphics[width=1.0\linewidth]{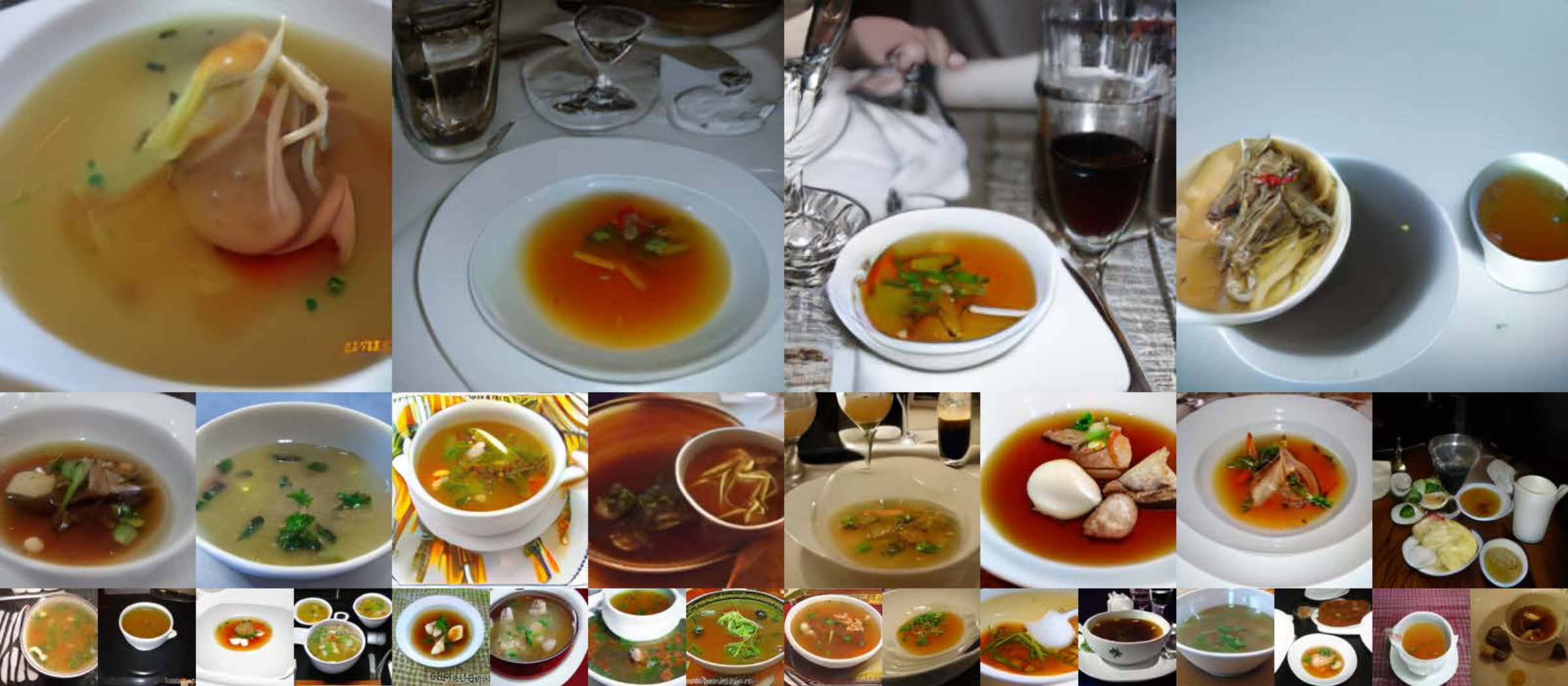}
	\caption{\textbf{Uncurated generation results of our $16 \times 16 \times 4$ } \texttt{base} model. \textit{Set torch.manual\_seed(0) to replicate this generation}. Class label = "consomme" (925)}
\end{figure}

\begin{figure}[h]
	\centering
	\includegraphics[width=1.0\linewidth]{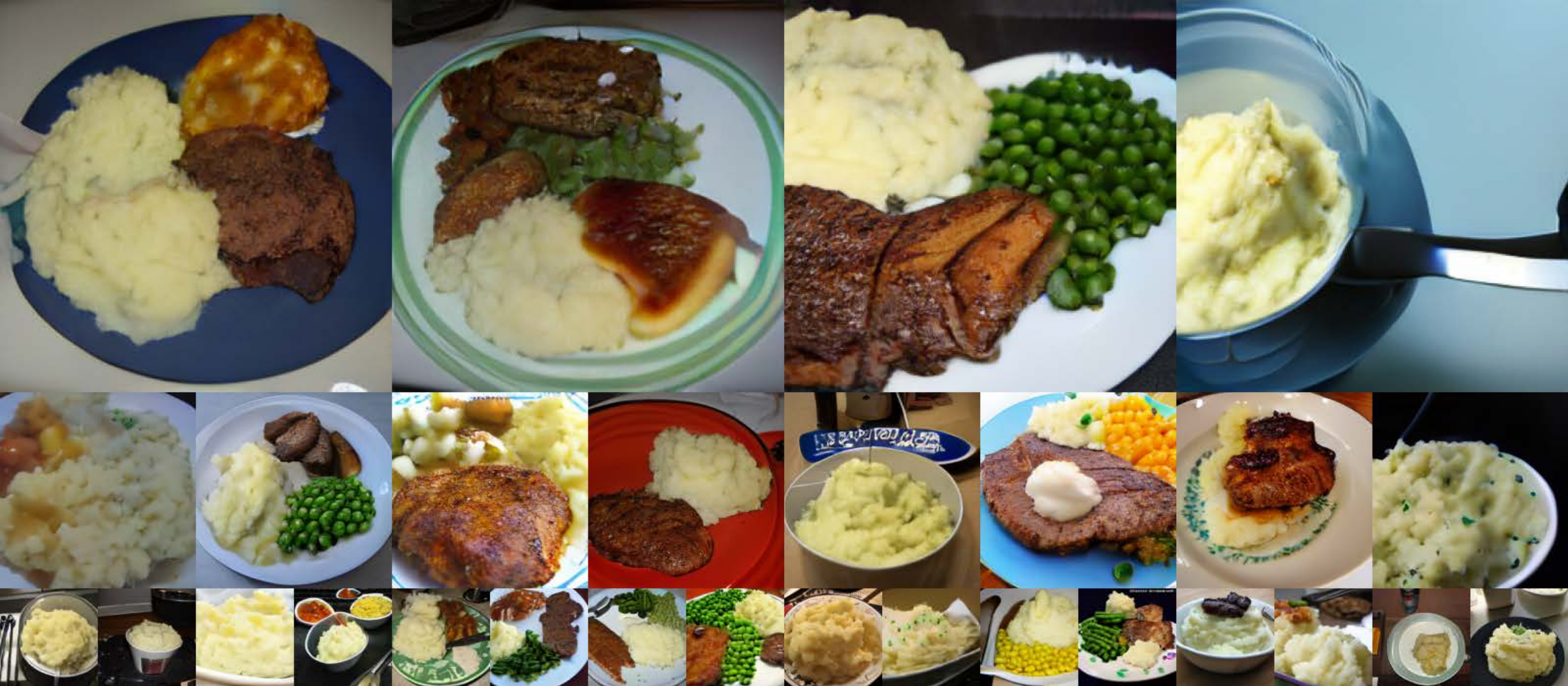}
	\caption{\textbf{Uncurated generation results of our $16 \times 16 \times 4$ } \texttt{base} model. \textit{Set torch.manual\_seed(0) to replicate this generation}. Class label = "mashed potato" (935)}
\end{figure}

\begin{figure}[h]
	\centering
	\includegraphics[width=1.0\linewidth]{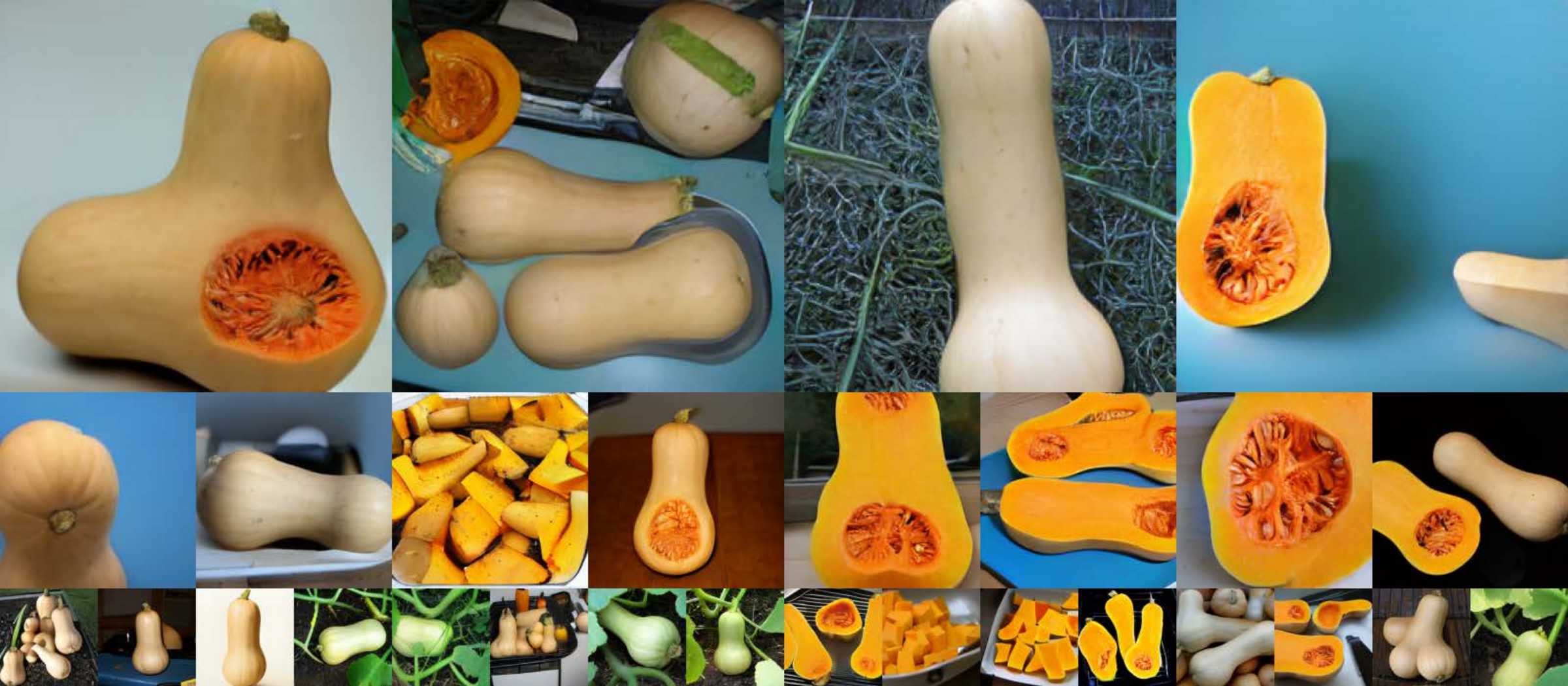}
	\caption{\textbf{Uncurated generation results of our $16 \times 16 \times 4$ } \texttt{base} model. \textit{Set torch.manual\_seed(0) to replicate this generation}. Class label = "butternut squash" (942)}
\end{figure}

\begin{figure}[h]
	\centering
	\includegraphics[width=1.0\linewidth]{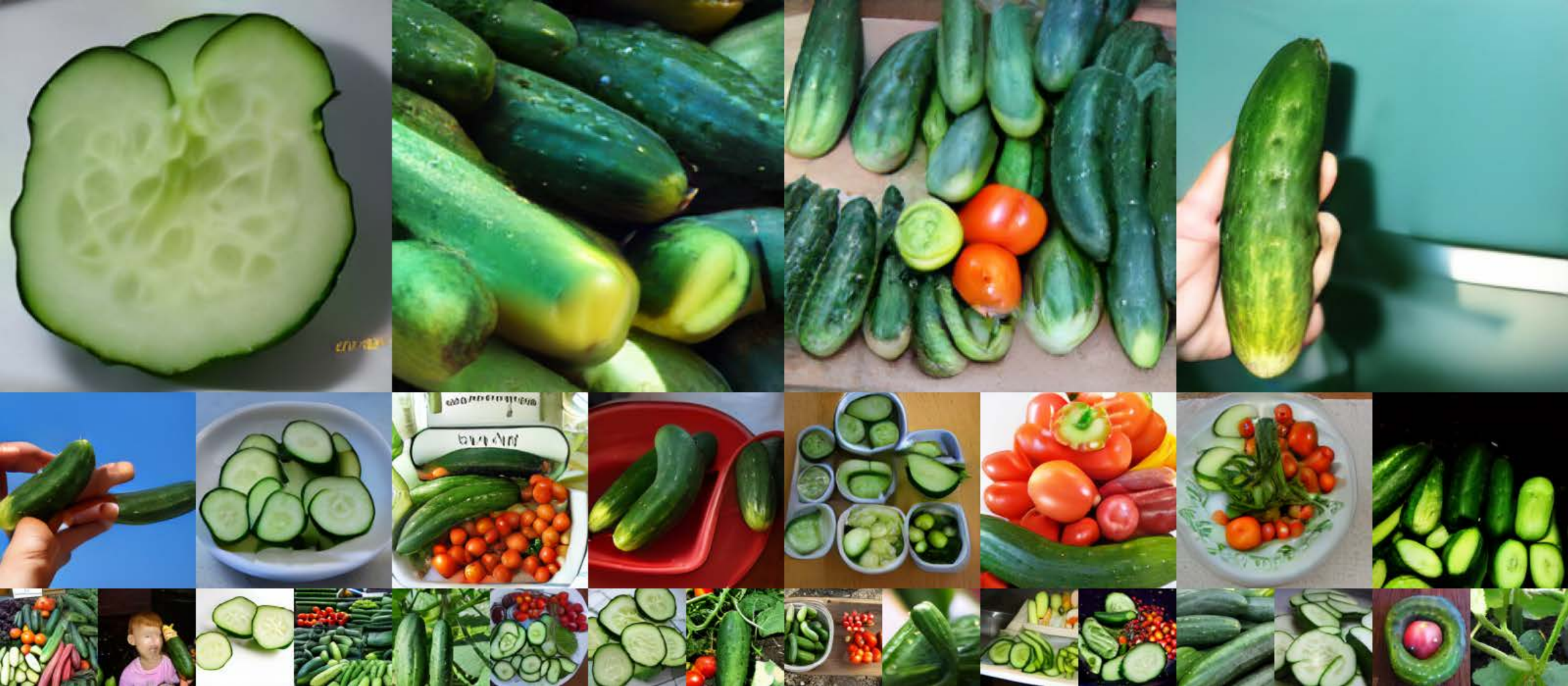}
	\caption{\textbf{Uncurated generation results of our $16 \times 16 \times 4$ } \texttt{base} model. \textit{Set torch.manual\_seed(0) to replicate this generation}. Class label = "cucumber, cuke" (943)}
\end{figure}

\begin{figure}[h]
	\centering
	\includegraphics[width=1.0\linewidth]{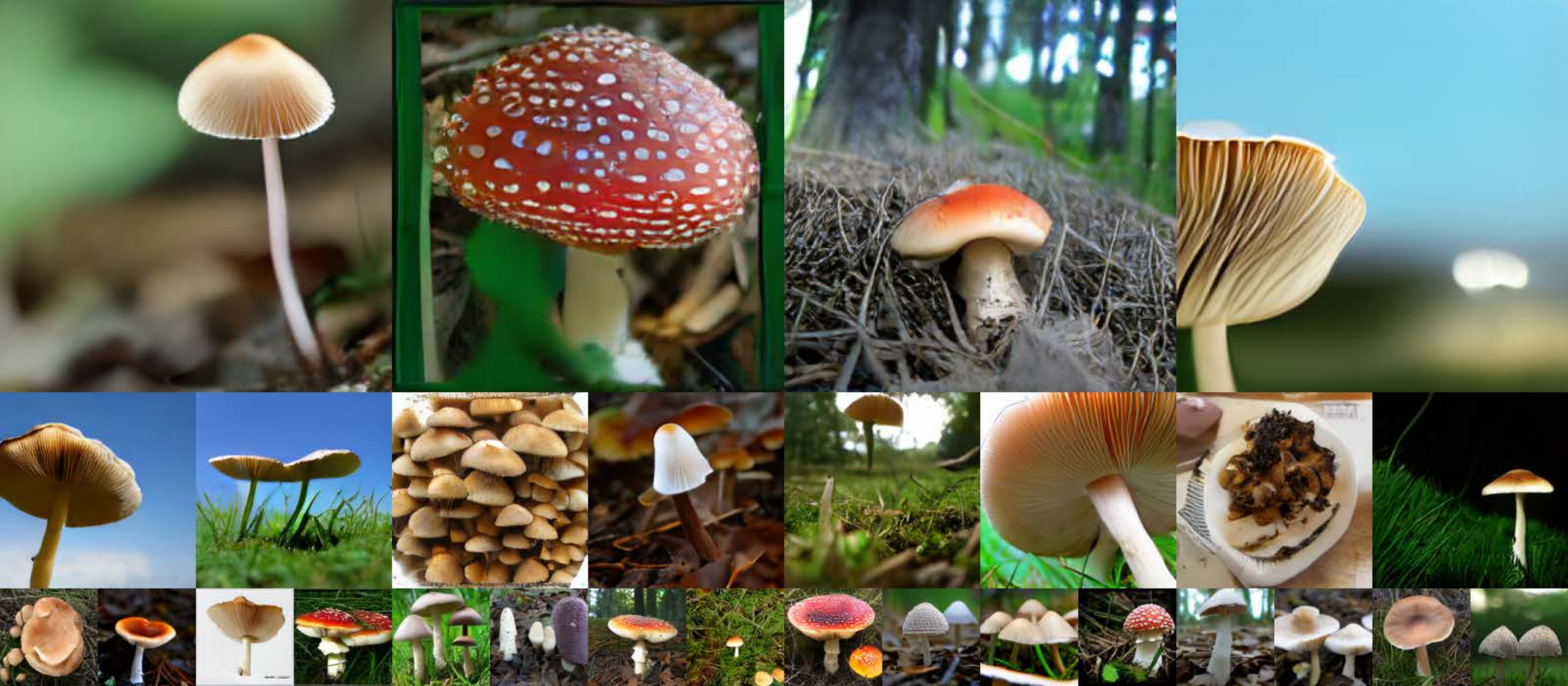}
	\caption{\textbf{Uncurated generation results of our $16 \times 16 \times 4$ } \texttt{base} model. \textit{Set torch.manual\_seed(0) to replicate this generation}. Class label = "mushroom" (947)}
\end{figure}

\begin{figure}[h]
	\centering
	\includegraphics[width=1.0\linewidth]{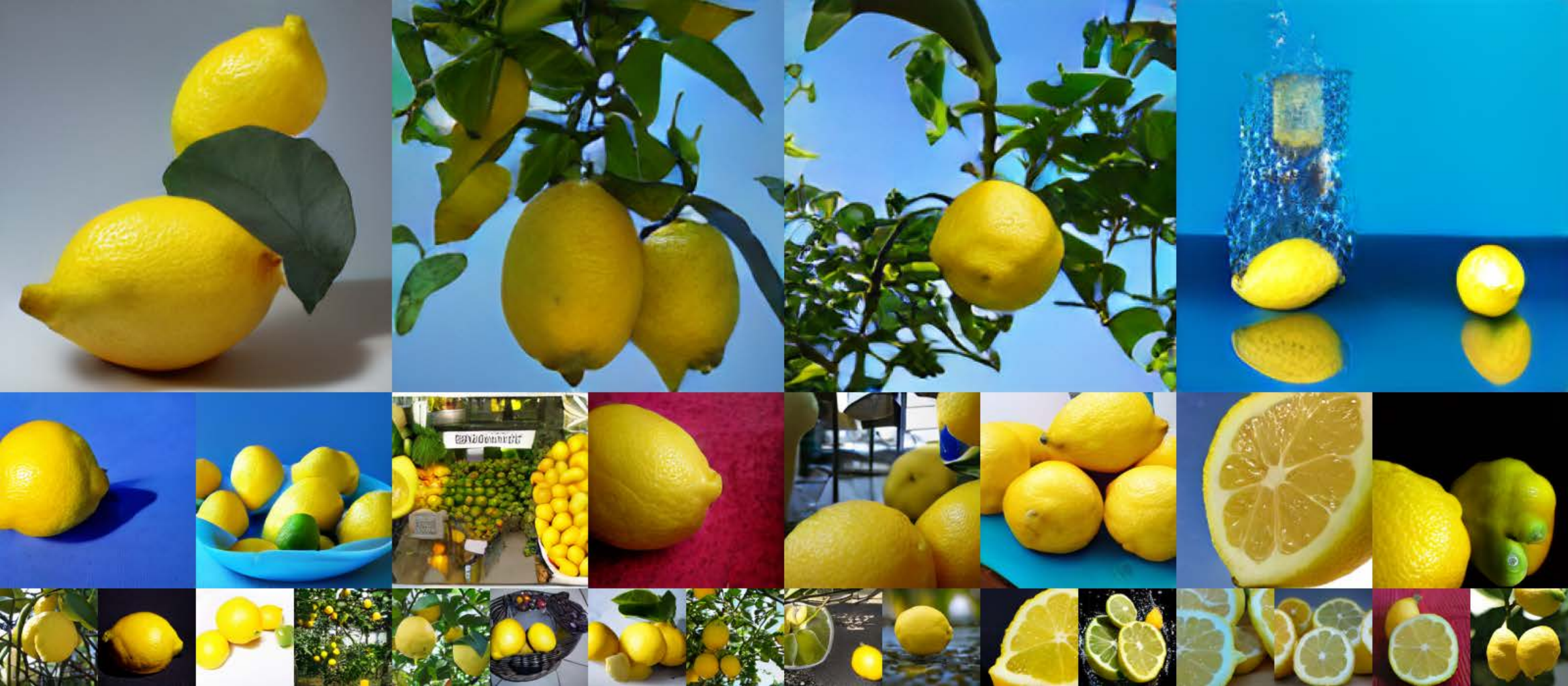}
	\caption{\textbf{Uncurated generation results of our $16 \times 16 \times 4$ } \texttt{base} model. \textit{Set torch.manual\_seed(0) to replicate this generation}. Class label = "lemon" (951)}
\end{figure}

\begin{figure}[h]
	\centering
	\includegraphics[width=1.0\linewidth]{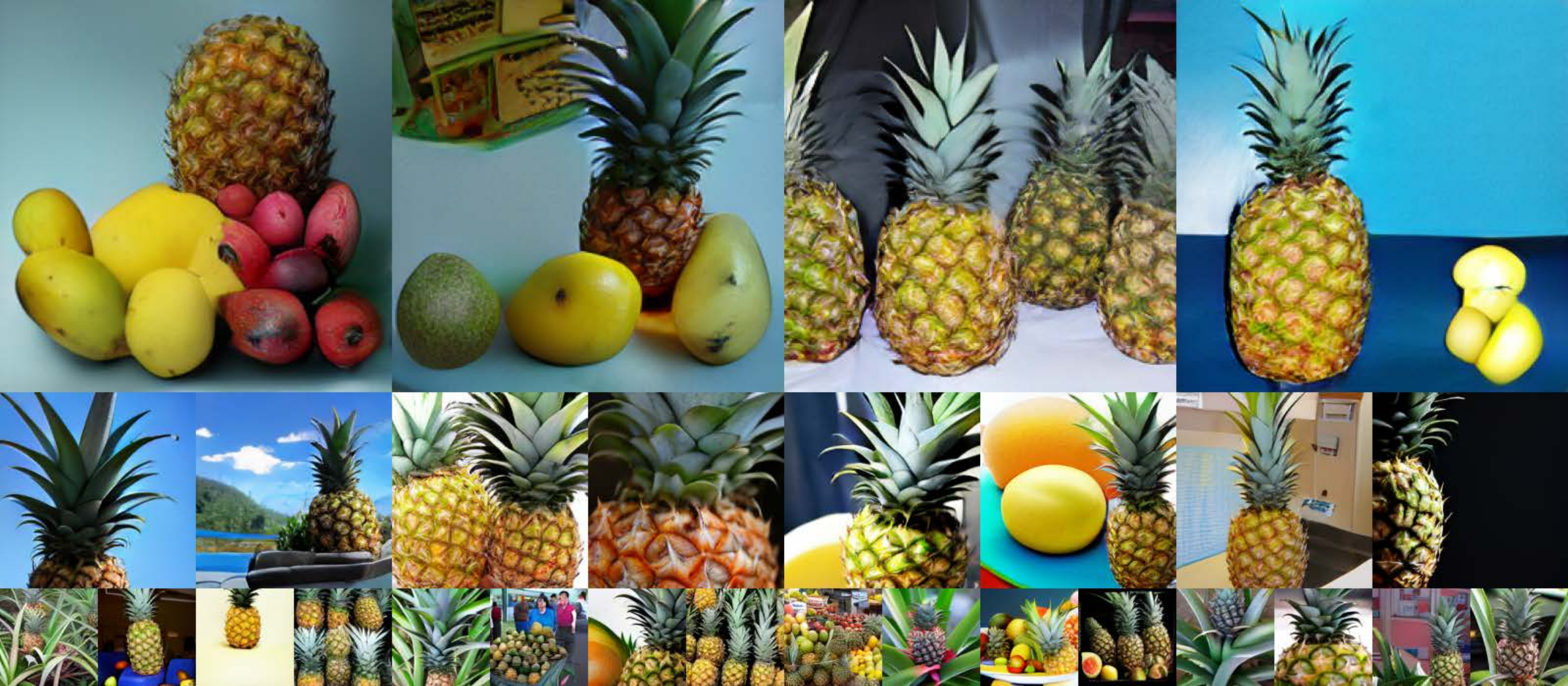}
	\caption{\textbf{Uncurated generation results of our $16 \times 16 \times 4$ } \texttt{base} model. \textit{Set torch.manual\_seed(0) to replicate this generation}. Class label = "pineapple, ananas" (953)}
\end{figure}

\begin{figure}[h]
	\centering
	\includegraphics[width=1.0\linewidth]{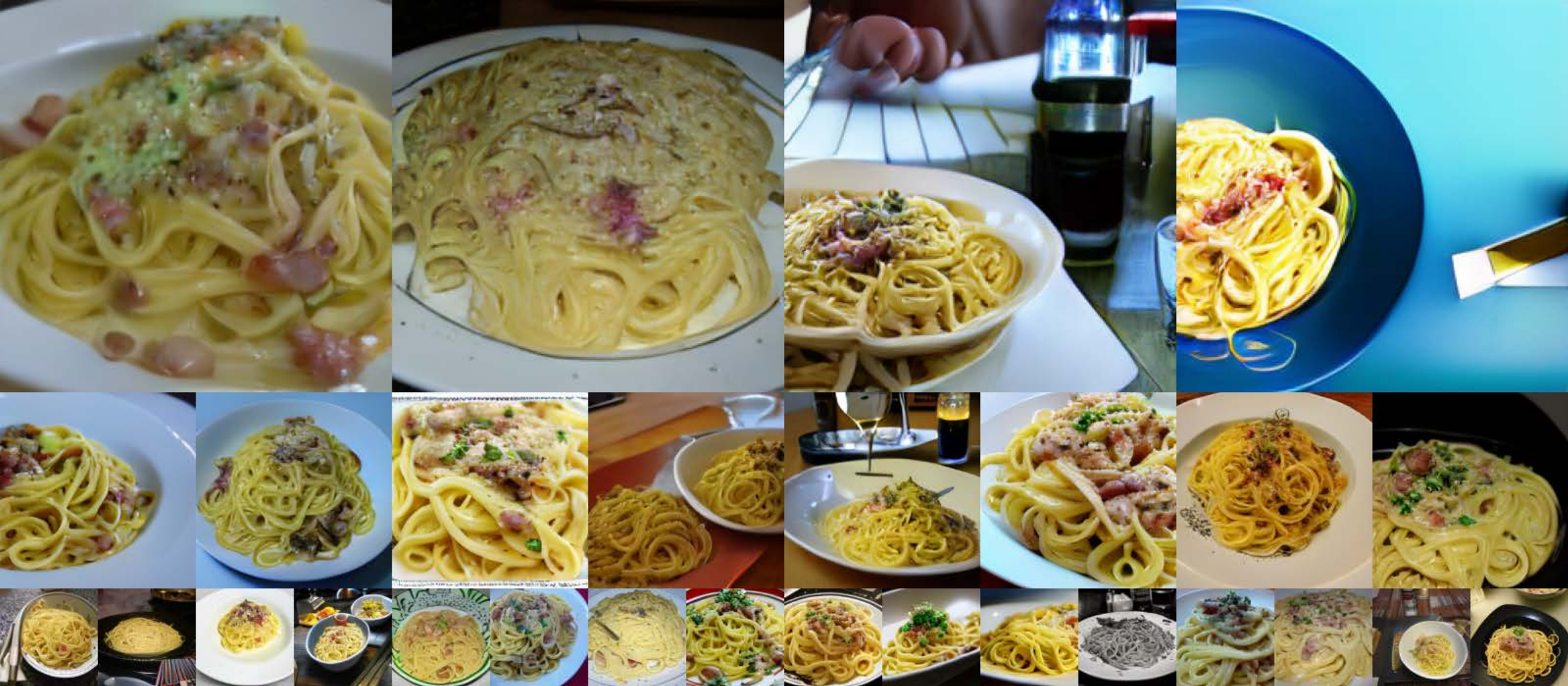}
	\caption{\textbf{Uncurated generation results of our $16 \times 16 \times 4$ } \texttt{base} model. \textit{Set torch.manual\_seed(0) to replicate this generation}. Class label = "carbonara" (959)}
\end{figure}

\begin{figure}[h]
	\centering
	\includegraphics[width=1.0\linewidth]{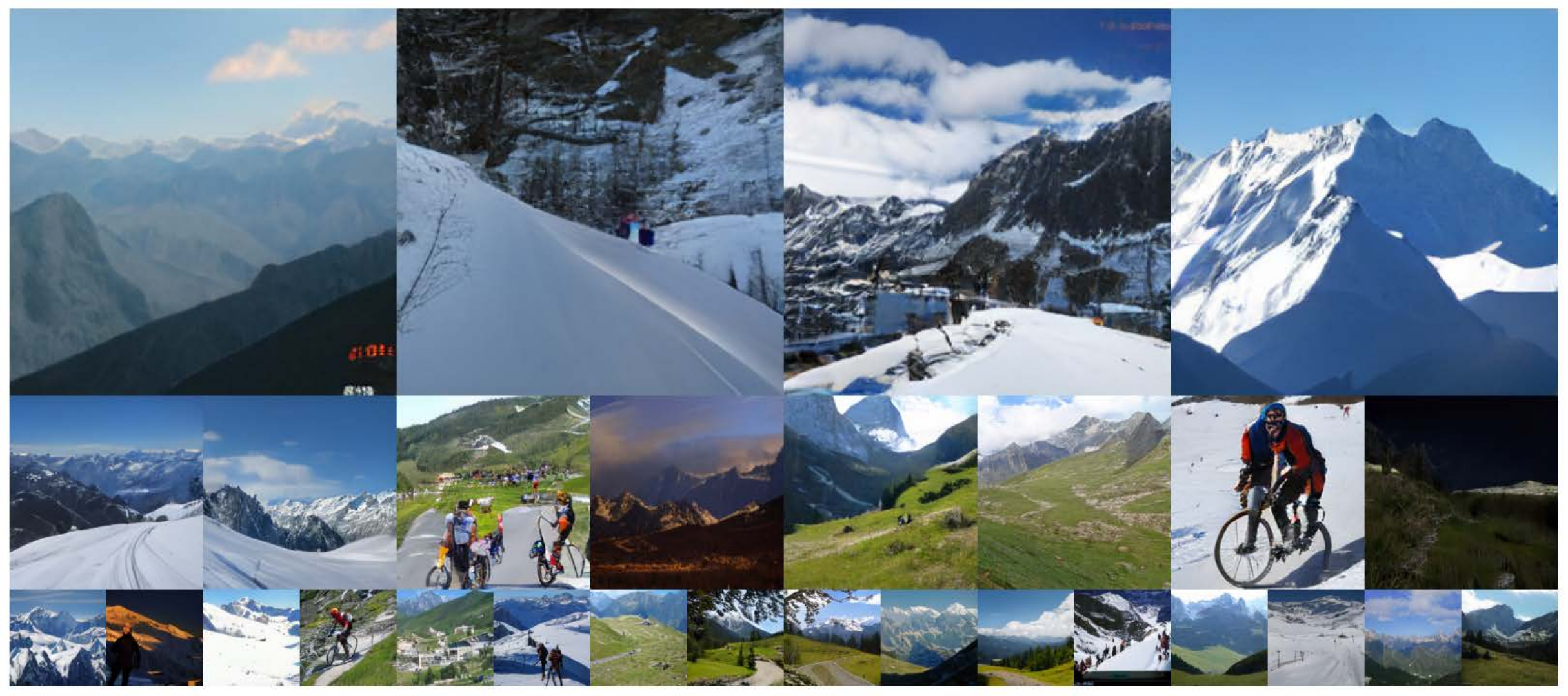}
	\caption{\textbf{Uncurated generation results of our $16 \times 16 \times 4$ } \texttt{base} model. \textit{Set torch.manual\_seed(0) to replicate this generation}. Class label = "alp" (970)}
\end{figure}

\begin{figure}[h]
	\centering
	\includegraphics[width=1.0\linewidth]{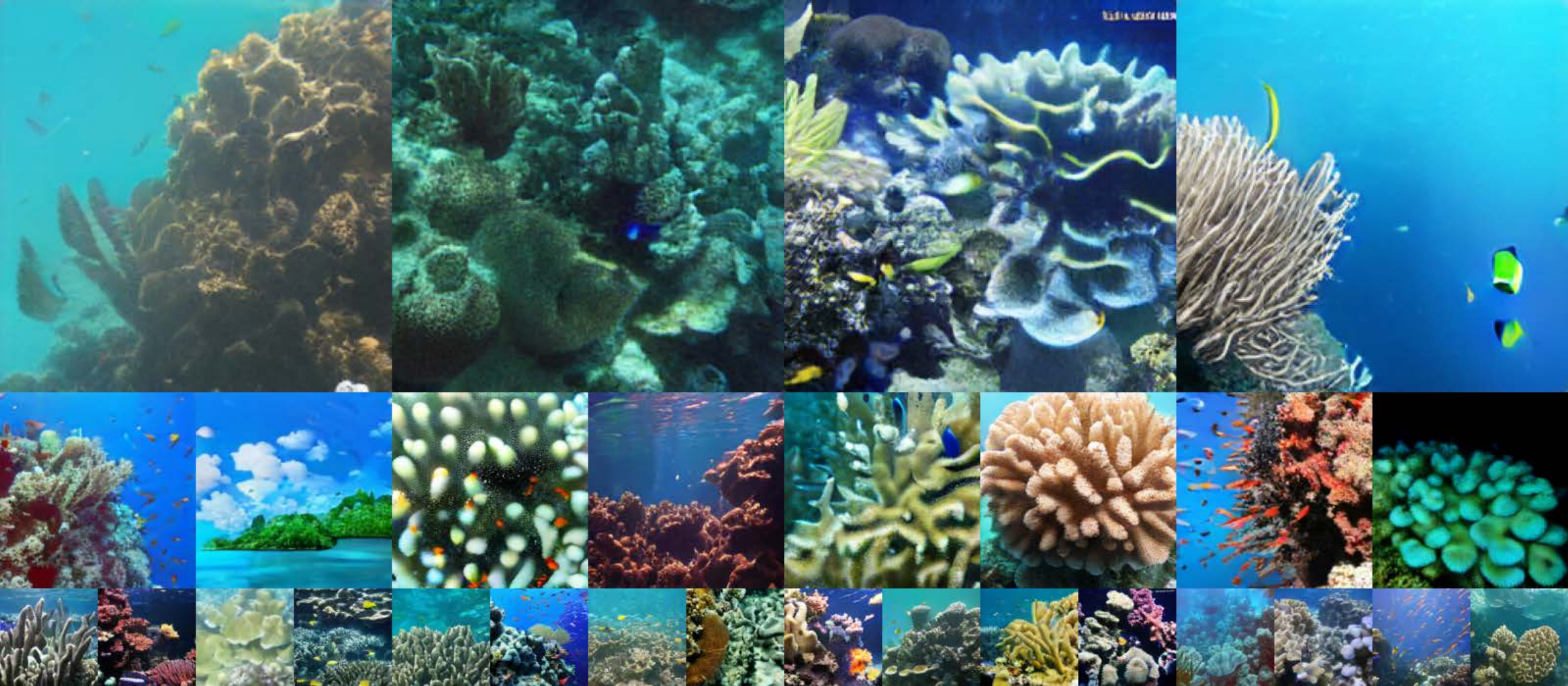}
	\caption{\textbf{Uncurated generation results of our $16 \times 16 \times 4$ } \texttt{base} model. \textit{Set torch.manual\_seed(0) to replicate this generation}. Class label = "coral reef" (973)}
\end{figure}

\begin{figure}[h]
	\centering
	\includegraphics[width=1.0\linewidth]{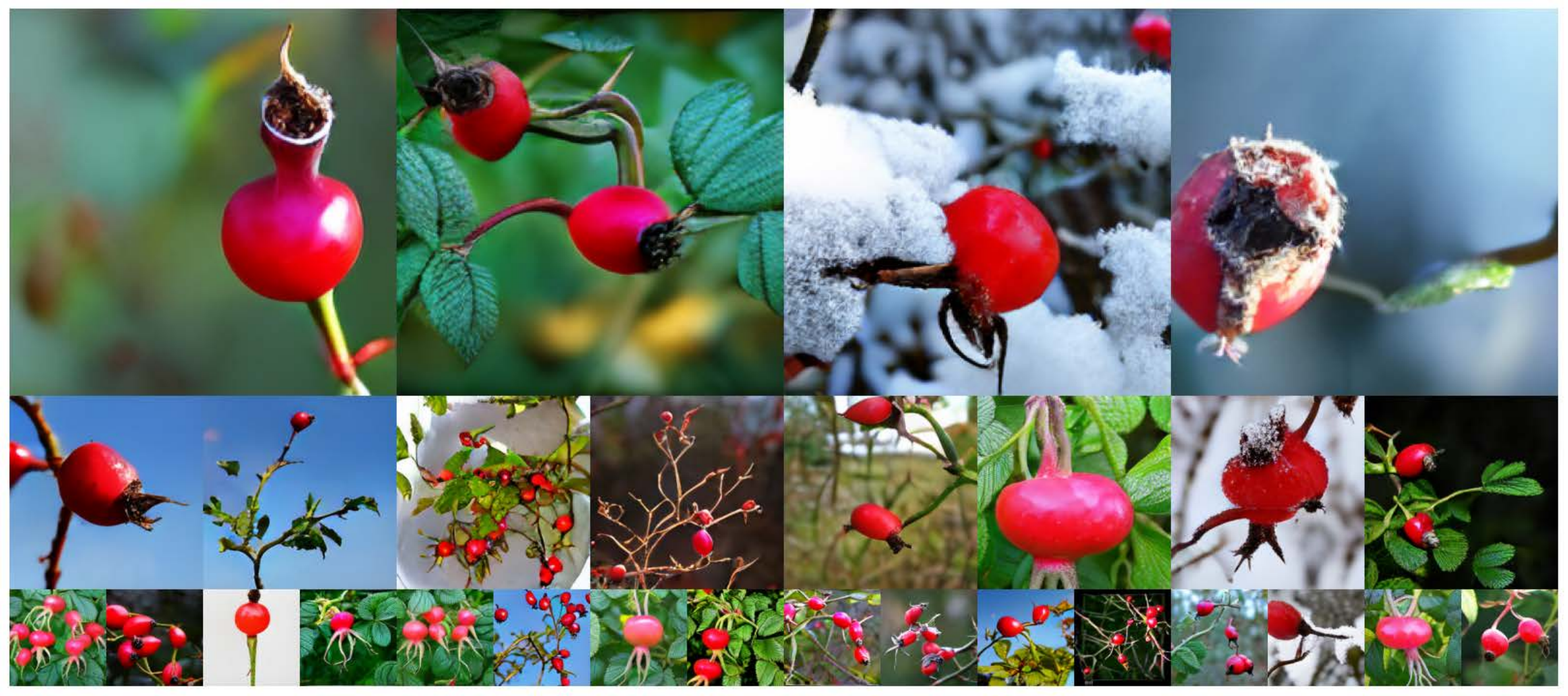}
	\caption{\textbf{Uncurated generation results of our $16 \times 16 \times 4$ } \texttt{base} model. \textit{Set torch.manual\_seed(0) to replicate this generation}. Class label = "hip, rose hip, rosehip" (989)}
\end{figure}

\begin{figure}[h]
	\centering
	\includegraphics[width=1.0\linewidth]{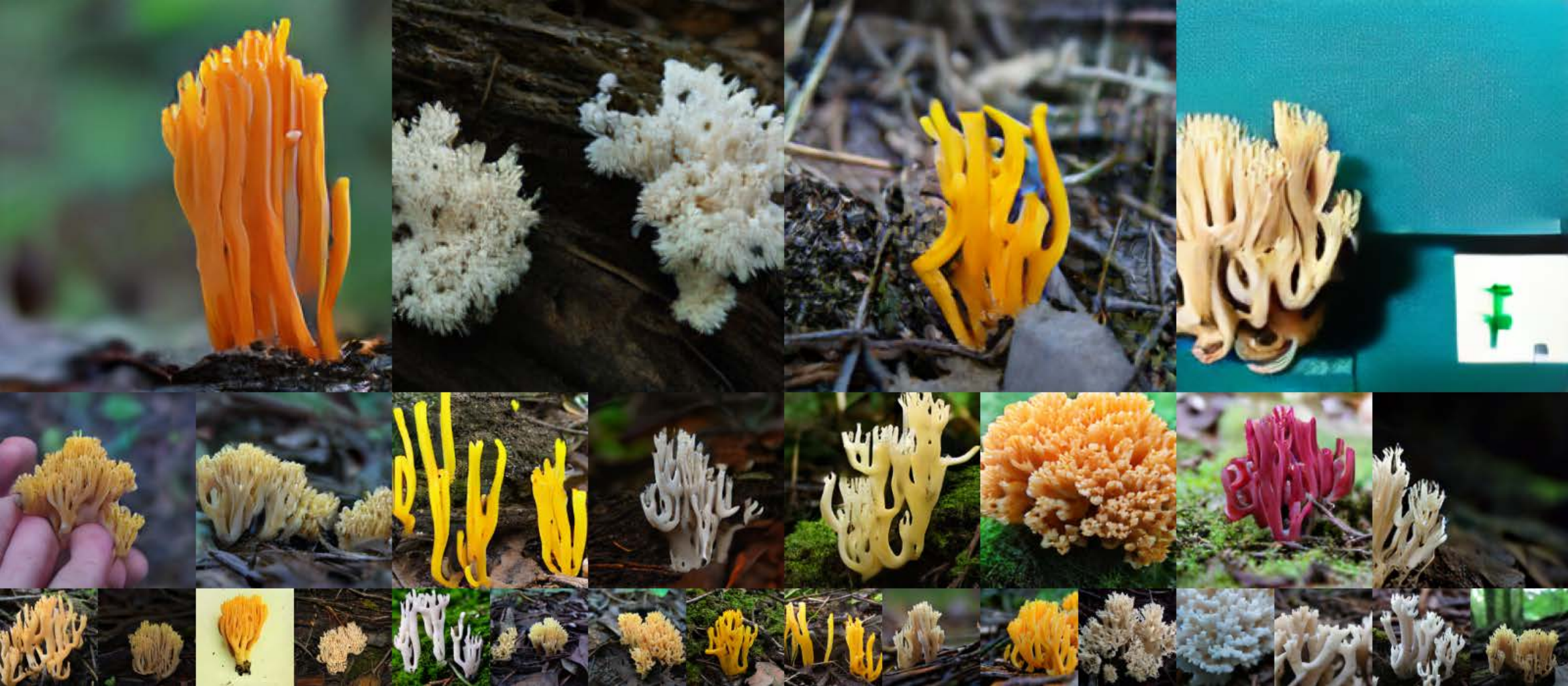}
	\caption{\textbf{Uncurated generation results of our $16 \times 16 \times 4$ } \texttt{base} model. \textit{Set torch.manual\_seed(0) to replicate this generation}. Class label = "coral fungus" (991)}
\end{figure}

\clearpage
\section{Nearest neighbors in training data}
\label{Nearest neighbors in training data}

\begin{figure}[h]
	\centering
	\includegraphics[width=1.0\linewidth]{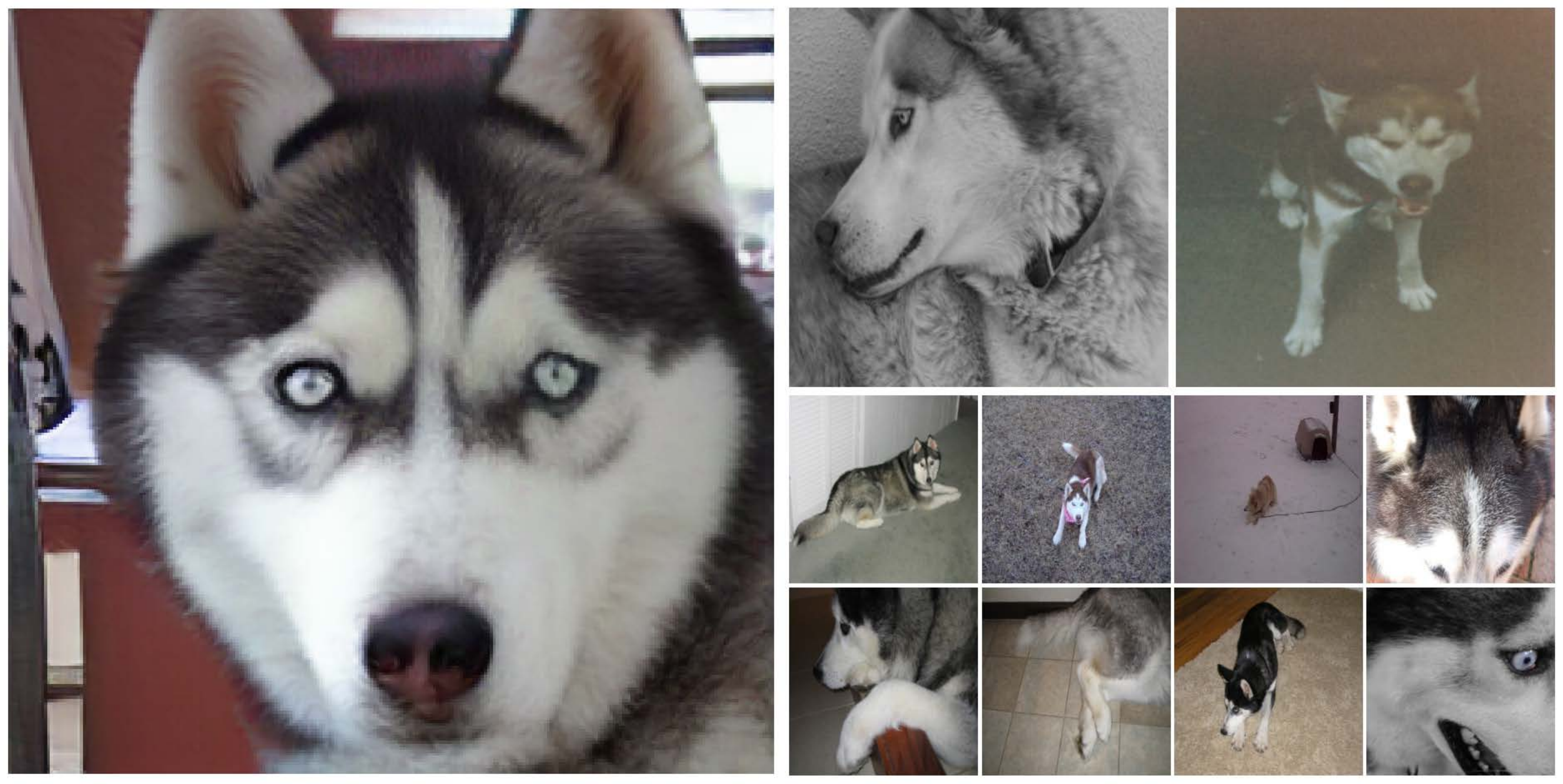}
	\caption{Top 10 $l_1$ nearest neighbors in \textit{latent space}. Left: our generated sample, right: 10 nearest neighbors in training data}
\end{figure}

\begin{figure}[h]
	\centering
	\includegraphics[width=1.0\linewidth]{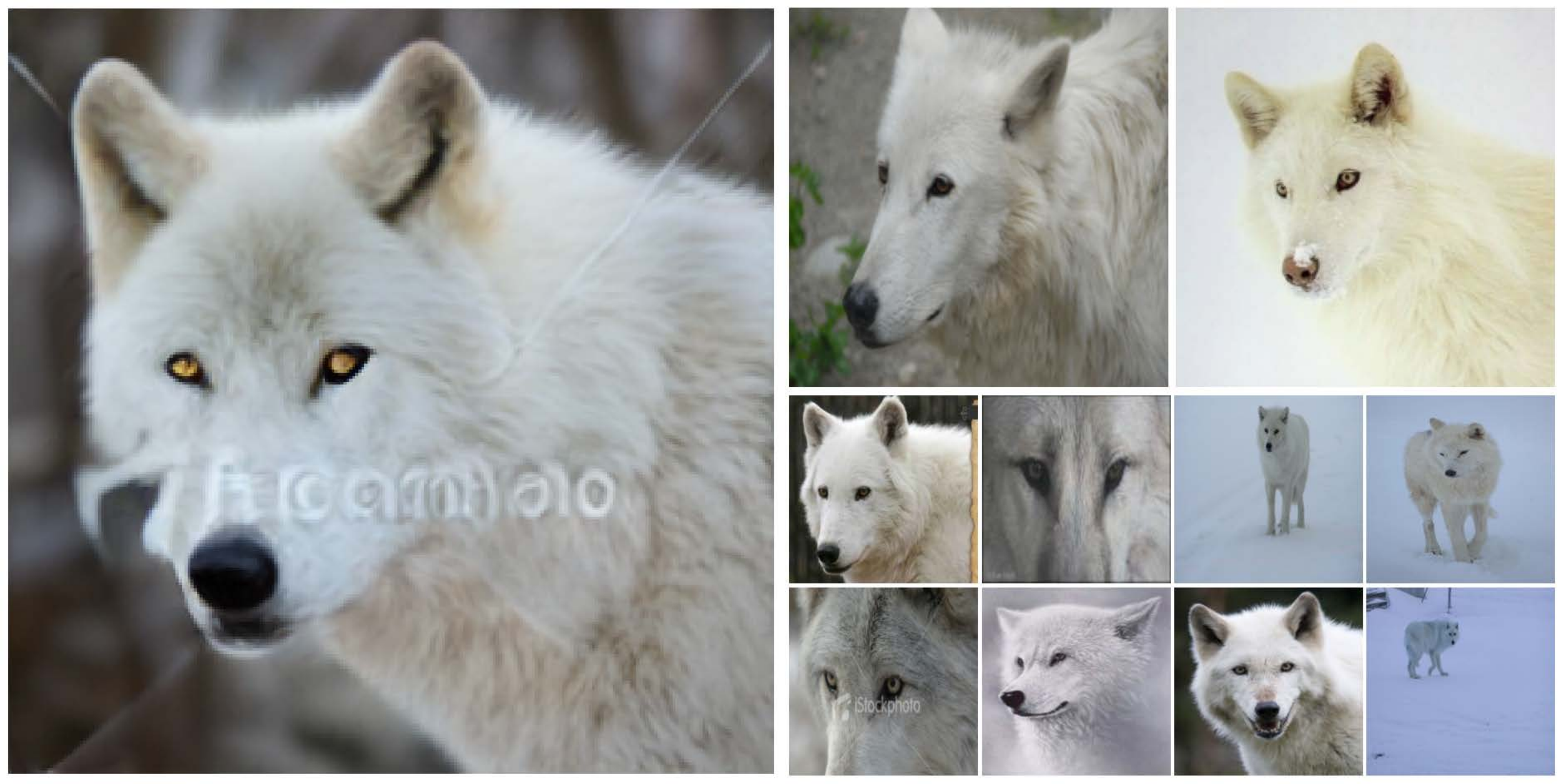}
	\caption{Top 10 $l_1$ nearest neighbors in \textit{latent space}. Left: our generated sample, right: 10 nearest neighbors in training data}
\end{figure}

\begin{figure}[h]
	\centering
	\includegraphics[width=1.0\linewidth]{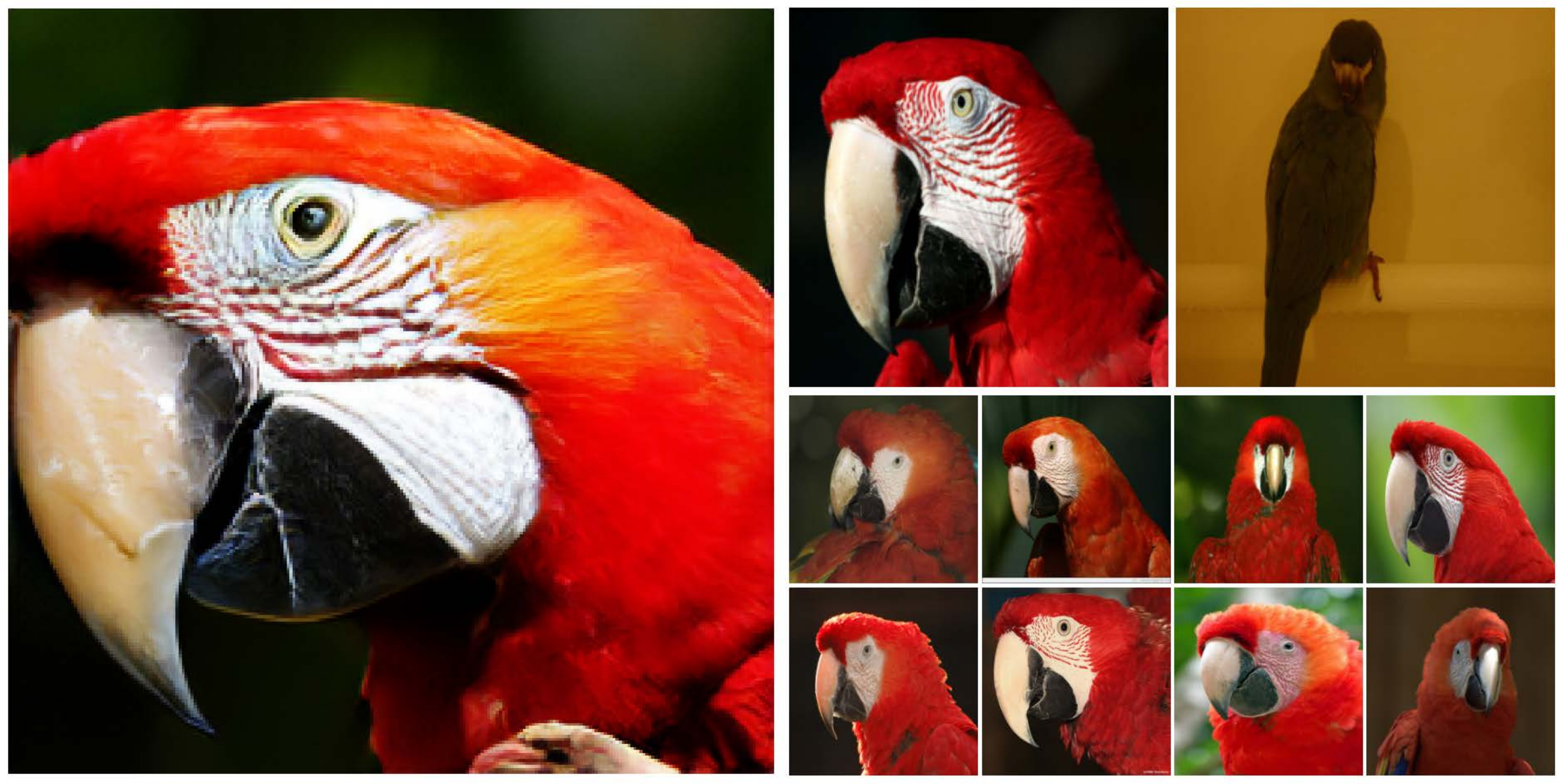}
	\caption{Top 10 $l_2$ nearest neighbors in \textit{latent space}. Left: our generated sample, right: 10 nearest neighbors in training data}
\end{figure}

\begin{figure}[h]
	\centering
	\includegraphics[width=1.0\linewidth]{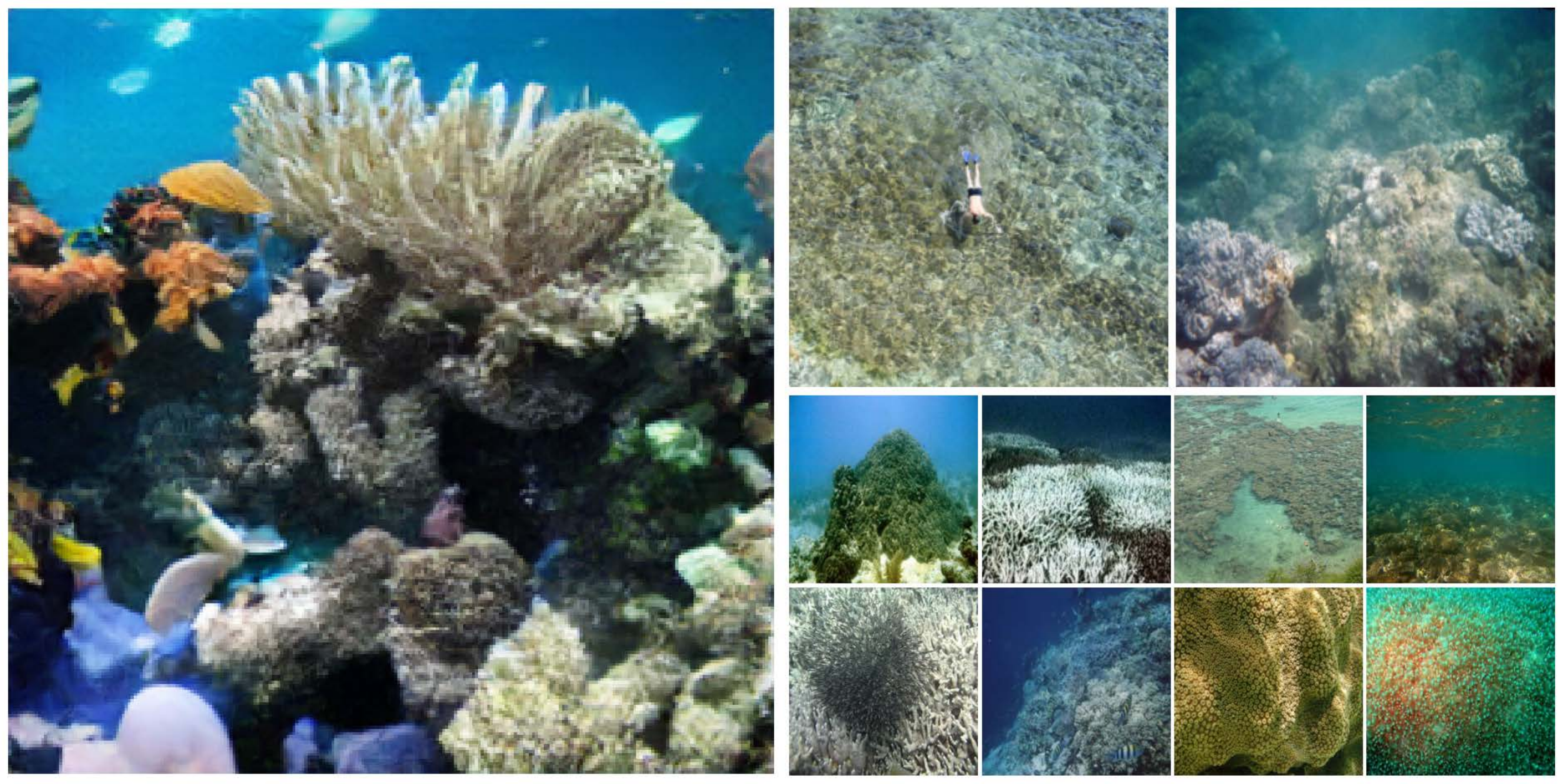}
	\caption{Top 10 $l_2$ nearest neighbors in \textit{latent space}. Left: our generated sample, right: 10 nearest neighbors in training data}
\end{figure}

\begin{figure}[h]
	\centering
	\includegraphics[width=1.0\linewidth]{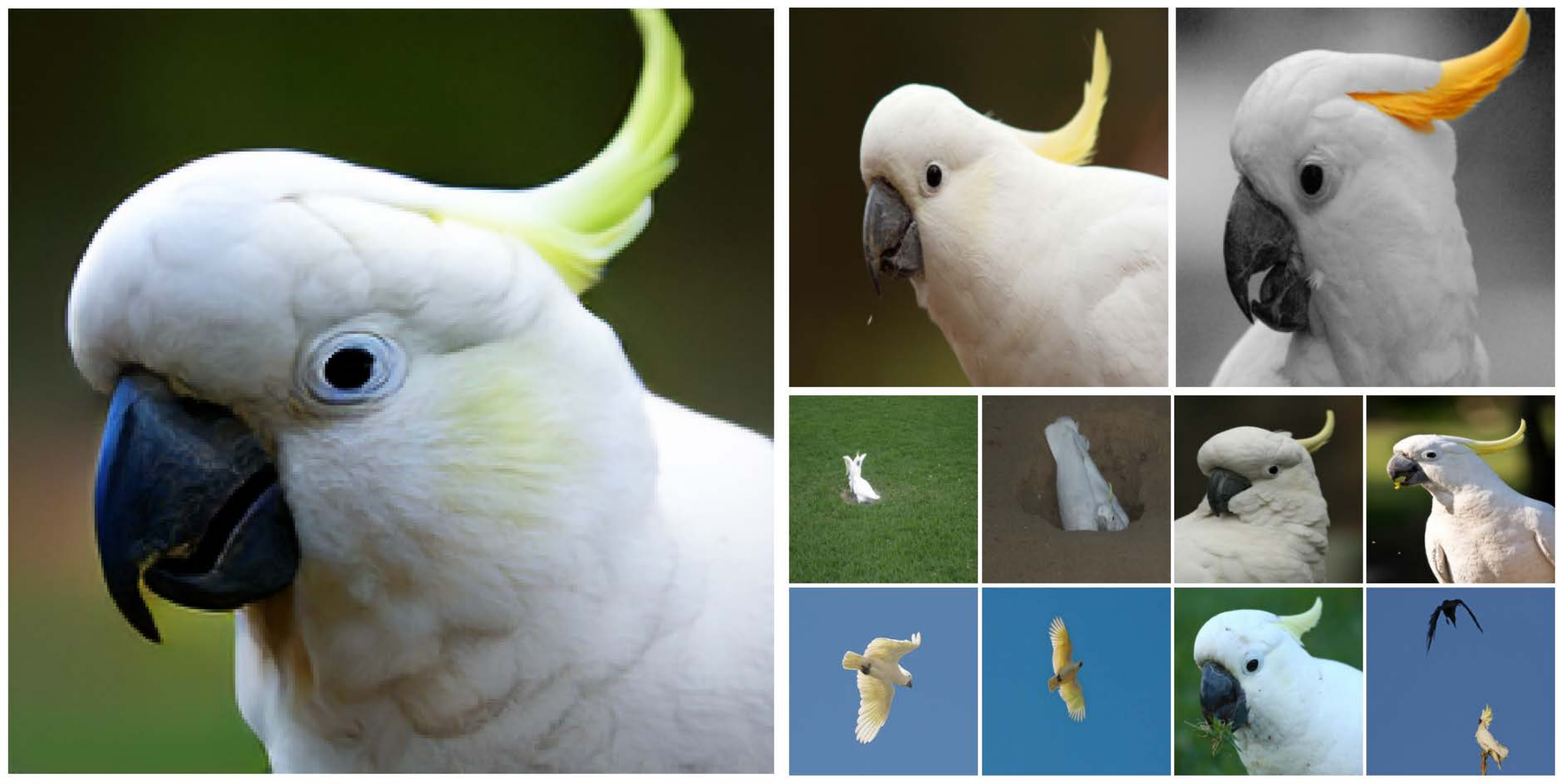}
	\caption{Top 10 nearest neighbors in \textit{latent space} in terms of cosine similarity. Left: our generated sample, right: 10 nearest neighbors in training data}
\end{figure}

\begin{figure}[h]
	\centering
	\includegraphics[width=1.0\linewidth]{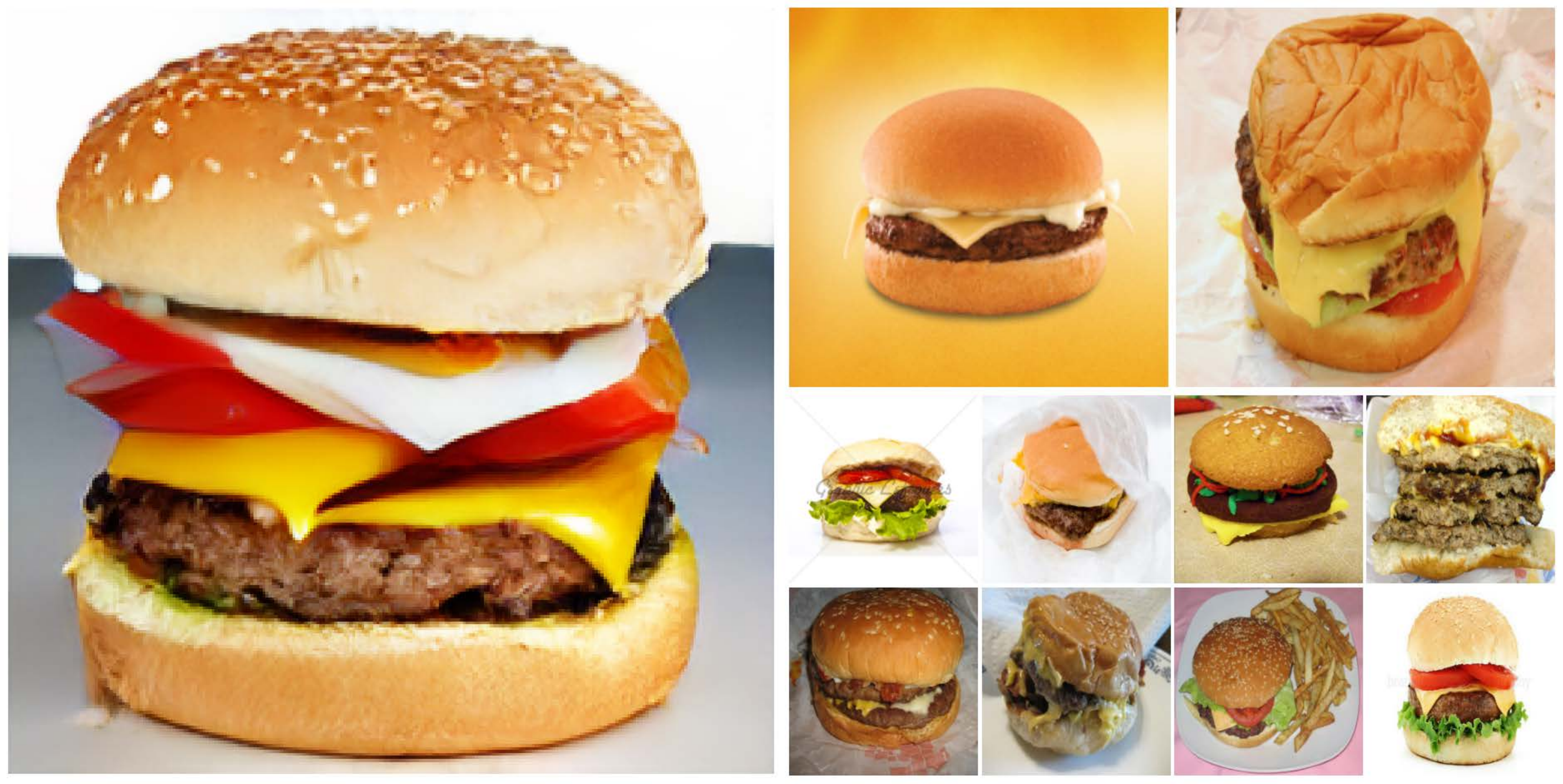}
	\caption{Top 10 nearest neighbors in \textit{latent space} in terms of cosine similarity. Left: our generated sample, right: 10 nearest neighbors in training data}
\end{figure}

\begin{figure}[h]
	\centering
	\includegraphics[width=1.0\linewidth]{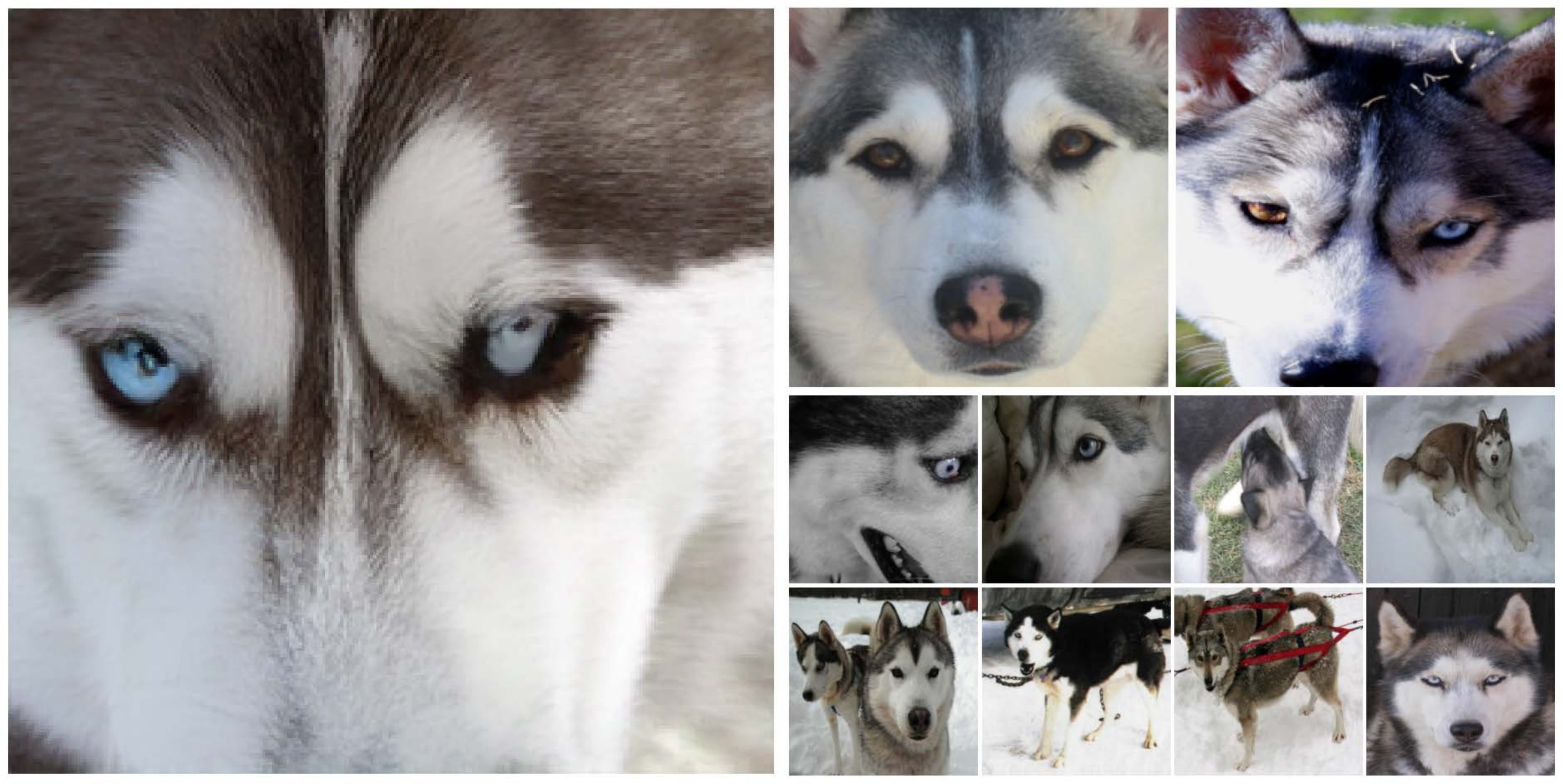}
	\caption{Top 10 nearest neighbors in \textit{pixel space} in terms of lpips alex. Left: our generated sample, right: 10 nearest neighbors in training data}
\end{figure}

\begin{figure}[h]
	\centering
	\includegraphics[width=1.0\linewidth]{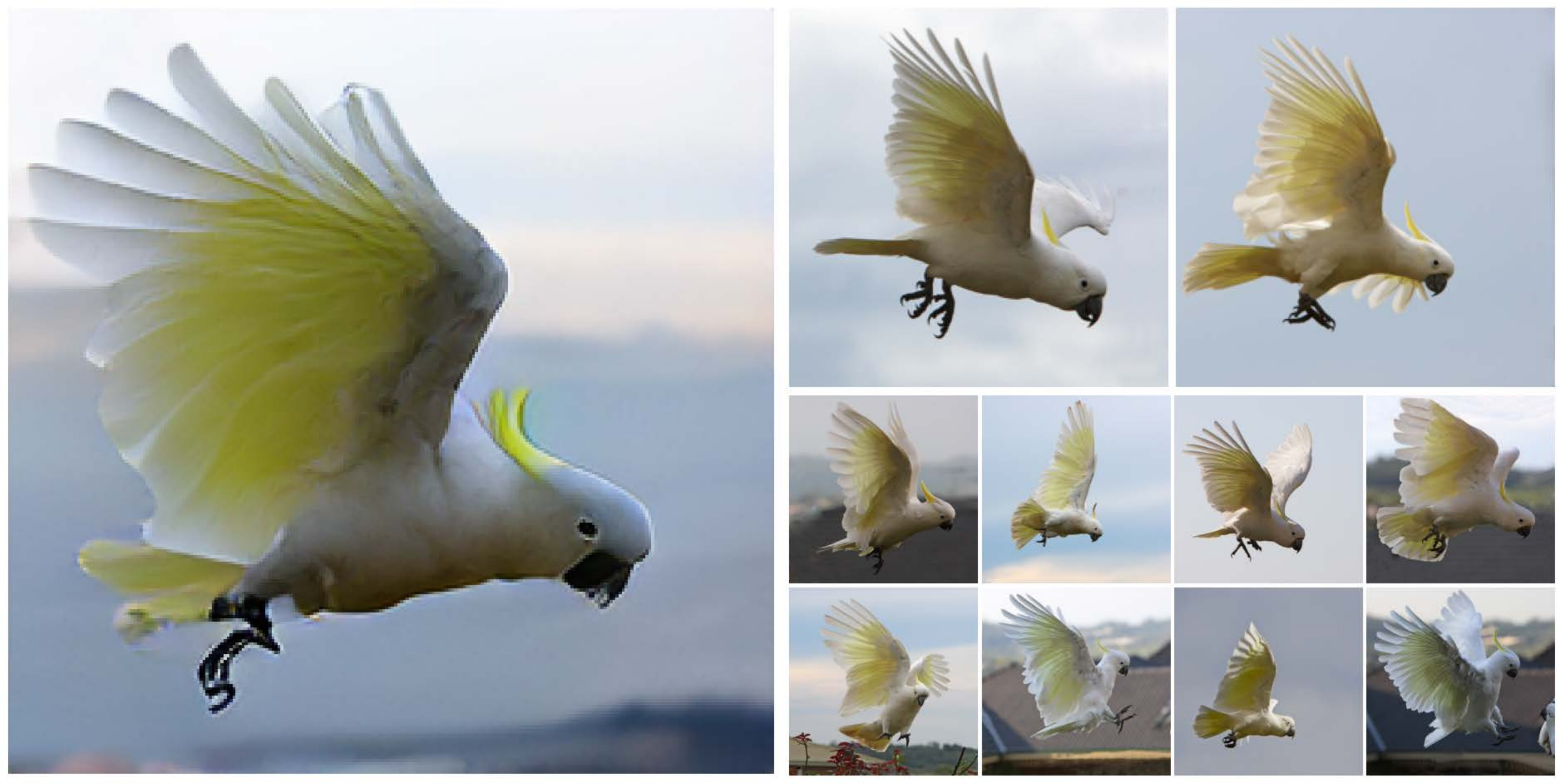}
	\caption{Top 10 nearest neighbors in \textit{pixel space} in terms of lpips alex. Left: our generated sample, right: 10 nearest neighbors in training data}
\end{figure}

\begin{figure}[h]
	\centering
	\includegraphics[width=1.0\linewidth]{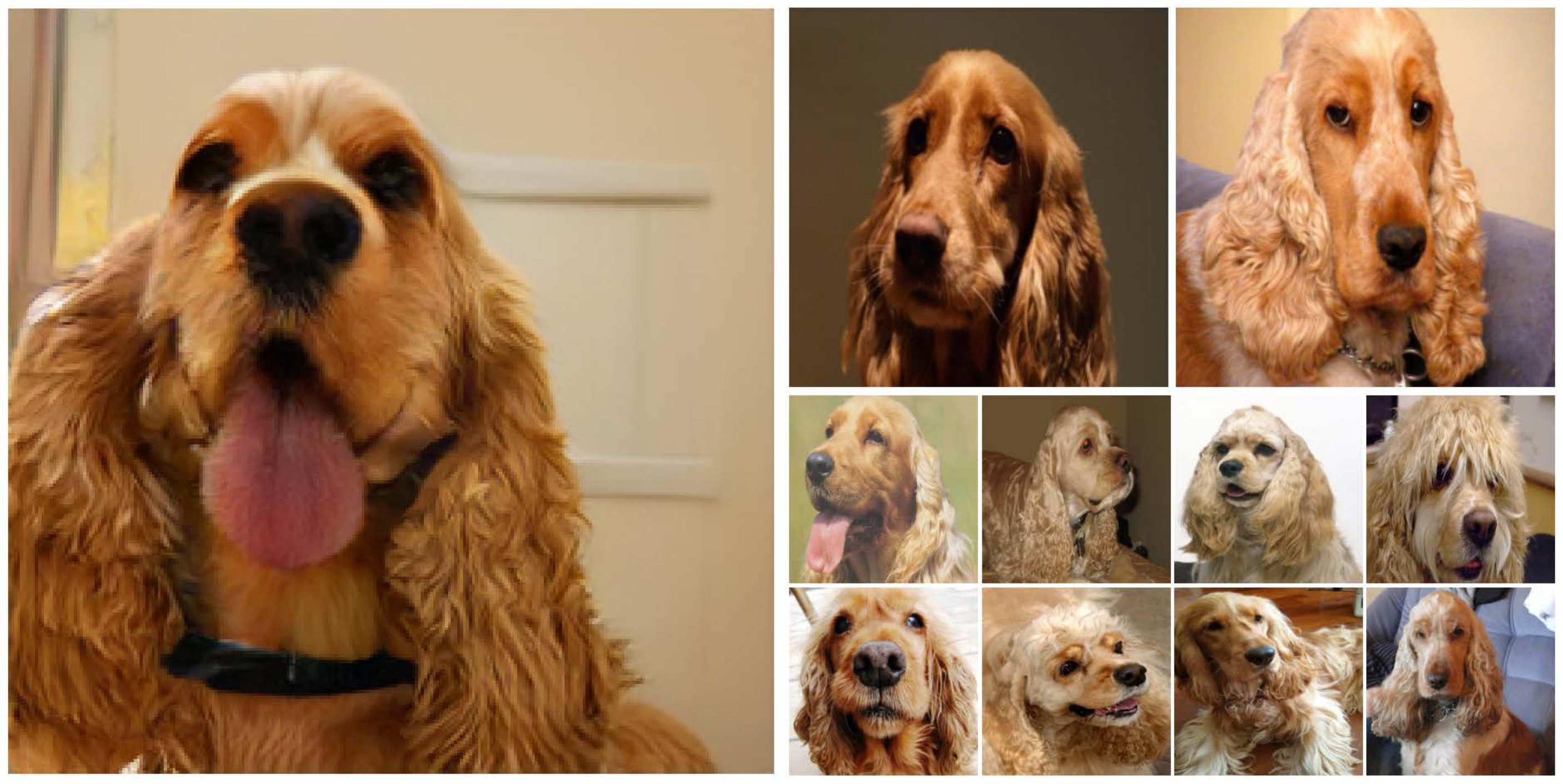}
	\caption{Top 10 nearest neighbors in \textit{pixel space} in terms of lpips alex. Left: our generated sample, right: 10 nearest neighbors in training data}
\end{figure}

\begin{figure}[h]
	\centering
	\includegraphics[width=1.0\linewidth]{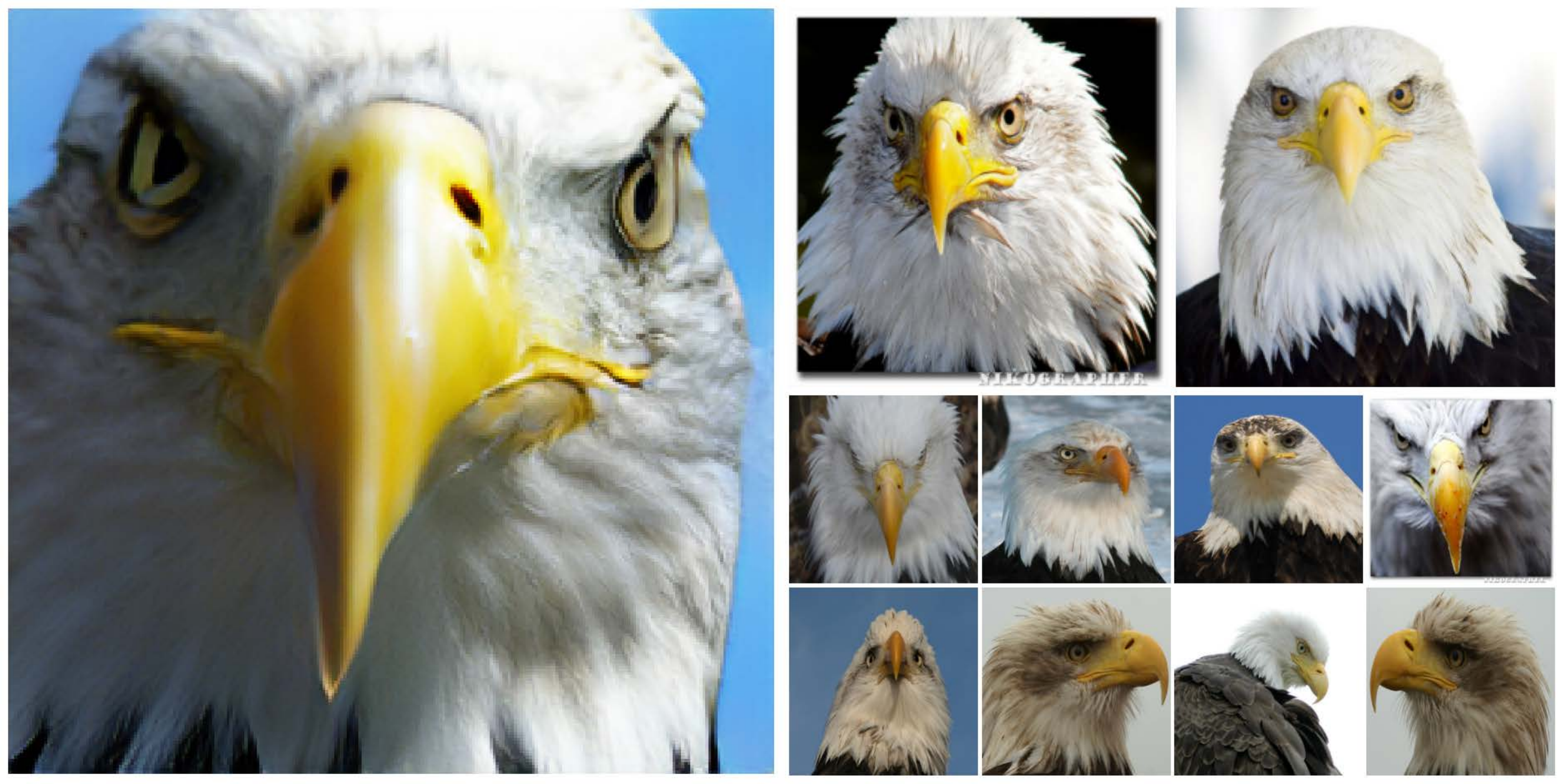}
	\caption{Top 10 nearest neighbors in \textit{pixel space} in terms of lpips vgg. Left: our generated sample, right: 10 nearest neighbors in training data}
\end{figure}

\begin{figure}[h]
	\centering
	\includegraphics[width=1.0\linewidth]{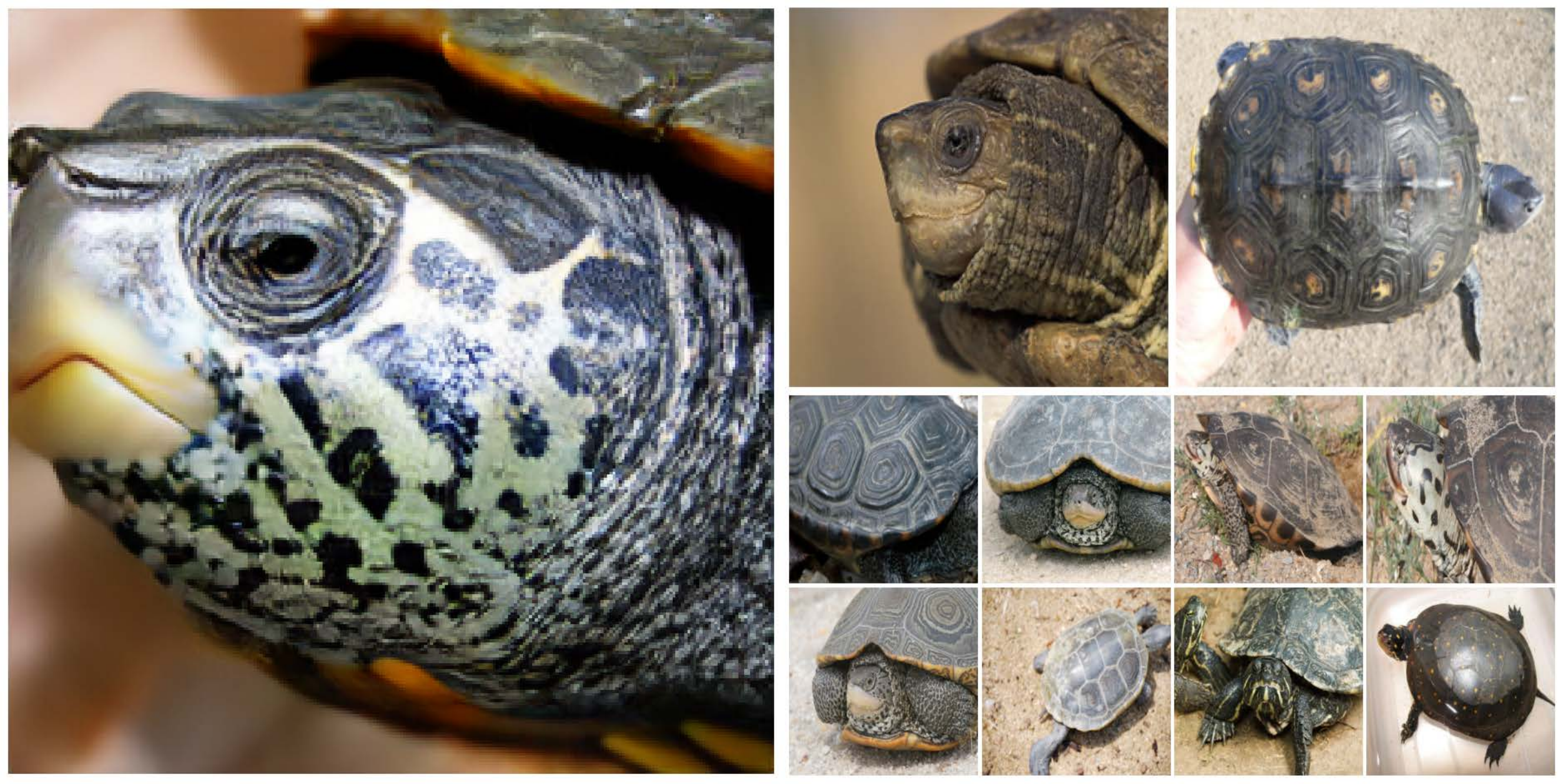}
	\caption{Top 10 nearest neighbors in \textit{pixel space} in terms of lpips vgg. Left: our generated sample, right: 10 nearest neighbors in training data}
\end{figure}

\begin{figure}[h]
	\centering
	\includegraphics[width=1.0\linewidth]{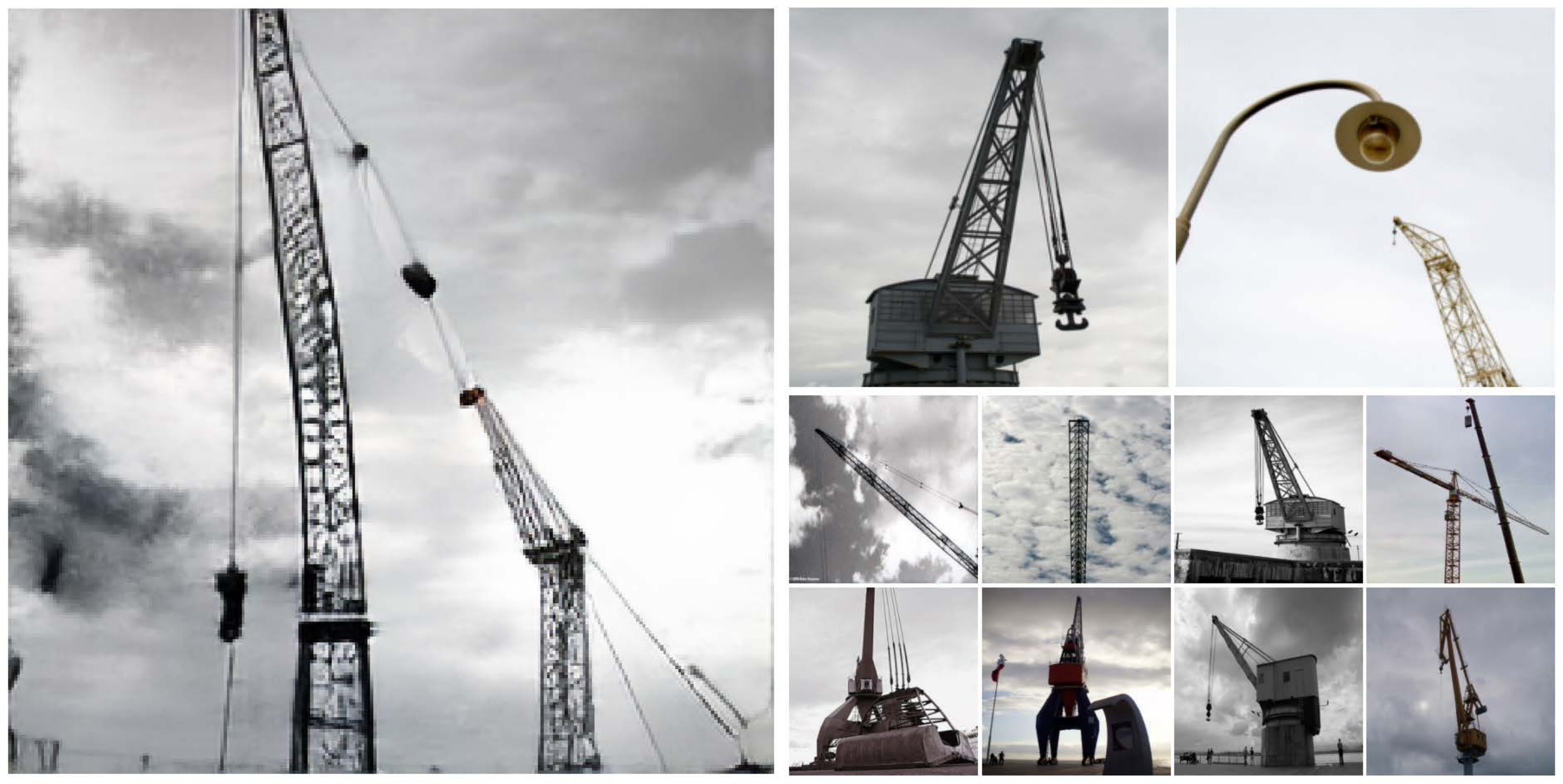}
	\caption{Top 10 nearest neighbors in \textit{pixel space} in terms of lpips vgg. Left: our generated sample, right: 10 nearest neighbors in training data}
\end{figure}

\clearpage
\section{More qualitative comparisons for NFE}
\label{More qualitative comparisons for NFE}


\begin{figure}
	\centering
	\includegraphics[width=1.0\columnwidth]{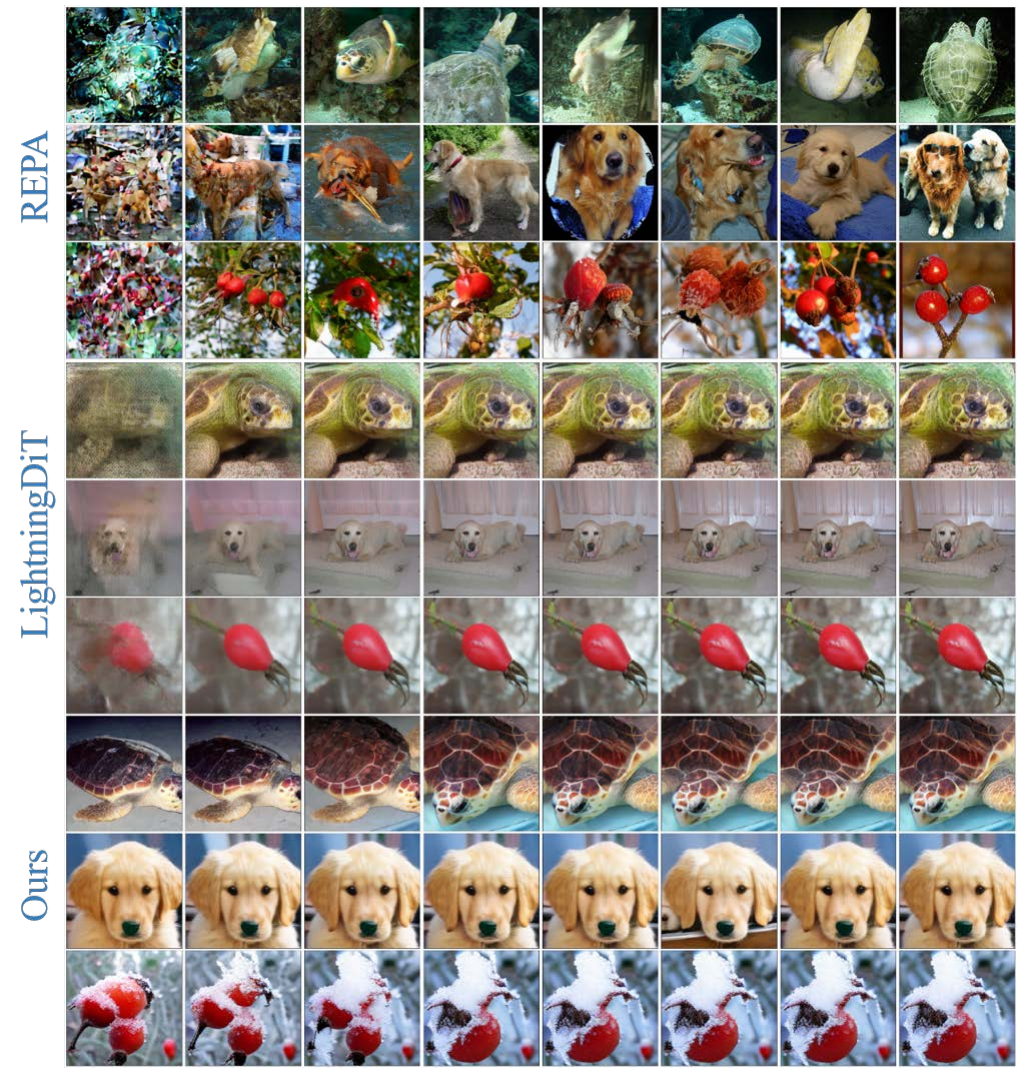}
	\caption{\textbf{Sampling steps impact visualization. From left to right: 5, 10, 20, 40, 50, 100, 200, 250}. Top 3 rows: REPA. Middle 3 rows: LightningDiT. Bottom 3 rows: Ours}
\end{figure}

\begin{figure}
	\centering
	\includegraphics[width=1.0\columnwidth]{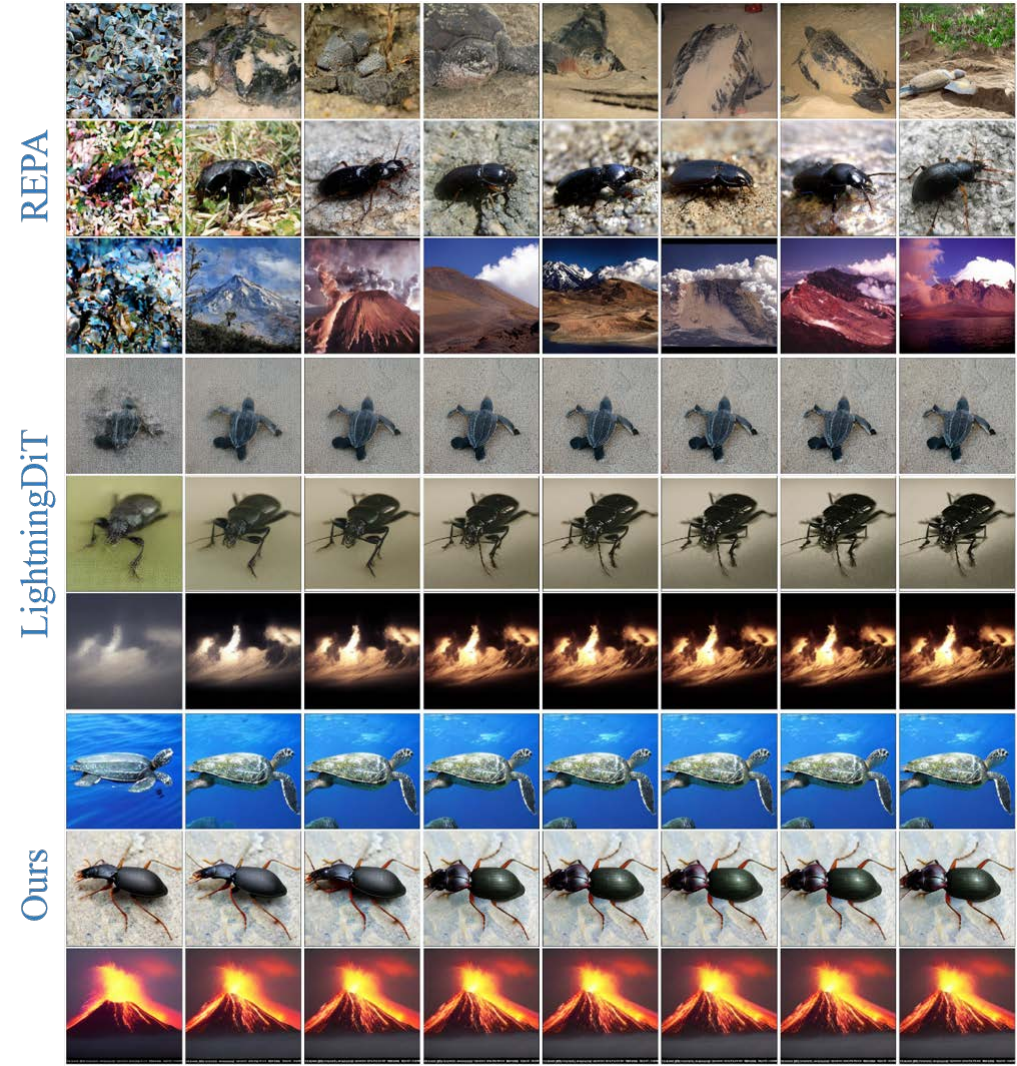}
	\caption{\textbf{Sampling steps impact visualization. From left to right: 5, 10, 20, 40, 50, 100, 200, 250}. Top 3 rows: REPA. Middle 3 rows: LightningDiT. Bottom 3 rows: Ours}
\end{figure}

\begin{figure}
	\centering
	\includegraphics[width=1.0\columnwidth]{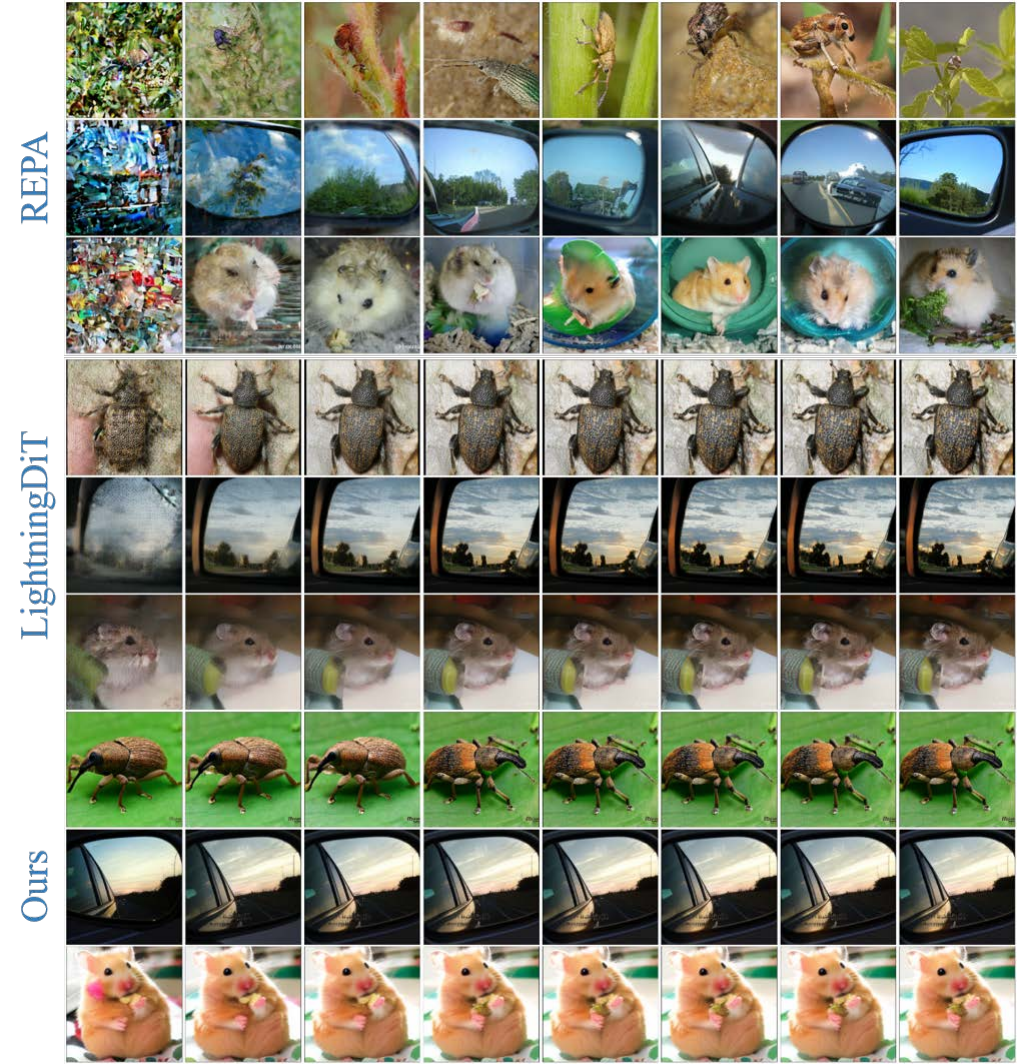}
	\caption{\textbf{Sampling steps impact visualization. From left to right: 5, 10, 20, 40, 50, 100, 200, 250}. Top 3 rows: REPA. Middle 3 rows: LightningDiT. Bottom 3 rows: Ours}
\end{figure}

\begin{figure}
	\centering
	\includegraphics[width=1.0\columnwidth]{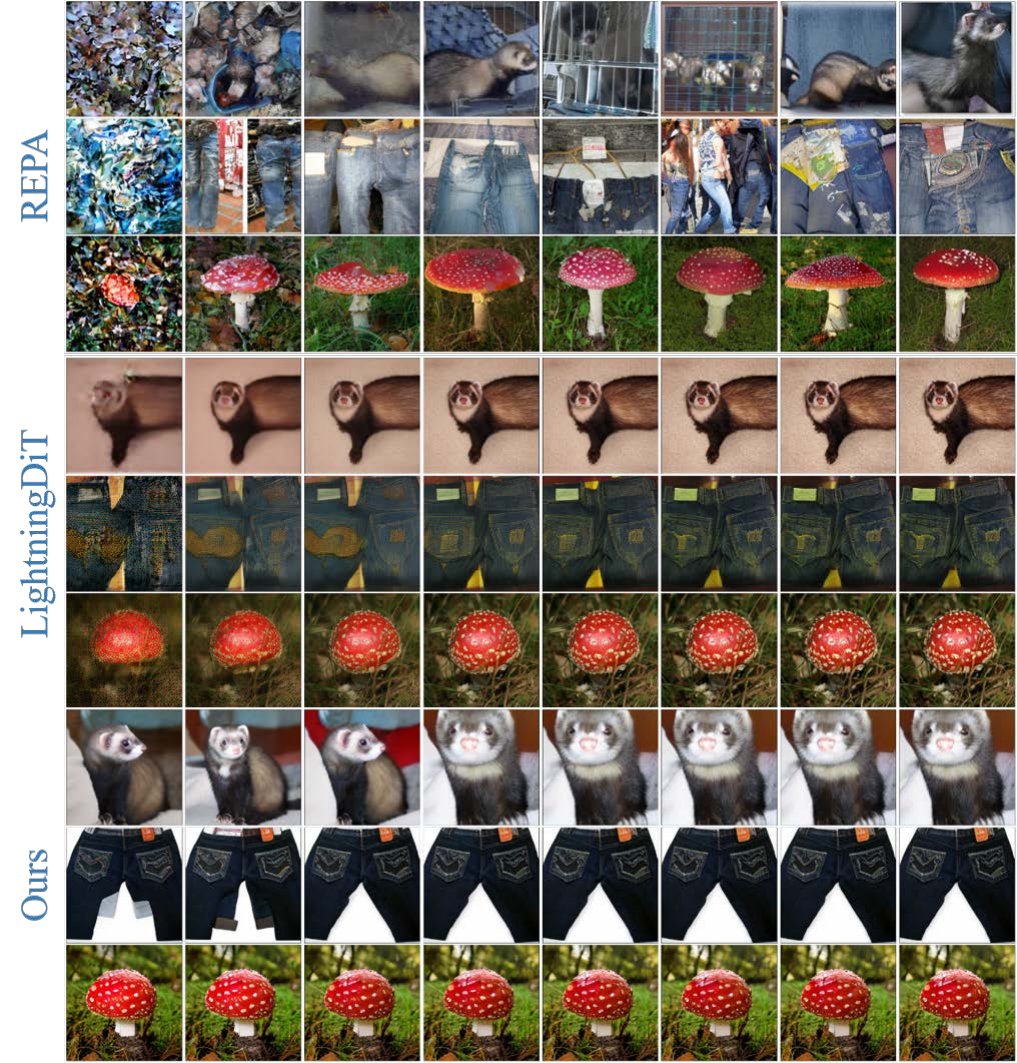}
	\caption{\textbf{Sampling steps impact visualization. From left to right: 5, 10, 20, 40, 50, 100, 200, 250}. Top 3 rows: REPA. Middle 3 rows: LightningDiT. Bottom 3 rows: Ours}
\end{figure}

\begin{figure*}
	\centering
	\includegraphics[width=1.0\linewidth]{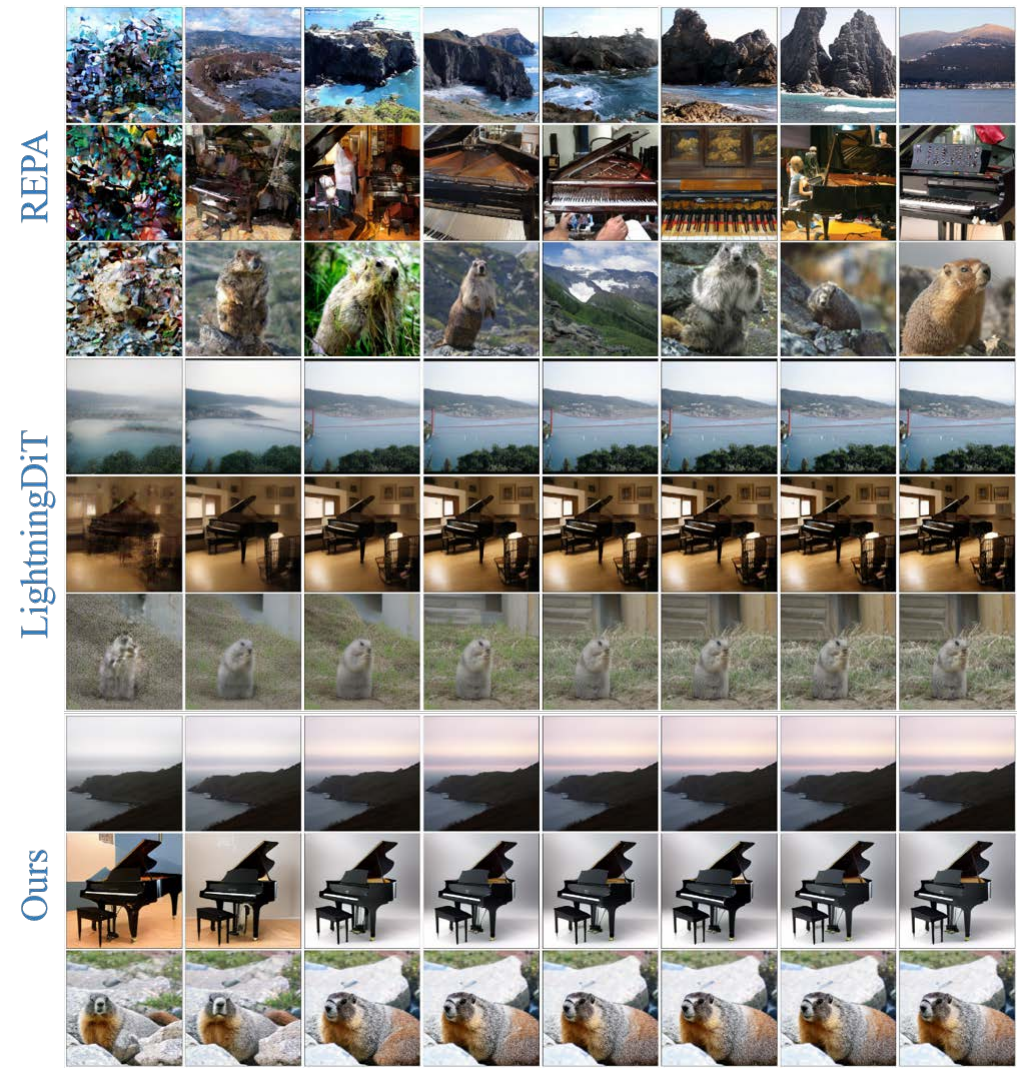}
	\caption{\textbf{Sampling steps impact visualization. From left to right: 5, 10, 20, 40, 50, 100, 200, 250}. Top 3 rows: REPA. Middle 3 rows: LightningDiT. Bottom 3 rows: Ours}
\end{figure*}

\clearpage

\twocolumn[{%
	\section{Step by step generation process visualization}
	\centering
	\includegraphics[width=1.0\linewidth]{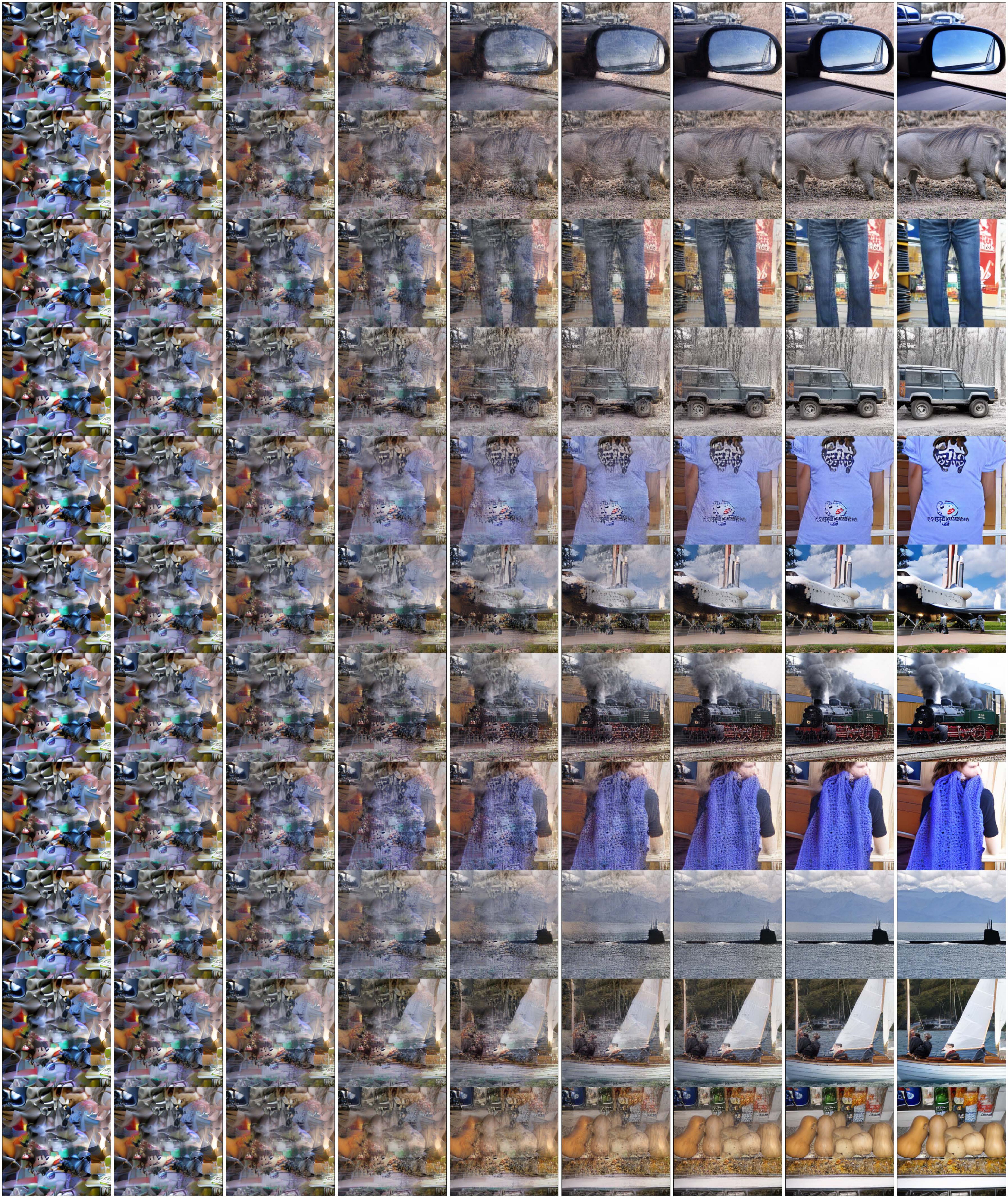}
	\captionof{figure}{Step by step generation process visualization. Here we set the total number of sampling steps to only \texttt{8} and all samples start from the same noise}
	\label{nfe_9x11}
}]

\begin{figure*}
	\centering
	\includegraphics[width=1.0\linewidth]{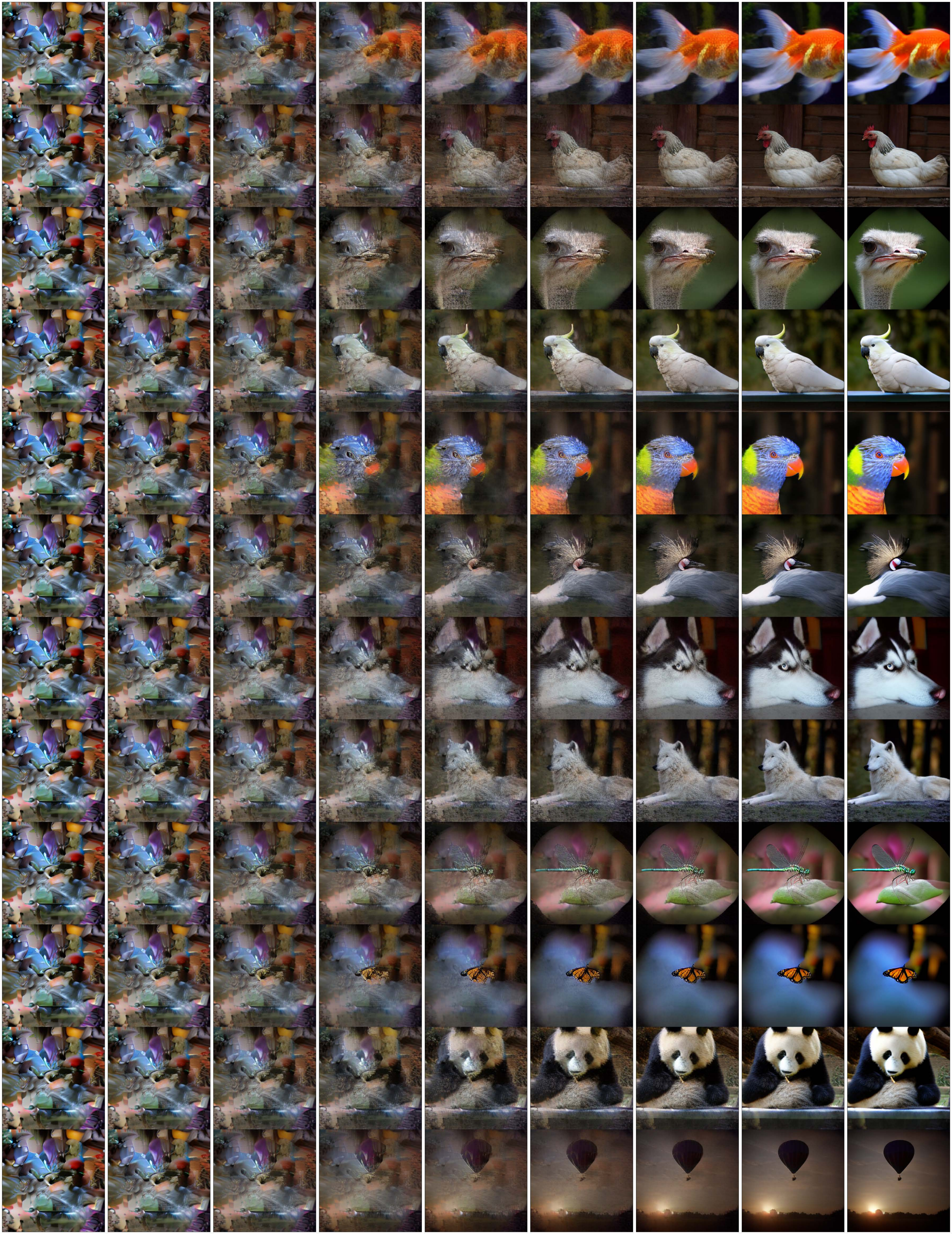}
	\caption{Step by step generation process visualization. Here we set the total number of sampling steps to only \texttt{8} and all samples start from the same noise}
	\label{nfe_9x12}
\end{figure*}

\begin{figure*}
	\centering
	\includegraphics[width=1.0\linewidth]{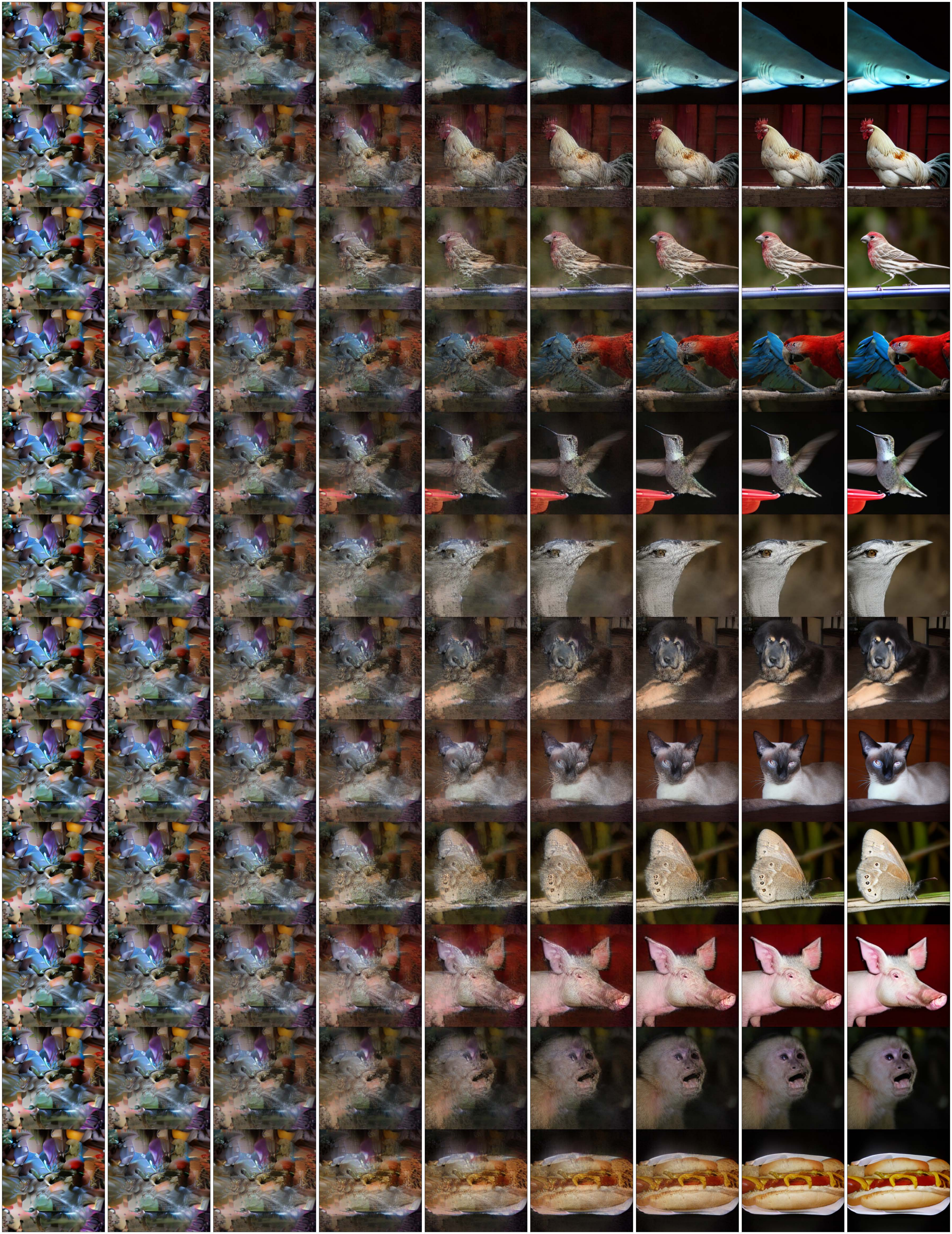}
	\caption{Step by step generation process visualization. Here we set the total number of sampling steps to only \texttt{8} and all samples start from the same noise as in Figure~\ref{nfe_9x12}.}
\end{figure*}

\begin{figure*}
	\centering
	\includegraphics[width=1.0\linewidth]{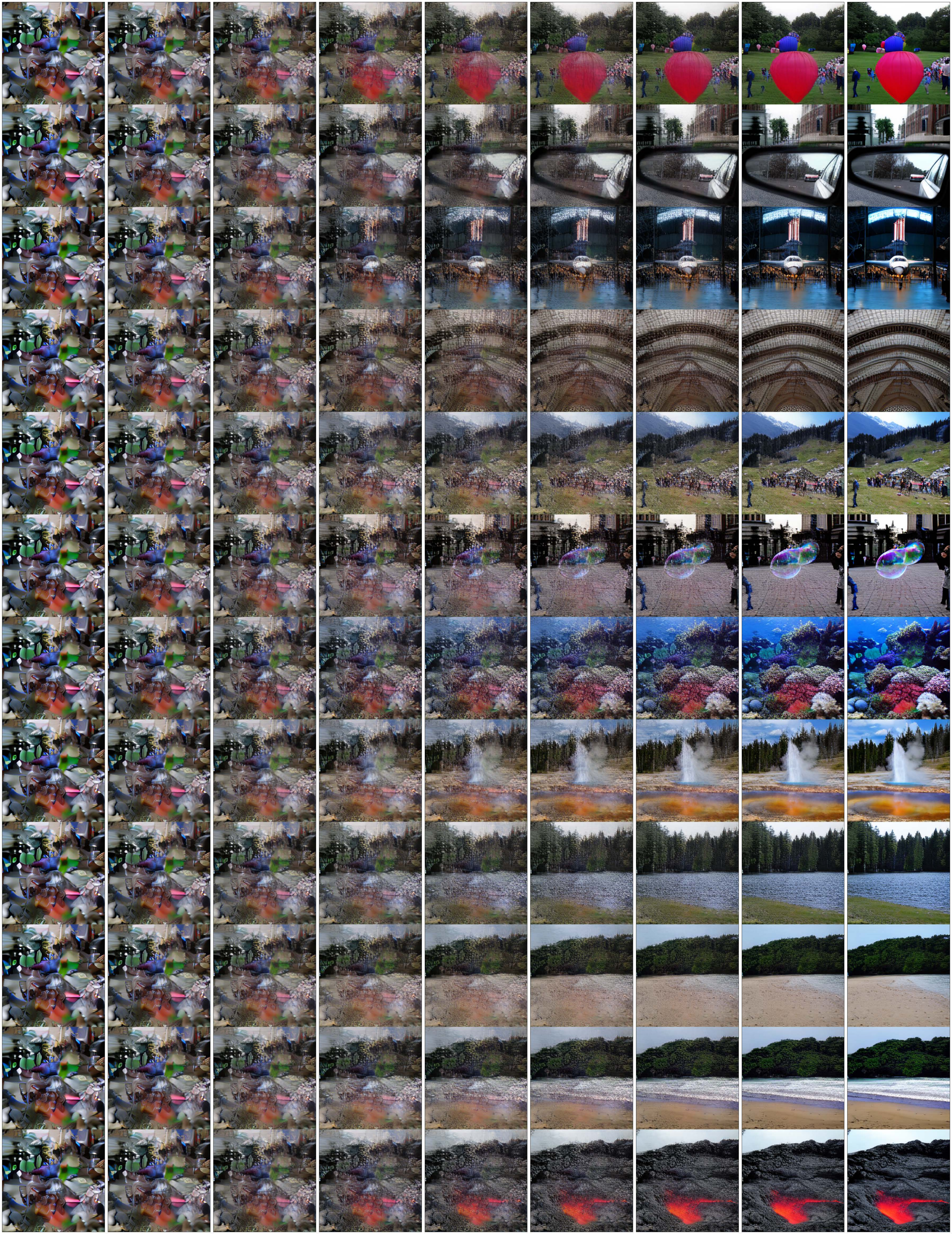}
	\caption{Step by step generation process visualization. Here we set the total number of sampling steps to only \texttt{8} and all samples start from the same noise.}
\end{figure*}

\end{document}